\pdfoutput=1
\documentclass[10pt,twocolumn,letterpaper]{article}

\usepackage[pagenumbers]{cvpr} %

\usepackage{multirow}
\usepackage{tabularx}        %
\newcolumntype{Y}{>{\centering\arraybackslash}X}   %
\newcolumntype{L}{>{\raggedright\arraybackslash}X} %
\usepackage{adjustbox}       %
\usepackage{tikz}
\usetikzlibrary{positioning, calc, fit, backgrounds, shapes.geometric, arrows.meta,
                decorations.pathreplacing, patterns, shadows}
\usepackage{pgfplots}
\pgfplotsset{compat=1.18}
\usepgfplotslibrary{polar}  %
\usepackage{fontawesome5}   %
\usepackage{cuted}          %

\usepackage{dsfont}
\usepackage{etoolbox}
\usepackage{color}
\usepackage{xspace}

\makeatletter
\DeclareRobustCommand*\cal{\@fontswitch\relax\mathcal}
\makeatother

\newif\ifshowedits
\showeditstrue

\newcommand{\addeditor}[3]{%
  \definecolor{#1color}{rgb}{#3}
  \expandafter\newcommand\csname #1\endcsname[1]{%
  \ifshowedits
    {\color{#1color} ##1}%
  \else
    {##1}%
  \fi
  }%
  \expandafter\newcommand\csname #1rmk\endcsname[1]{%
  \ifshowedits
    {\color{#1color} {\bf [#2: ##1]}}
  \fi
  }%
  \expandafter\newcommand\csname #1rpl\endcsname[2]{%
  \ifshowedits
    {\color{#1color} ##1 \sout{##2}}
  \else
    {##1}
  \fi
  }%
}

\newcommand{\createtextvar}[1]{
  \expandafter\newcommand\csname #1\endcsname{%
  {\text{#1}}
}%
}

\newcommand{\mycomment}[1]{}

\newcommand{\calI}{{\cal I}}

\newcommand{\calL}{{\cal L}}

\newcommand{\calN}{{\cal N}}

\newcommand{\calS}{{\cal S}}

\newcommand{\ba}{{\bf a}}

\newcommand{\bc}{{\bf c}}

\newcommand{\bn}{{\bf n}}
\newcommand{\bo}{{\bf o}}
\newcommand{\bp}{{\bf p}}
\newcommand{\bq}{{\bf q}}

\newcommand{\bu}{{\bf u}}

\newcommand{\bx}{{\bf x}}

\newcommand{\bz}{{\bf z}}

\newcommand{\bI}{{\bf I}}

\newcommand{\IE}{{\mathds{E}}}

\newcommand{\IR}{{\mathds{R}}}

\newcommand{\methodname}{LatentSurflo\xspace}
\newcommand{\surflo}{Surflo\xspace}
\newcommand{\oursmoge}{Ours\textsuperscript{\ddag}\xspace}

\newcommand{\papertitle}{\methodname: Generative Model of Consistent 3D Surface Flows}

\newcommand{\imgs}{\calI}                          %
\newcommand{\scene}{\calS}                         %
\newcommand{\xt}{\bx_{t}}                          %
\newcommand{\vpt}{v_{\theta}}                      %
\newcommand{\tsdf}{f_{\theta}}                     %
\newcommand{\vlat}{u_{\psi}}                       %
\newcommand{\cond}{P}                              %
\newcommand{\Ntok}{K}                              %
\newcommand{\dlat}{D}                              %
\newcommand{\tauMV}{0.1\%}

\newif\ifshowplaceholders
\showplaceholderstrue

\newcommand{\phbox}[3][0.5625]{%
  {\setlength{\fboxsep}{0pt}%
  \fcolorbox{imgBorder}{imgFill}{%
    \begin{minipage}[c][#1\dimexpr#2\relax][c]{\dimexpr#2-2\fboxrule\relax}\centering
      \scriptsize\itshape\color{black!55}#3
    \end{minipage}}}%
}

\definecolor{encFill}{RGB}{220, 233, 244}      %
\definecolor{encBorder}{RGB}{55, 140, 185}     %
\definecolor{decFill}{RGB}{252, 232, 218}      %
\definecolor{decBorder}{RGB}{225, 145, 110}    %
\definecolor{latFill}{RGB}{232, 224, 245}      %
\definecolor{latBorder}{RGB}{128, 100, 180}    %
\definecolor{guideFill}{RGB}{248, 234, 200}    %
\definecolor{guideBorder}{RGB}{190, 150, 70}   %
\definecolor{frozenFill}{RGB}{235, 237, 240}   %
\definecolor{frozenBorder}{RGB}{140, 150, 160} %
\definecolor{flowArrow}{RGB}{70, 75, 90}       %
\definecolor{imgFill}{RGB}{246, 244, 240}      %
\definecolor{imgBorder}{RGB}{180, 170, 160}    %
\definecolor{oursAccent}{RGB}{55, 140, 185}    %
\definecolor{pipeLav}{RGB}{156, 152, 250}      %
\definecolor{pipeLavTitle}{RGB}{129, 110, 188} %
\definecolor{pipeLavPanel}{RGB}{248, 244, 251} %
\definecolor{pipeOrange}{RGB}{248, 142, 80}    %
\definecolor{pipeOrangeTitle}{RGB}{232, 121, 58} %
\definecolor{pipePeachPanel}{RGB}{253, 246, 240} %
\definecolor{pipeMint}{RGB}{98, 212, 183}     %
\definecolor{pipeMintLight}{RGB}{150, 243, 214}
\definecolor{pipeBlue}{RGB}{75, 146, 225}     %
\definecolor{pipeBrown}{RGB}{65, 37, 22}      %
\definecolor{pipeNeutralPanel}{RGB}{244, 244, 245}
\definecolor{hypA}{RGB}{75, 146, 225}         %
\definecolor{hypB}{RGB}{35, 169, 131}         %

\definecolor{spiderGrid}{HTML}{D9D8D4}
\definecolor{spiderMuted}{HTML}{52514E}
\definecolor{spiderInk}{HTML}{0B0B0B}
\colorlet{spiderOursColor}{latBorder}
\colorlet{spiderSurfloColor}{decBorder}
\colorlet{spiderVGGTOmegaColor}{frozenBorder!80!black}
\colorlet{spiderVGGTColor}{encBorder}
\colorlet{spiderDAThreeColor}{guideBorder}
\colorlet{spiderNOVAThreeRColor}{encBorder}
\colorlet{spiderVolFillColor}{guideBorder}
\tikzset{spider label/.style={font=\tiny, text=spiderMuted, inner sep=1.5pt},
         spider title/.style={anchor=north, font=\footnotesize, text=spiderInk, inner sep=0pt}}  %
\pgfplotsset{
  spider axis/.style={
    width=2.45cm, height=2.45cm, scale only axis,
    ymin=0, ymax=1.12, ytick={0.25,0.5,0.75,1}, yticklabels={},
    xmajorgrids, ymajorgrids, grid style={spiderGrid, line width=0.4pt},
    axis line style={spiderGrid}, tick style={draw=none},
    clip=false},
  spider mark/.style={mark options={solid, draw=white, line width=0.35pt}},
  spiderOurs/.style={spiderOursColor, line width=1.6pt, solid, mark=*, mark size=1.5pt, spider mark,
                     mark options={fill=spiderOursColor}, fill=spiderOursColor, fill opacity=0.08, draw opacity=1},
  spiderVGGTOmegaTSDF/.style={spiderVGGTOmegaColor, line width=1.1pt, solid, mark=square*, mark size=1.1pt,
                     spider mark, mark options={fill=spiderVGGTOmegaColor}},
  spiderVGGTTSDF/.style={spiderVGGTColor, line width=1.1pt, solid, mark=triangle*, mark size=1.3pt, spider mark,
                     mark options={fill=spiderVGGTColor}},
  spiderDAThreeTSDF/.style={spiderDAThreeColor, line width=1.1pt, dotted, mark=triangle*, mark size=1.3pt,
                     spider mark, mark options={fill=spiderDAThreeColor, rotate=180}},
  spiderSurflo/.style={spiderSurfloColor, line width=1.0pt, dashed, mark=diamond*, mark size=1.4pt, spider mark,
                     mark options={fill=spiderSurfloColor}},
  spiderNOVAThreeR/.style={spiderNOVAThreeRColor, line width=1.1pt, solid, mark=square*, mark size=1.1pt,
                     spider mark, mark options={fill=spiderNOVAThreeRColor}},
  spiderVolFill/.style={spiderVolFillColor, line width=1.1pt, solid, mark=triangle*, mark size=1.3pt, spider mark,
                     mark options={fill=spiderVolFillColor}},
}

\usepackage{colortbl}

\definecolor{rankFirst}{rgb}{1.0, 0.70, 0.70}   %
\definecolor{rankSecond}{rgb}{1.0, 0.85, 0.70}  %
\definecolor{rankThird}{rgb}{1.0, 1.00, 0.70}   %

\definecolor{tablethree}{rgb}{0.9, 0.9, 1}
\definecolor{tabletwo}{rgb}{0.8, 0.8, 1}
\definecolor{tableone}{rgb}{0.7, 0.7, 1}

\definecolor{grey}{rgb}{0.7, 0.7, 0.7}

\newcommand{\best}{\cellcolor{tableone}}
\newcommand{\sbest}{\cellcolor{tabletwo}}
\newcommand{\tbest}{\cellcolor{tablethree}}

\definecolor{mygrey}{rgb}{.5,.5,.5}

\definecolor{cvprblue}{rgb}{0.21,0.49,0.74}
\usepackage[pagebackref,breaklinks,colorlinks,allcolors=cvprblue]{hyperref}

\def\confName{CVPR}
\def\confYear{2027}

\addeditor{antoine}{AG}{0.0, 0.5, 0.0}
\addeditor{nicolas}{ND}{0.0, 0.0, 0.8}
\addeditor{thibaut}{TL}{0.0, 0.7, 0.7}
\addeditor{ak}{AK}{0.75, 0.6, 0.3}
\showeditsfalse     %



\AtBeginDocument{\crefname{appendix}{App.}{Apps.}\Crefname{appendix}{Appendix}{Appendices}}
\AtBeginDocument{}

\title{\papertitle}

\author{
Antoine Gu\'edon$^{1}$ \qquad Nicolas Dufour$^{2,3}$ \qquad Thibaut Loiseau$^{1}$ \qquad Angjoo Kanazawa$^{3}$\\
$^{1}$\'Ecole Nationale des Ponts et Chauss\'ees \qquad $^{2}$Kyutai \qquad $^{3}$UC Berkeley\\
{\tt\small antoine.guedon@enpc.fr}\\
{\small\url{https://anttwo.github.io/latentsurflo/}}
}

\begin{document}
\maketitle
\begin{strip}
  \centering
  \vspace*{20pt}
  \includegraphics[width=\textwidth]{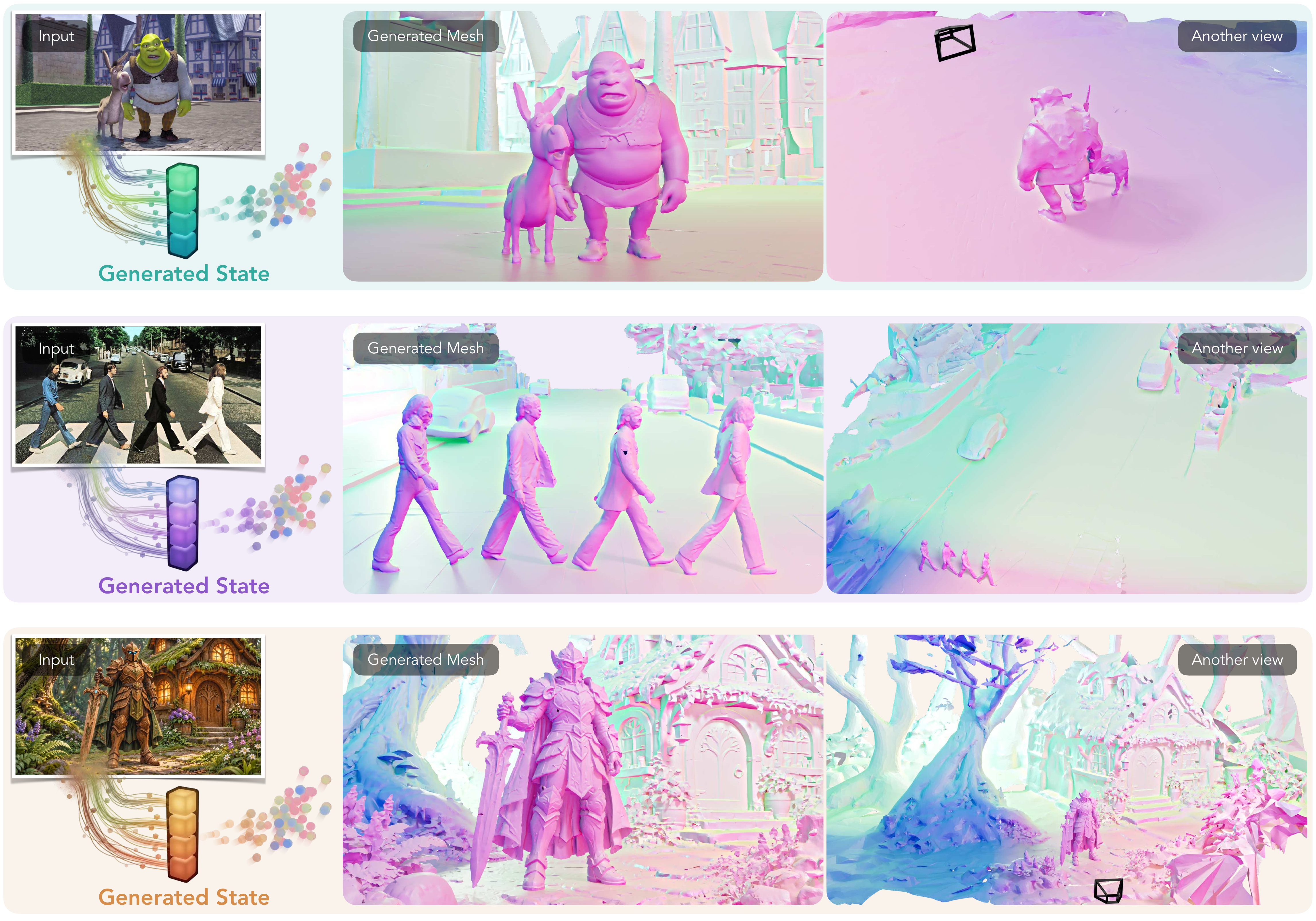}
  \vspace{-6pt}%
  \captionof{figure}{%
    \textbf{\methodname generates sharp and complete 3D scenes from one or a few unposed images, unseen parts included. All examples in this figure are generated from a single image.}
    From the input image (left), a latent flow generates a scene latent (\textit{Generated State}) that implicitly describes a complete, plausible scene. A 3D point flow then decodes this latent into any number of 3D surface points, and a generative mesher converts the decoded points into a detailed mesh in a pure feed-forward fashion, without test-time optimization (see \textit{Generated Mesh}). The generation includes occluded and out-of-frustum areas (see \textit{Another view}).}
  \label{fig:teaser}
  \vspace{0pt}%
\end{strip}

\clearpage

\begin{figure*}[p]%
  \centering
  \newlength{\spw}\setlength{\spw}{0.225\textwidth}%
  \setlength{\tabcolsep}{1pt}%
  \renewcommand{\arraystretch}{1.0}%
  \newcommand{\spimg}[1]{\begin{minipage}[c]{\spw}\includegraphics[width=\spw,height=0.5625\spw]{img/#1}\end{minipage}}%
  \newcommand{\splabel}[1]{\rotatebox[origin=c]{90}{\makebox[0.5625\spw][c]{\footnotesize #1}}}%
  \newcommand{\sprow}[5]{\splabel{#1} & \spimg{#2} & \spimg{#3} & \spimg{#4} & \spimg{#5} \\}%
  \newcommand{\spblock}[4]{%
    \sprow{Input}{#1/input.jpg}{#2/input.jpg}{#3/input.jpg}{#4/input.jpg}
    \sprow{Points}{#1/points.jpg}{#2/points.jpg}{#3/points.jpg}{#4/points.jpg}
    \sprow{Mesh}{#1/mesh.jpg}{#2/mesh.jpg}{#3/mesh.jpg}{#4/mesh.jpg}}%
  \begin{tabular}{@{}c@{\hspace{2pt}}cccc@{}}
    \spblock{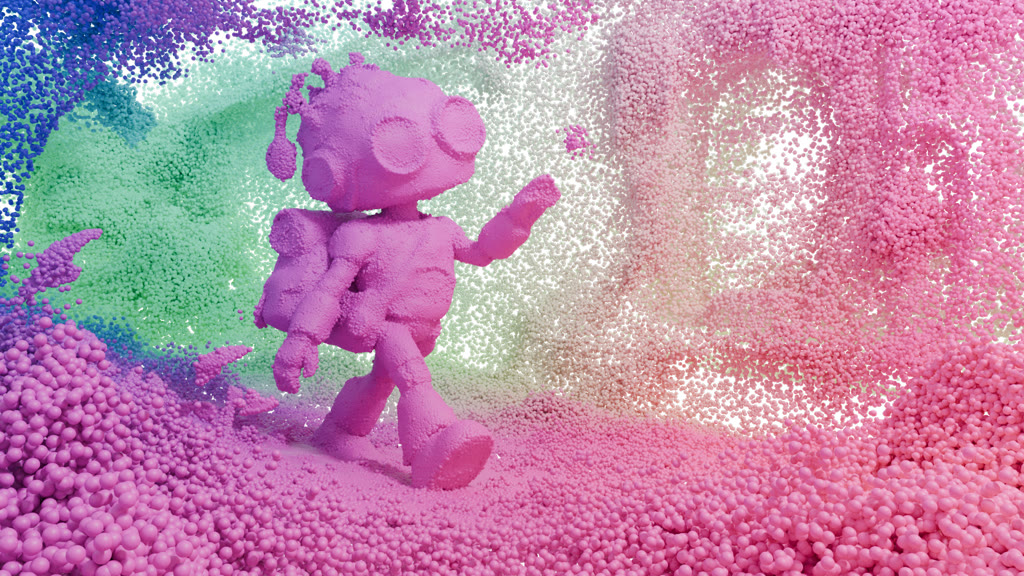}{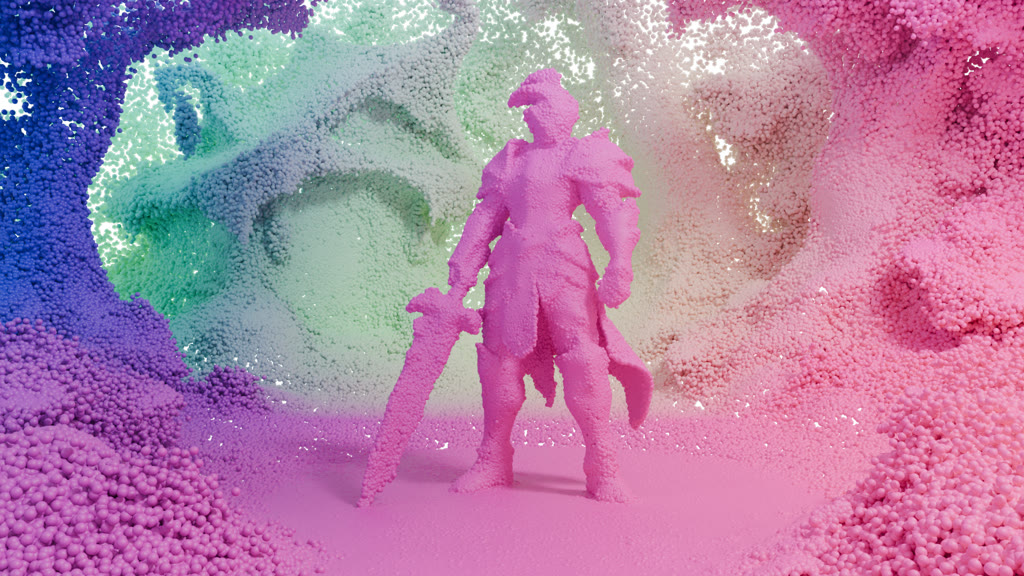}{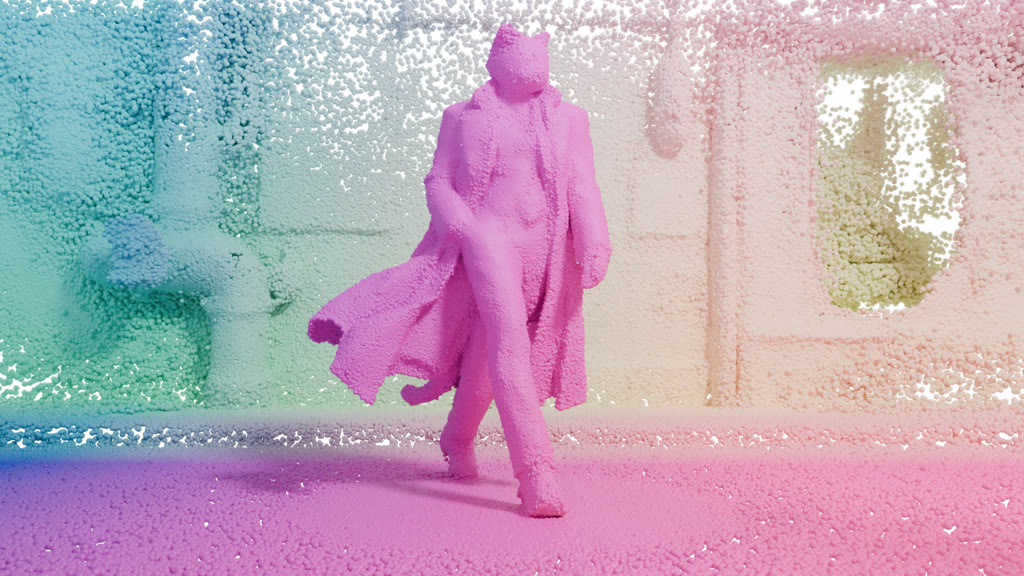}{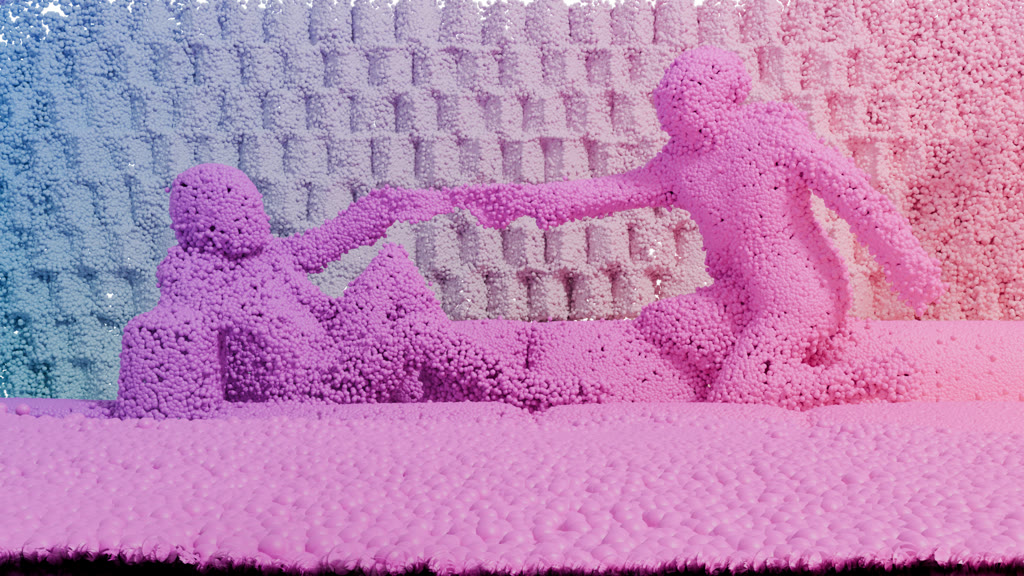}
    \noalign{\vspace{4pt}}
    \spblock{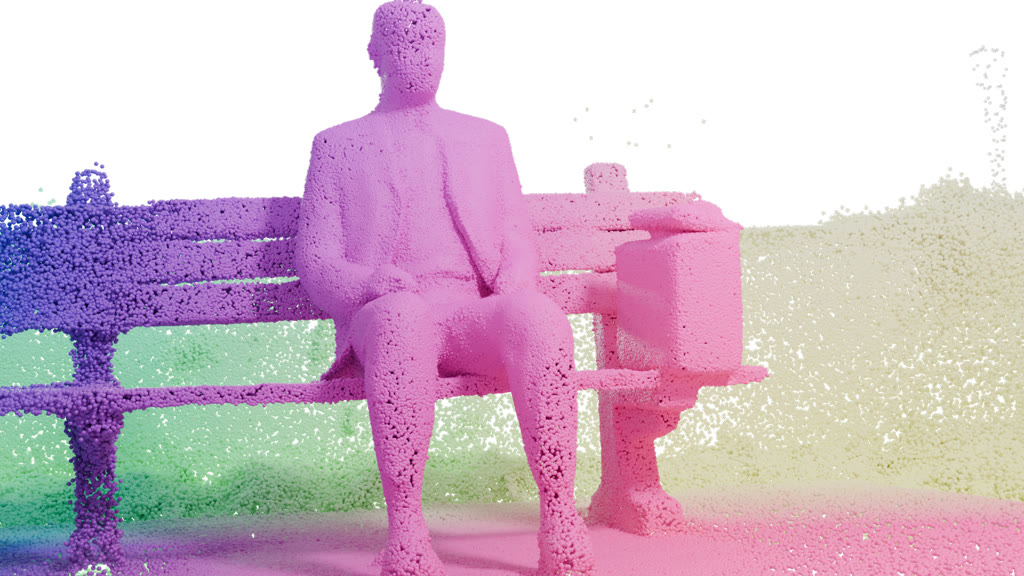}{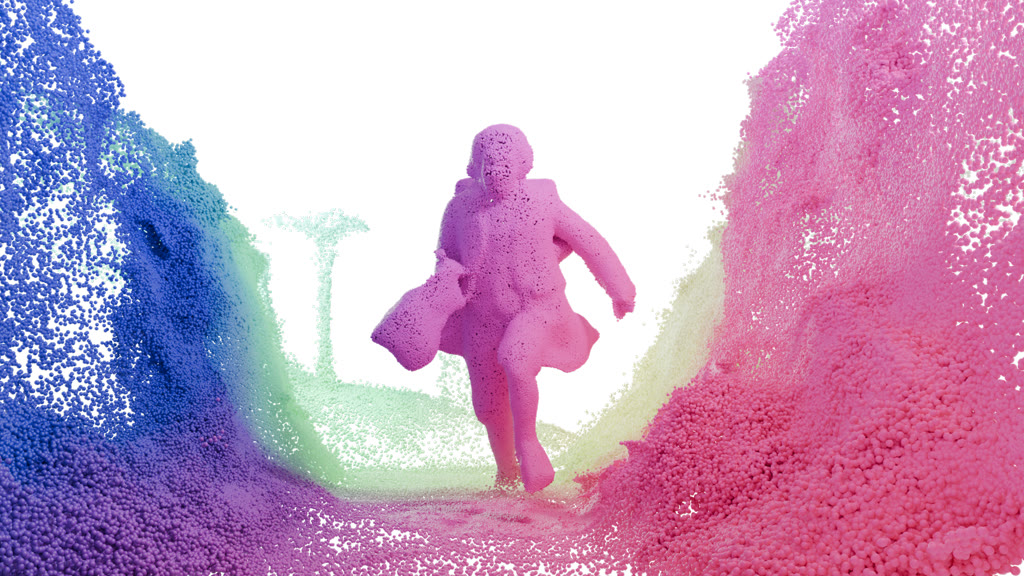}{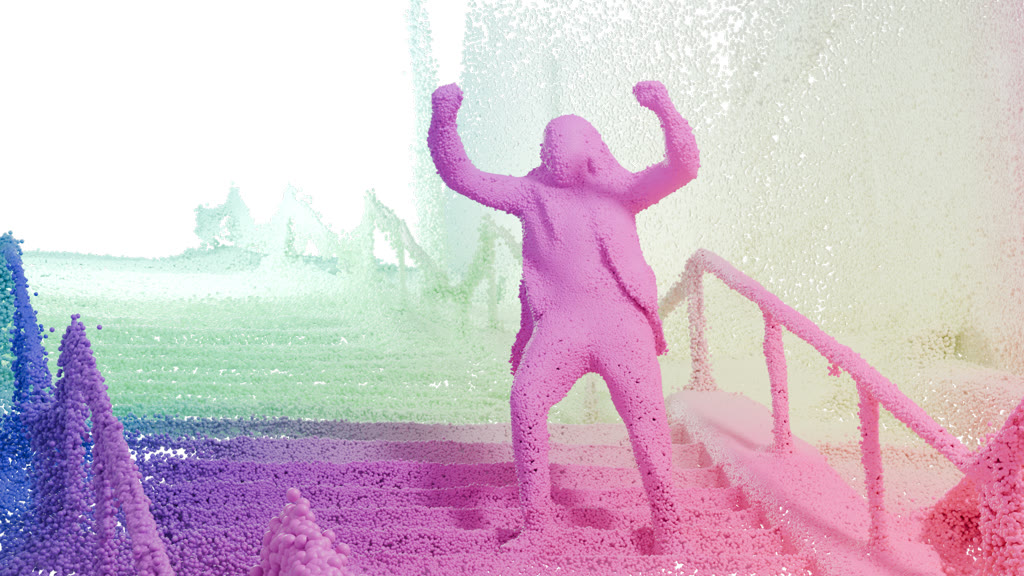}{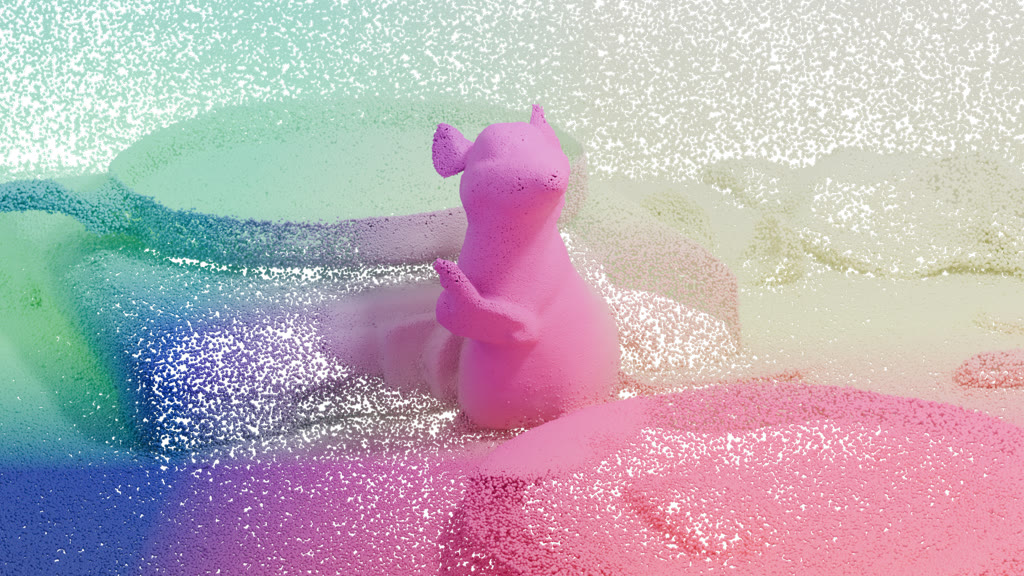}
    \noalign{\vspace{4pt}}
    \spblock{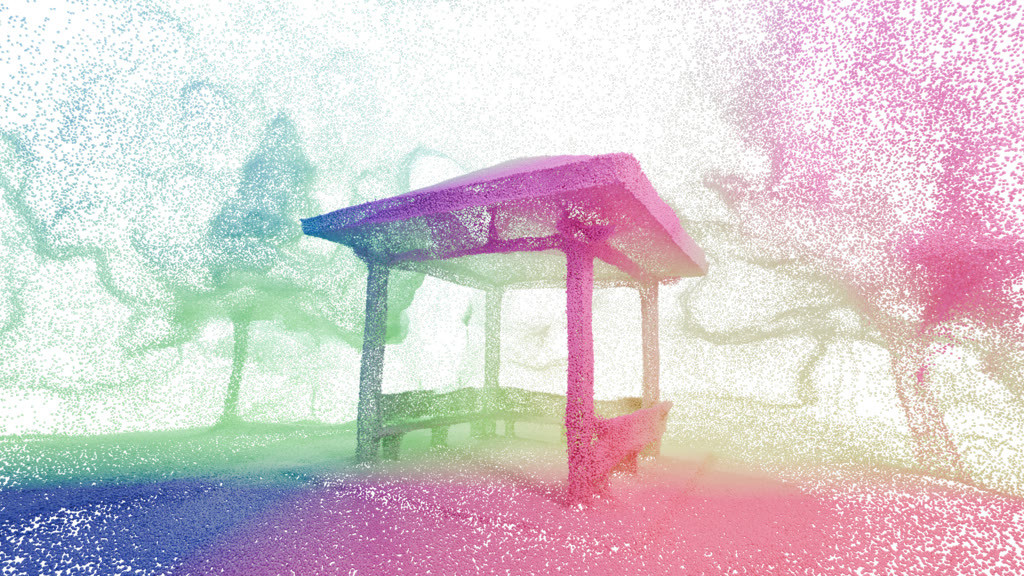}{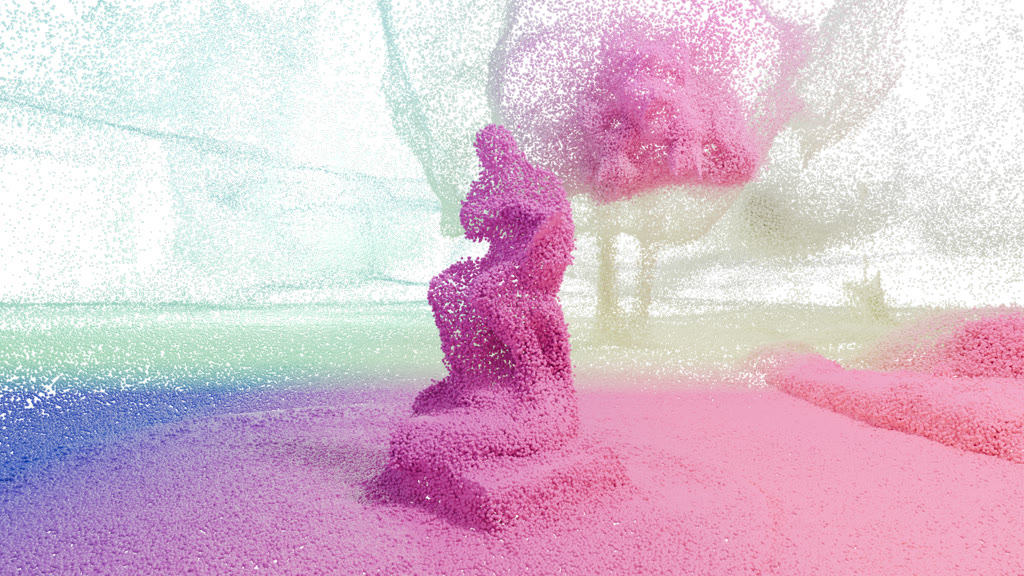}{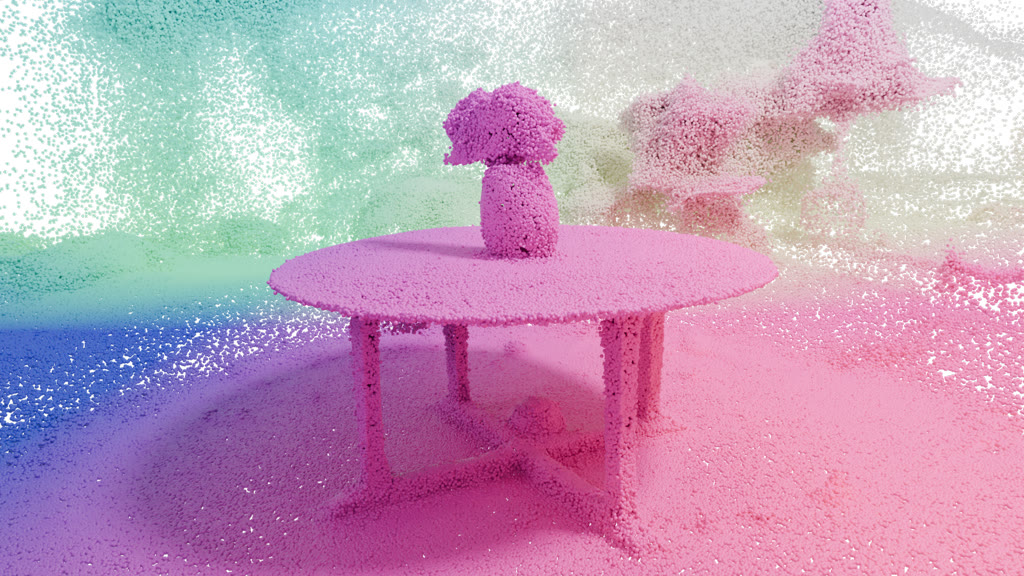}{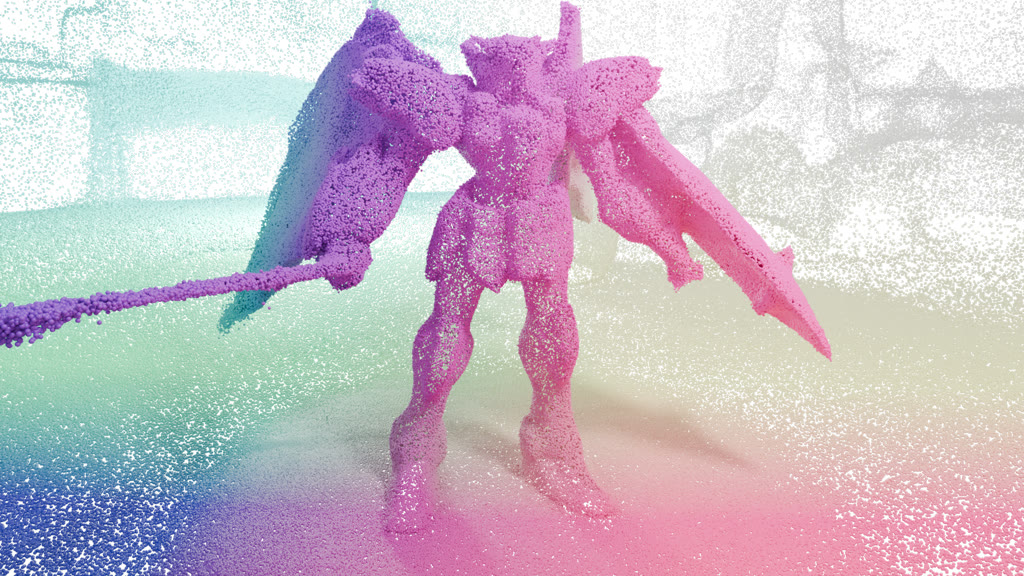}
  \end{tabular}
  \vspace{-4pt}
  \caption{\textbf{Single-view generations with \methodname.} All scenes are generated from a single input image. For each scene, the figure shows the input image, a set of $10^6$ points generated by our model, and the mesh that our generative mesher builds from these points, in a pure feed-forward fashion.}
  \label{fig:supp_sv_specialized}
\end{figure*}

\begin{figure*}[p]
  \centering
  \newlength{\mvw}\setlength{\mvw}{0.225\textwidth}%
  \setlength{\tabcolsep}{1pt}%
  \renewcommand{\arraystretch}{1.0}%
  \newcommand{\mvimg}[1]{\begin{minipage}[c]{\mvw}\includegraphics[width=\mvw,height=0.5625\mvw]{img/mv_showcase/#1}\end{minipage}}%
  \newcommand{\mvrow}[1]{\mvimg{#1/input.jpg} & \mvimg{#1/points.jpg} & \mvimg{#1/mesh_view1.jpg} & \mvimg{#1/mesh_view2.jpg} \\}%
  \begin{tabular}{@{}cccc@{}}
    \footnotesize Reference & \footnotesize Points & \footnotesize Mesh, view 1 & \footnotesize Mesh, view 2 \\[1pt]
    \mvrow{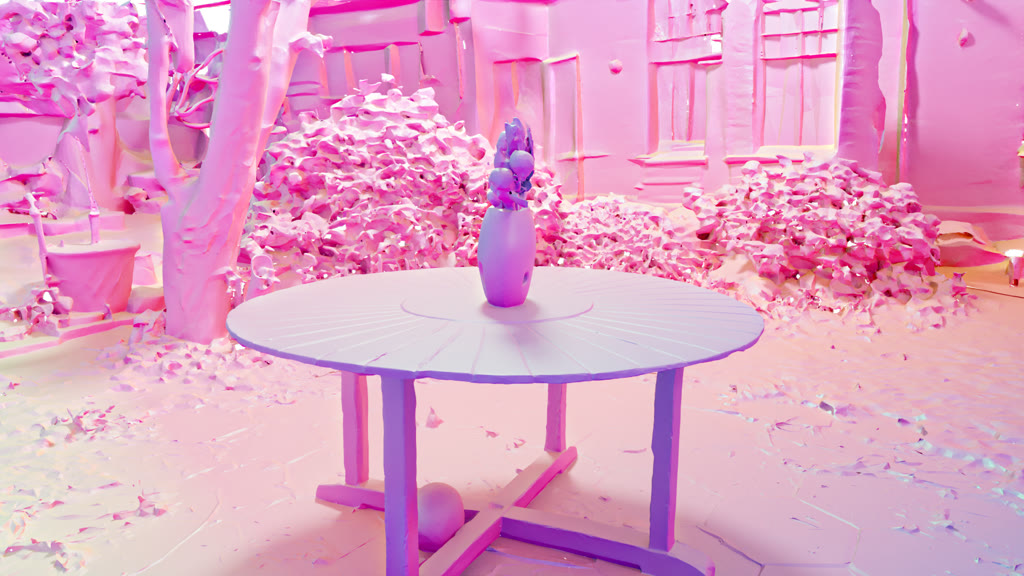}
    \mvrow{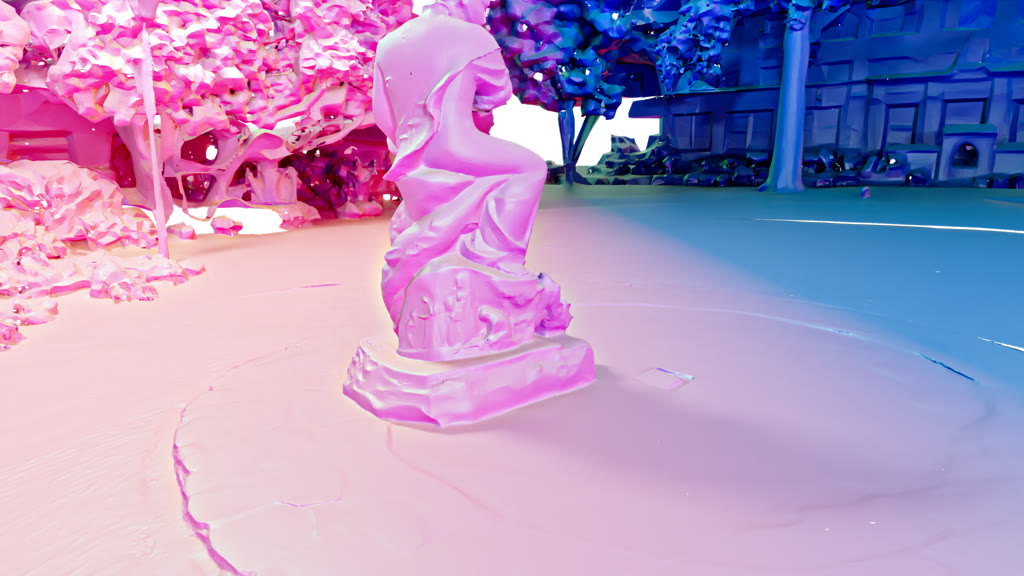}
    \mvrow{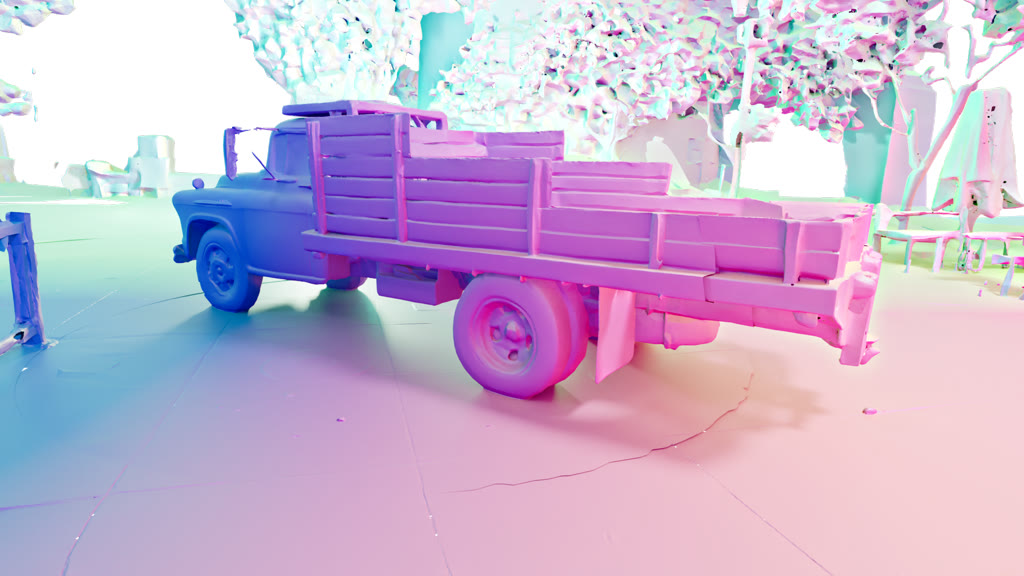}
    \mvrow{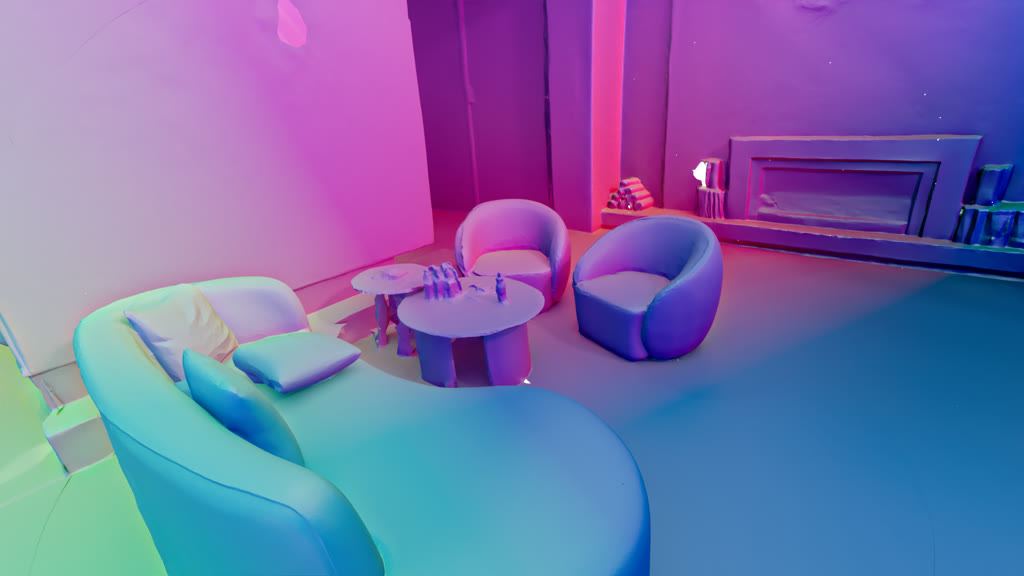}
    \mvrow{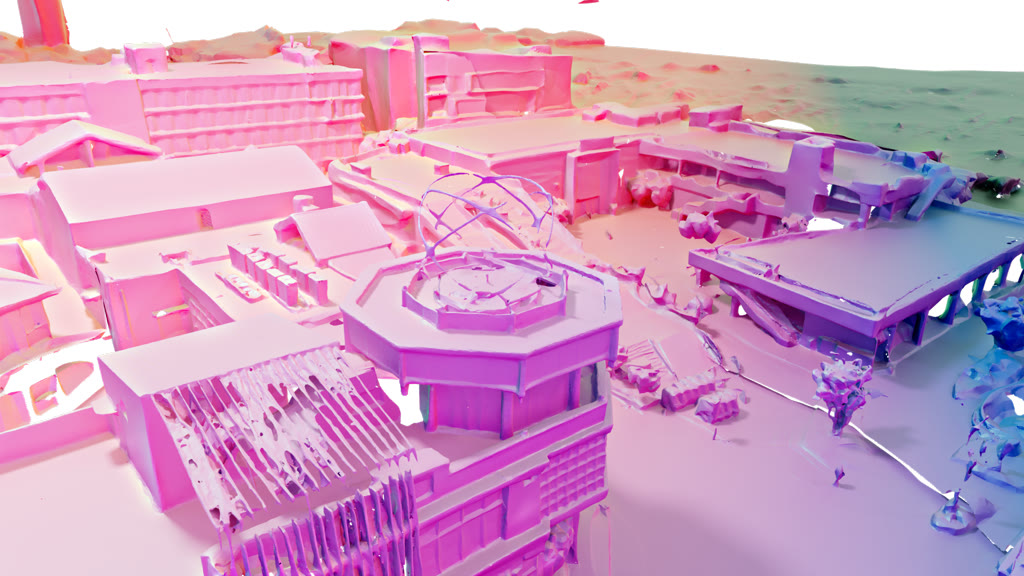}
    \mvrow{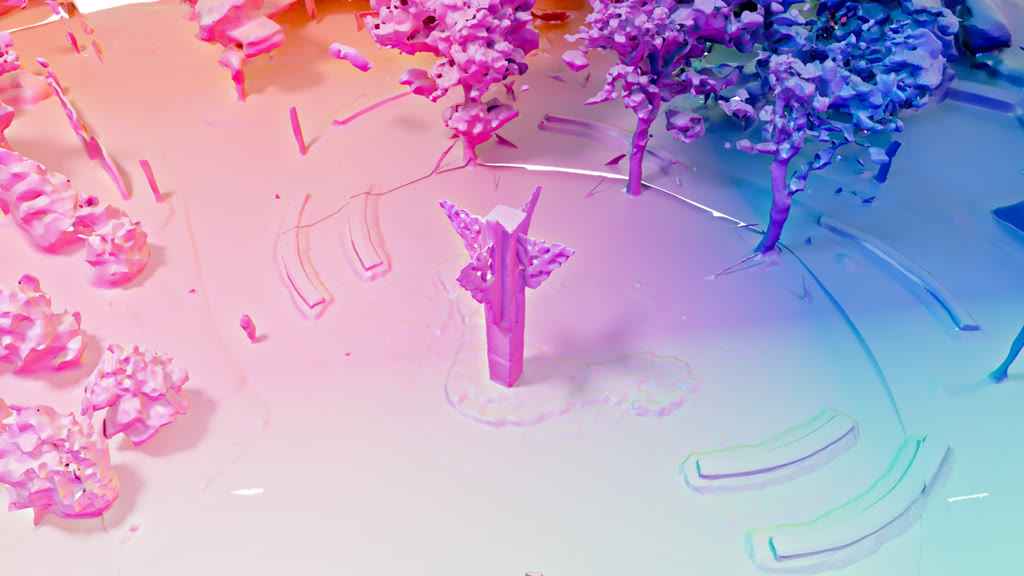}
    \mvrow{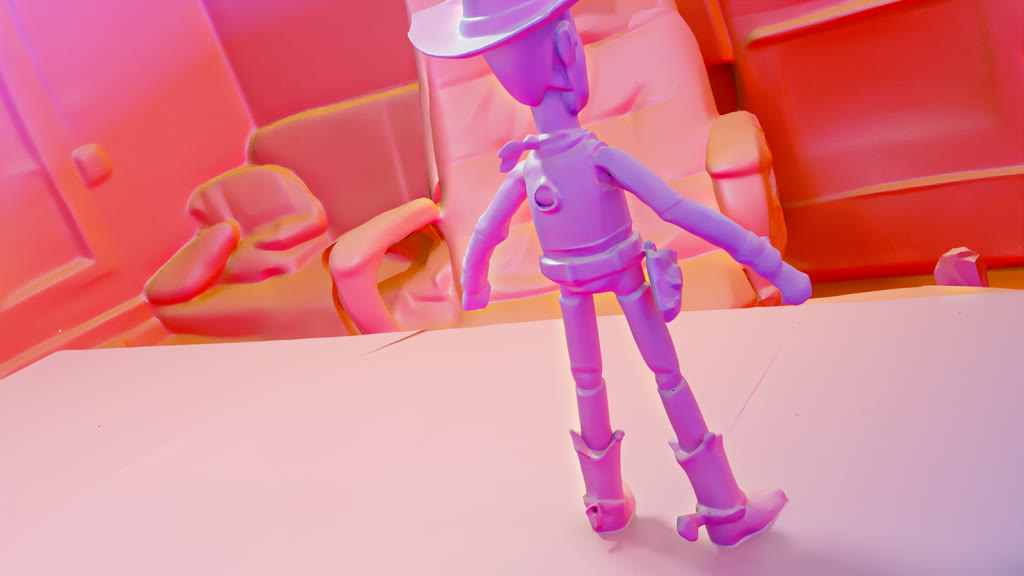}
    \mvrow{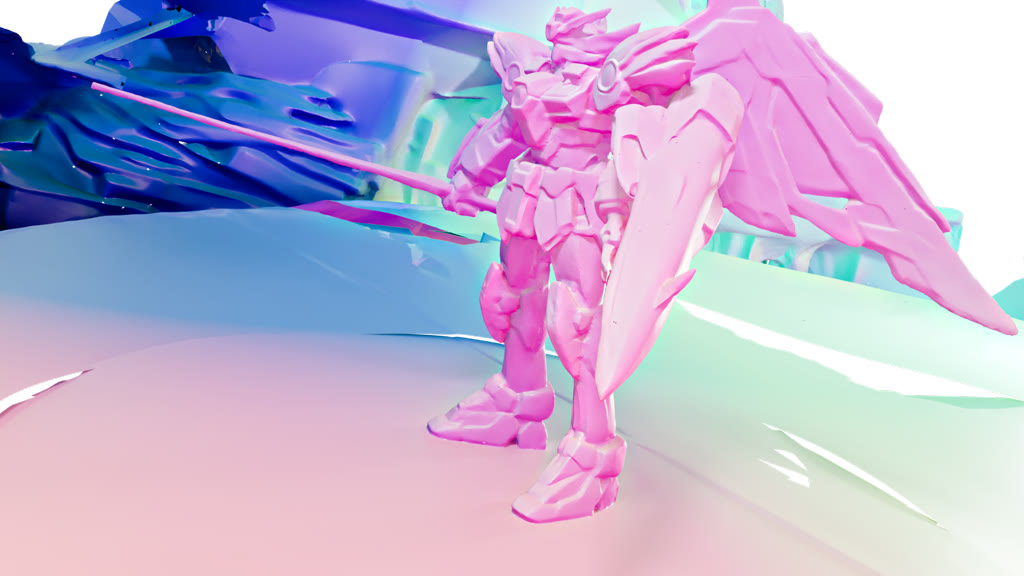}
    \mvrow{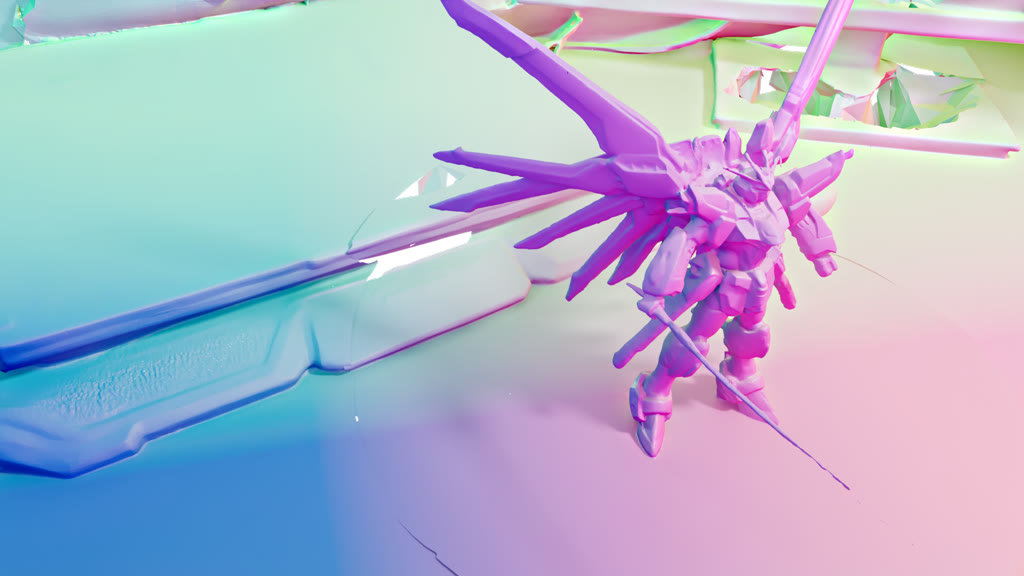}
  \end{tabular}
  \vspace{-4pt}
  \caption{\textbf{Multi-view generations with \methodname.} All scenes are generated from 16 unposed input images. For each scene, the figure shows one of the input images, a set of $10^6$ points generated by our model, and the mesh that our generative mesher builds from these points. The points are rendered from the viewpoint of the image shown, and the mesh from two of the input viewpoints.}
  \label{fig:multiview}
\end{figure*}

\begin{abstract}
We introduce LatentSurflo, a feed-forward model that reconstructs complete and sharp 3D scenes, unseen parts included, from one or more unposed images. 
LatentSurflo models a distribution over surface distributions via two coupled flow-matching models. 
First, conditioned on the input images, a latent flow generates a scene latent describing one coherent, plausible 3D scene, resolving geometric uncertainty once at the scene level. 
Second, conditioned on this latent, a point flow samples any number of 3D points on the encoded surface, avoiding the blur of deterministic decoders and the closing artifacts of implicit level sets. 
Finally, an image-conditioned generative mesher turns the sampled points into a detailed mesh. 
Across eight indoor and outdoor benchmarks from 1 to 16 views, LatentSurflo surpasses all global and scene-completion methods in accuracy and surface sharpness while substantially outperforming per-view pointmap models in completeness.
\end{abstract}

\section{Introduction}
\label{sec:intro}

From a single image, we easily imagine the hidden parts of a scene, in many plausible forms: the back of an object may be flat or curved, and the space behind it empty or cluttered.
This ability rests on an internal model of the world, learned from countless views of countless scenes. This model is compact, as it holds the places we have visited without storing every image of them, and generative, as it can picture what we have never seen.
A reconstruction model thus faces the same two problems: representing the world as it is, compactly and faithfully, and imagining, from one or a few images, how it could be.

Many representations address the first problem, with different trade-offs between compactness and fidelity.
Feed-forward reconstruction models predict one pointmap per input view~\cite{wang2024dust3r,leroy2024grounding,wang2025vggt,wang2026pi3,lin2025depth,keetha2026mapanything}: their output grows with the number of images, overlapping layers rarely agree on one surface, and unseen regions stay empty.
Volumetric representations~\cite{xiang2025trellis,wu2025direct3ds2,xiang2026trellis2} describe complete shapes, but their cost grows with the resolution and the extent of the scene, so they mostly target single objects.
Surface flow models, introduced in \surflo~\cite{guedon2026surflo}, describe a surface as the distribution of the points that lie on it~\cite{yang2019pointflow,cai2020shapegf,zhang2026geometrydistributions}: an encoder compresses the images into a fixed-size \emph{scene latent}, from which a flow samples any number of points, each along its own ordinary differential equation (ODE)~\cite{lipman2023flow}.

\begin{figure}[t]
  \centering
  \newcommand{\ambpanel}[6]{%
    \begin{scope}[shift={(#1,#2)}]
      \fill[#3, rounded corners=6pt] (0,0) rectangle (4.2,2.75);
      \node[anchor=north west, inner sep=2pt, font=\scriptsize\bfseries, text=#4] at (0.05,2.70) {#5};
      \draw[black!45, dashed, line width=0.6pt] (0.66,1.41) -- (1.62,2.05);
      \draw[black!45, dashed, line width=0.6pt] (0.66,0.99) -- (1.62,0.35);
      \filldraw[draw=pipeMint!70!black, fill=pipeMintLight, line width=0.5pt, line join=round]
        (0.30,1.2) -- (0.66,1.41) -- (0.66,0.99) -- cycle;
      #6
    \end{scope}%
  }
  \newcommand{\ambfront}[1]{\draw[#1, domain=0:1, samples=40, variable=\s]
    plot ({1.75-0.4*sin(180*\s)}, {0.4+1.6*\s});}
  \newcommand{\ambback}[2]{\draw[#2, domain=0:1, samples=40, variable=\s]
    plot ({1.75+#1*sin(180*\s)}, {0.4+1.6*\s});}
  \newcommand{\ambdots}[4]{%
    \foreach \i in {1,...,#1}{%
      \pgfmathsetmacro{\s}{0.04+0.92*rnd}%
      \pgfmathsetmacro{\w}{#2+(#3-#2)*rnd}%
      \pgfmathsetmacro{\j}{0.025*rand}%
      \fill[#4] ({1.75+\w*sin(180*\s)+\j}, {0.4+1.6*\s}) circle (0.034);
    }}
  \newcommand{\ambfrontdots}[1]{%
    \foreach \i in {1,...,#1}{%
      \pgfmathsetmacro{\s}{0.04+0.92*rnd}%
      \pgfmathsetmacro{\j}{0.02*rand}%
      \fill[pipeBrown] ({1.75-0.4*sin(180*\s)+\j}, {0.4+1.6*\s}) circle (0.034);
    }}
  \resizebox{\linewidth}{!}{%
  \begin{tikzpicture}[yscale=0.85]%
    \pgfmathsetseed{11}
    \ambpanel{0}{2.95}{pipeNeutralPanel}{black!80}{(a) One view, two plausible backs}{%
      \ambfront{pipeBrown, line width=1.2pt}
      \ambback{0.5}{hypA, line width=1.1pt, dashed}
      \ambback{1.6}{hypB, line width=1.1pt, dashed}
      \node[font=\scriptsize, text=pipeBrown, anchor=base] at (1.10,1.97) {seen};
      \node[font=\scriptsize\bfseries, text=hypA] at (2.50,1.20) {A};
      \node[font=\scriptsize\bfseries, text=hypB] at (3.55,1.20) {B};
      \node[font=\scriptsize, text=black!45, anchor=base] at (3.15,1.97) {unseen};
    }
    \ambpanel{4.4}{2.95}{pipePeachPanel}{pipeOrangeTitle}{(b) \surflo: one choice \emph{per point}}{%
      \ambback{0.5}{black!32, dashed, line width=0.6pt}
      \ambback{1.6}{black!32, dashed, line width=0.6pt}
      \ambfrontdots{16}
      \ambdots{46}{0.45}{1.65}{pipeBrown}
      \node[font=\scriptsize, text=pipeBrown, align=center] at (3.22,0.40) {points spread\\between A and B};
    }
    \ambpanel{0}{0}{pipeLavPanel}{pipeLavTitle}{(c) \methodname: one choice \emph{per scene}}{%
      \ambback{0.5}{black!32, dashed, line width=0.6pt}
      \ambback{1.6}{black!32, dashed, line width=0.6pt}
      \ambfrontdots{16}
      \ambdots{30}{0.49}{0.51}{hypA}
      \node[font=\scriptsize, text=hypA] at (3.22,0.30) {$\bz^{(1)} {\sim}\, p(\bz \mid \imgs)$};
    }
    \ambpanel{4.4}{0}{pipeLavPanel}{pipeLavTitle}{(d) \methodname: another sample}{%
      \ambback{0.5}{black!32, dashed, line width=0.6pt}
      \ambback{1.6}{black!32, dashed, line width=0.6pt}
      \ambfrontdots{16}
      \ambdots{46}{1.59}{1.61}{hypB}
      \node[font=\scriptsize, text=hypB] at (3.22,0.30) {$\bz^{(2)} {\sim}\, p(\bz \mid \imgs)$};
    }
  \end{tikzpicture}}%
  \vspace{-6pt}
  \caption{\textbf{Surface flows under ambiguity.}
    \textbf{(a)}~One view leaves the back of an object open.
    \textbf{(b)}~With a deterministic latent, each point of \surflo~\cite{guedon2026surflo} resolves the ambiguity alone, so the points spread between A and B.
    \textbf{(c, d)}~\methodname samples the latent: each sample, $\bz^{(1)}$ or $\bz^{(2)}$, gives one sharp completion.}
  \label{fig:ambiguity}
  \vspace{-6pt}%
\end{figure}
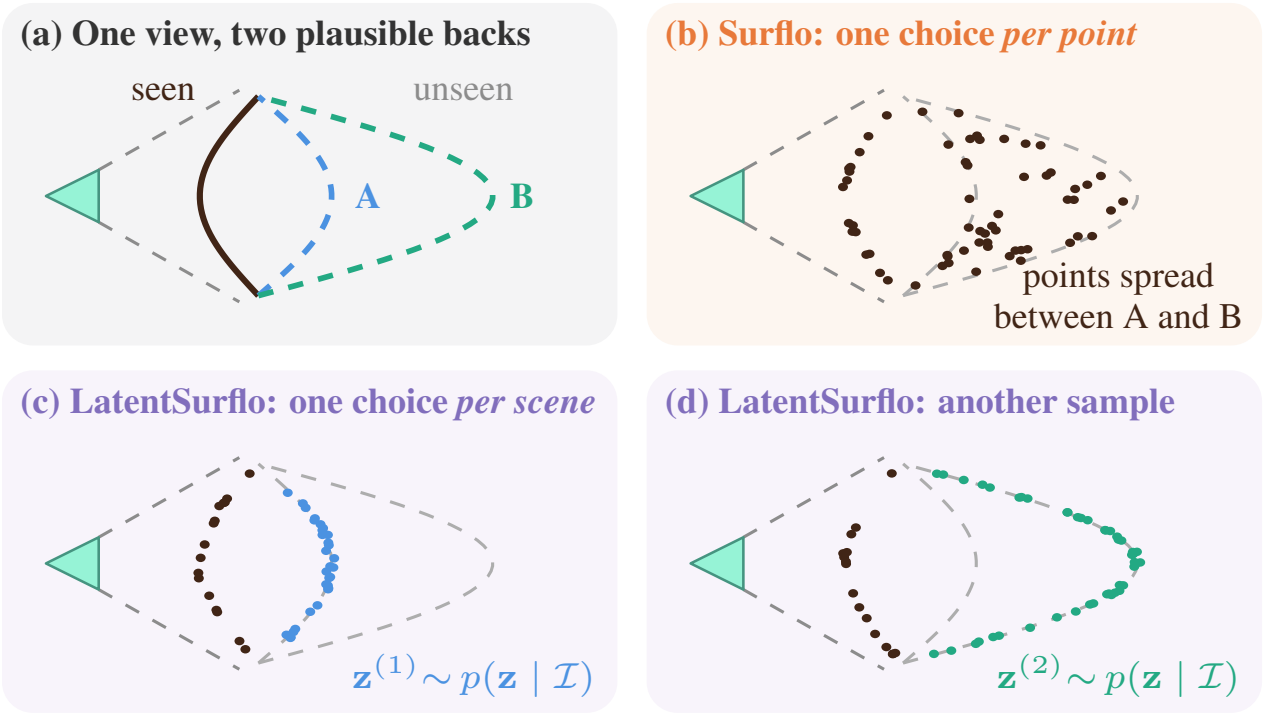

\surflo, however, leaves the second problem open.
Its scene latent is \emph{regressed} from the images, so it cannot express the many ways in which the scene could be: when several surfaces are plausible, the decoder samples their mixture, and ambiguous regions turn into thick, noisy geometry (\cref{fig:ambiguity,fig:comparison}).
The same ambiguity makes training difficult, as the encoder only learns through a per-point loss whose target is a mixture of surfaces.
Test-time guidance against the input views~\cite{guedon2026surflo} corrects only what the images show, at the cost of a per-scene optimization.

\begin{figure*}[t]
  \centering
  \newcommand{\pipetokens}[5]{%
    \foreach \i in {1,...,#3}{\foreach \j in {1,...,#4}{%
      \pgfmathsetmacro{\tokr}{rnd}%
      \fill[#5, rounded corners=0.6pt] ({#1+0.24*(\i-1)},{#2+0.24*(\j-1)}) rectangle ++(0.2,0.2);
    }}}
  \colorlet{pipeLavDark}{pipeLavTitle!60!black}
  \colorlet{pipeMintDark}{pipeMint!55!black}
  \resizebox{\textwidth}{!}{%
  \includegraphics[width=\textwidth]{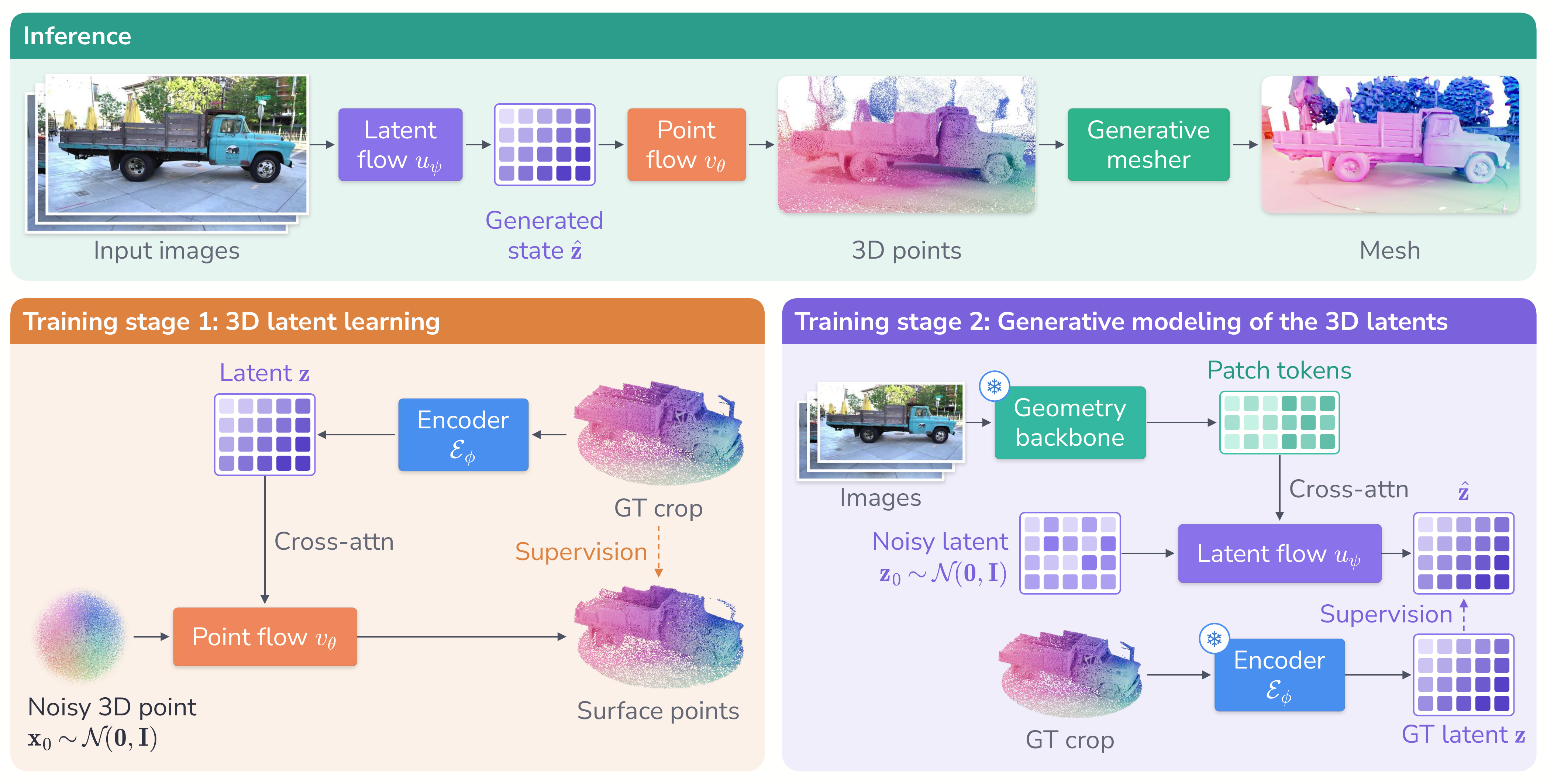}
  }%
  \vspace{-8pt}
  \caption{\textbf{Overview of \methodname.} This figure first presents the inference pipeline, then the two training stages of \methodname. 
  \textbf{Inference.} Conditioned on the input images, a latent flow first generates a scene latent that implicitly encodes the full structure of one plausible scene, unseen parts included.
  Conditioned on this latent, a 3D point flow model then decodes any number of 3D surface points through independent ODEs. Because the latent represents a single plausible scene, all 3D points agree on the same sharp surface, even in occluded and out-of-frustum regions. Finally, a feed-forward generative mesher converts the decoded points into a detailed surface mesh.
  \textbf{Training stage 1.} First, an autoencoder learns the latent space from crops of 3D scenes, using the 3D point flow as its decoder. Ground-truth crops consist of 3D points and normals sampled on the surface of the scene.
  \textbf{Training stage 2.} Then, a latent flow learns to generate latents conditioned on images. To supervise the latent flow, we compute ground-truth latents with our frozen encoder.
  }
  \label{fig:pipeline}
  \vspace{-6pt}%
\end{figure*}

In this work, we introduce \textbf{\methodname}, which addresses both problems with a generative model of scene latents, \ie a \emph{distribution over surface distributions}.
Two generative models share the task (\cref{fig:pipeline}).
A point flow reconstructs the scene in 3D, as in \surflo: it samples any number of points from a scene latent, each along its own ODE.
A latent flow \emph{imagines} the scene: given the images, it samples a latent describing one plausible scene, so independently decoded points agree on one thin surface.
\methodname thus samples a sharp scene from one image, unseen parts included, without test-time optimization (\cref{fig:supp_sv_specialized}).

Like latent generative models of 3D shapes~\cite{zhang2024clay,xiang2025trellis}, \methodname learns a latent space from 3D data and then generates latents from images, but it decodes them with a surface flow, which scales this recipe to full scenes.
A vector-set autoencoder~\cite{zhang20233dshape2vecset,chen2025dora}, trained on crops of real scenes, reads each latent with a point-flow decoder and a truncated signed distance field (TSDF) head.
A flow-matching transformer then generates these latents from images: since the targets are view-agnostic and encode the full ground-truth surface, the model naturally completes the regions that the input views miss.
Additionally, we introduce a \emph{generative mesher}, which extends TRELLIS.2~\cite{xiang2026trellis2} with multi-view conditioning branches and converts our decoded points into a detailed mesh.

Without any test-time optimization, \methodname produces much sharper and more coherent point clouds and meshes than \surflo.
On eight indoor and outdoor benchmarks, from a single view to 16, it is more accurate than all scene-completion and global methods, and more complete than per-view pointmap models, with the best F-score from 1 to 16 views.
Our contributions are as follows:
\begin{itemize}[topsep=2pt,itemsep=1pt,leftmargin=1.2em]
  \item We introduce \methodname, a model that predicts sharp scene geometry as a distribution of 3D points, conditioned on one or several images. Sampling the scene latent instead of regressing it like \surflo makes surfaces considerably sharper.
  \item Our autoencoder represents scene geometry in a fixed-size latent, from which a point flow decodes any number of points. Our representation naturally scales to full 3D scenes, unlike voxels and volumetric fields.
  \item \methodname completes occluded and out-of-frustum regions, is more accurate than scene-completion methods, and more complete than per-view pointmap models.
  \item The whole pipeline, meshing included, is entirely feed-forward, and our generative mesher produces detailed meshes of the full scene, even from a single image.
\end{itemize}

\section{Related Work}
\label{sec:related}

\noindent\textbf{Feed-forward 3D reconstruction.}
DUSt3R~\cite{wang2024dust3r} regresses the pointmaps of two images in a common frame, and MASt3R~\cite{leroy2024grounding} adds dense matching.
Follow-ups process more views with streaming memories~\cite{wang2024spann3r,wang2025cut3r}, in parallel~\cite{yang2025fast3r}, or in a single multi-view transformer~\cite{wang2025vggt,wang2026pi3,keetha2026mapanything,lin2025depth,wang2026vggtomega}.
Monocular models~\cite{wang2025moge,wang2025moge2,kong2026moge3} predict per-pixel geometry from one image, and generalizable Gaussian splatting and large reconstruction models predict per-pixel primitives from a few images~\cite{charatan2024pixelsplat,chen2024mvsplat,ye2025noposplat,hong2024lrm,zhang2024gslrm,ziwen2025longlrm}.
These outputs are accurate on what the images show, but tied to the input views.
A few methods summarize the scene in a single representation: CUT3R~\cite{wang2025cut3r} keeps a recurrent state, D4RT~\cite{zhang2026efficientlyd4rt} queries a scene representation for pixel-anchored points, NOVA3R~\cite{chen2026nova3r} decodes a fixed number of points from a latent, and \surflo~\cite{guedon2026surflo} any number of points with independent flows.
All are deterministic functions of the images, whereas \methodname samples a plausible latent.

\noindent\textbf{Ambiguity and generative reconstruction.}
Regression under ambiguity converges to an average of the possible outputs, which appears as blur~\cite{bishop1994mixture,mathieu2016deep,blau2018perception}, while generative models sample one output at a time~\cite{sohn2015learning,kohl2018probabilistic}.
The same holds in 3D, where regression blurs unobserved regions~\cite{huang2025spar3d,shabanov2026freerange}, and concurrent work~\cite{wang2026feedforward} recasts feed-forward pointmap models, which average ambiguity into blur, as multi-step flows.
\methodname instead generates one latent for the whole scene, unseen regions included, rather than per-view pointmaps.
Generative models also sample depth~\cite{saxena2023surprising,ke2024repurposing}, pointmaps and cameras~\cite{zhao2025diffusionsfm}, novel views from which geometry is reconstructed~\cite{chan2023genvs,gao2024cat3d,wu2024reconfusion}, or the tokens of a pretrained reconstruction model, decoded by its per-view heads~\cite{weijler2026latent,huang2026gen3r,jang2026repurposing}.
Others sample a 3D representation directly: completions of partial scans~\cite{zhang2022cgca,meng2025lt3sd}, voxel scenes conditioned on images~\cite{ren2024scube}, Gaussian scenes~\cite{szymanowicz2025bolt3d}, or overlapping chunks with an object prior~\cite{schmid2026genrecon}.
Closest to us, VolFill~\cite{ngo2026volfill} completes a scene from one image with a latent flow over sparse grids of unsigned distances, and LaRI~\cite{li2026lari} regresses layered pointmaps behind visible surfaces.
\methodname samples a latent of fixed size, whatever the extent of the scene and the number of views, and decodes it into any number of surface points and a mesh.

\noindent\textbf{Latent generative models of 3D shapes.}
Native 3D generators, mostly designed for single objects, sample a latent of the shape and decode it into a field.
Vector-set latents~\cite{zhang20233dshape2vecset,zhao2023michelangelo,zhang2024clay,chen2025dora,zhao2025hunyuan3d,li2025triposg} encode a shape into a fixed set of tokens decoded by cross-attention, while structured latents rely on sparse voxels~\cite{xiang2025trellis,he2025sparseflex,wu2025direct3ds2}.
TRELLIS.2~\cite{xiang2026trellis2} pairs a sparse voxel structure, which represents open and non-manifold surfaces, with a large flow model that generates detailed meshes from one image.
Built for single objects, it first generates this structure as a dense occupancy grid, whose cost grows cubically with the resolution and the extent of the scene.
Concurrent works adapt it to scenes: Yenphraphai~\etal~\cite{yenphraphai2026rome} with LoRA adapters and image features lifted to its voxels, and T3lescope~\cite{noguchi2026t3lescope} with attention from each voxel to the image tokens around its projections.
Our generative mesher conditions TRELLIS.2 differently and skips its dense first stage, since our decoded points directly give the sparse structure.
Scene-scale latents are typically voxel grids or triplanes~\cite{ren2024xcube,meng2025lt3sd,wu2024blockfusion,li2026worldgrow}, and NuiScene~\cite{lee2025nuiscene} encodes scene chunks as vector sets.
We adapt the vector-set autoencoder of Dora~\cite{chen2025dora} to scene crops, using a scalable point-flow decoder.

\noindent\textbf{Point clouds as distributions.}
Several works model a shape as a distribution in $\IR^3$ and sample its points independently.
PointFlow~\cite{yang2019pointflow} introduces a two-level model, with a distribution over shapes and a normalizing flow over the points of each shape, followed by ShapeGF~\cite{cai2020shapegf}, other flows~\cite{klokov2020dpf,kim2020softflow}, and diffusion models~\cite{luo2021diffusion}.
Geometry Distributions~\cite{zhang2026geometrydistributions} fit a flow to the surface of a single shape, and Shape Tokens~\cite{chang2024shapetokens} decode a token latent with a flow-matching density in 3D.
These works target objects, whereas \methodname reconstructs scenes from images.

\noindent\textbf{Reconstruction by optimization.}
Per-scene optimization of neural fields~\cite{mildenhall2020nerf,wang2021neus,yariv2021volume} or Gaussians~\cite{kerbl2023gaussian,guedon2024sugar,huang20242d,yu2024gaussian,zhang2024radegs,guedon2025milo,gomez2026gaussian} recovers detailed surfaces from dense captures, but is slow and fails with sparse views without priors~\cite{guedon2025matcha}.

\section{Method}
\label{sec:method}

Given $N \geq 1$ unposed images $\imgs = \{\bI_n\}_{n=1}^{N}$ of a scene, our goal is to sample any number of points on its surface $\scene \subset \IR^3$, including the parts that the images do not show.
\methodname first samples one plausible scene as a latent, then samples each point independently on the surface that this latent describes (\cref{fig:pipeline}).
Training has two stages (\cref{fig:pipeline}): an autoencoder first learns this latent space from 3D data (\cref{sec:ae}), then a latent flow learns to generate its latents from images (\cref{sec:latentflow}).

\subsection{Surface Flows Under Ambiguity}
\label{sec:why}
\begin{figure*}[t]
  \centering
  \newlength{\taw}\setlength{\taw}{0.162\textwidth}%
  \setlength{\tabcolsep}{1pt}%
  \renewcommand{\arraystretch}{1.0}%
  \newcommand{\taimg}[1]{\begin{minipage}[c]{\taw}\includegraphics[width=\taw,height=0.5625\taw]{img/orbit_fig/#1}\end{minipage}}%
  \newcommand{\tarow}[1]{\taimg{#1/input.jpg} & \taimg{#1/view1.jpg} & \taimg{#1/view2.jpg} & \taimg{#1/view3.jpg} & \taimg{#1/view4.jpg} & \taimg{#1/view5.jpg} \\}%
  \begin{tabular}{@{}cccccc@{}}
    \footnotesize Input & \footnotesize Mesh, input view & \multicolumn{3}{c}{\footnotesize Mesh, views around the foreground} & \footnotesize Mesh, view from above \\[1pt]
    \tarow{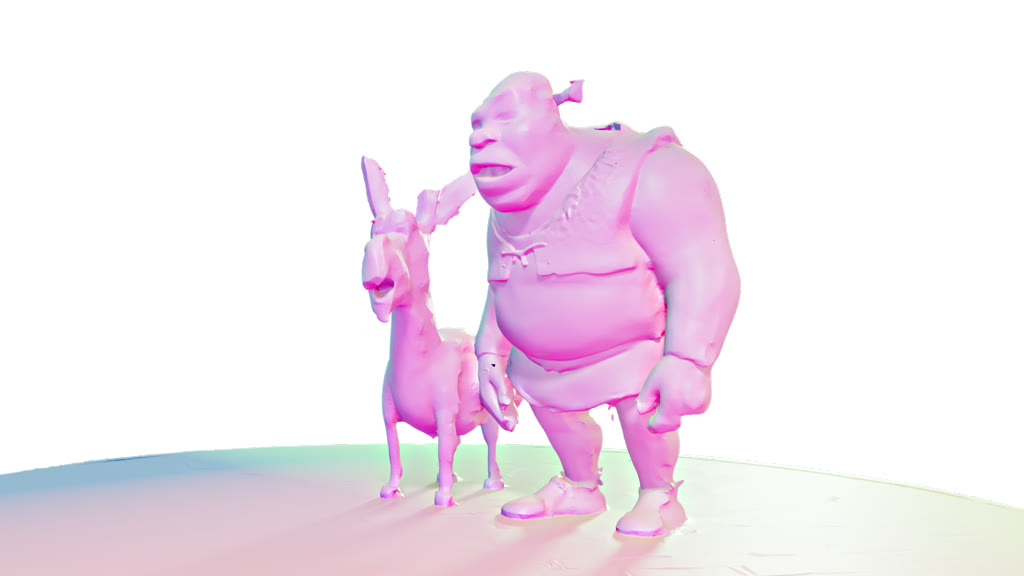}
    \tarow{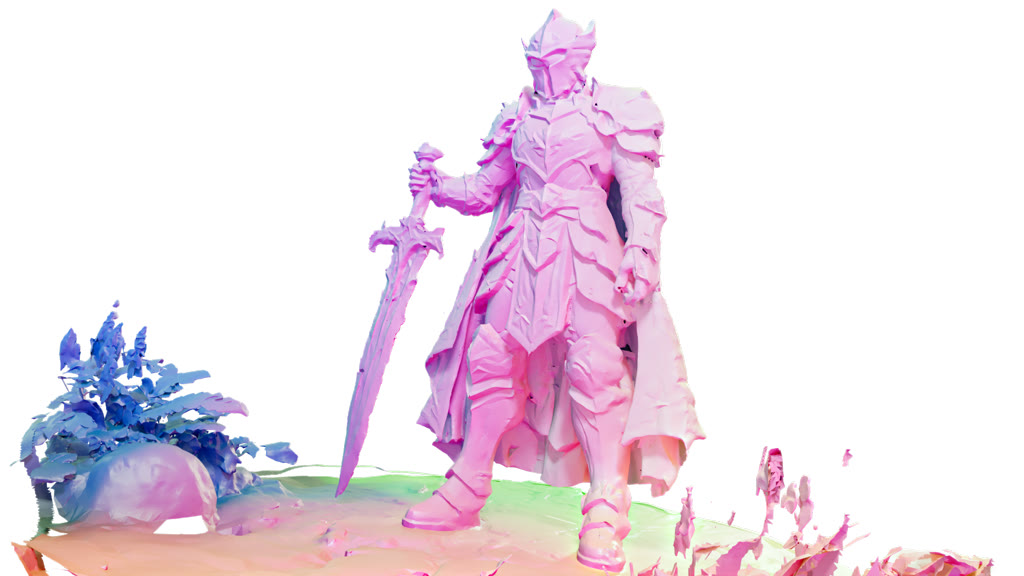}
    \tarow{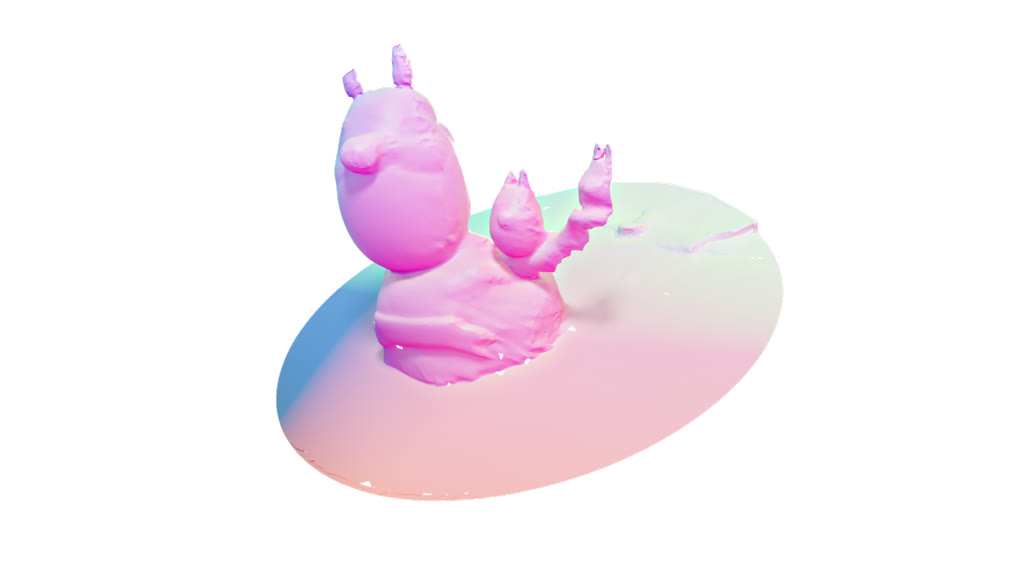}
    \tarow{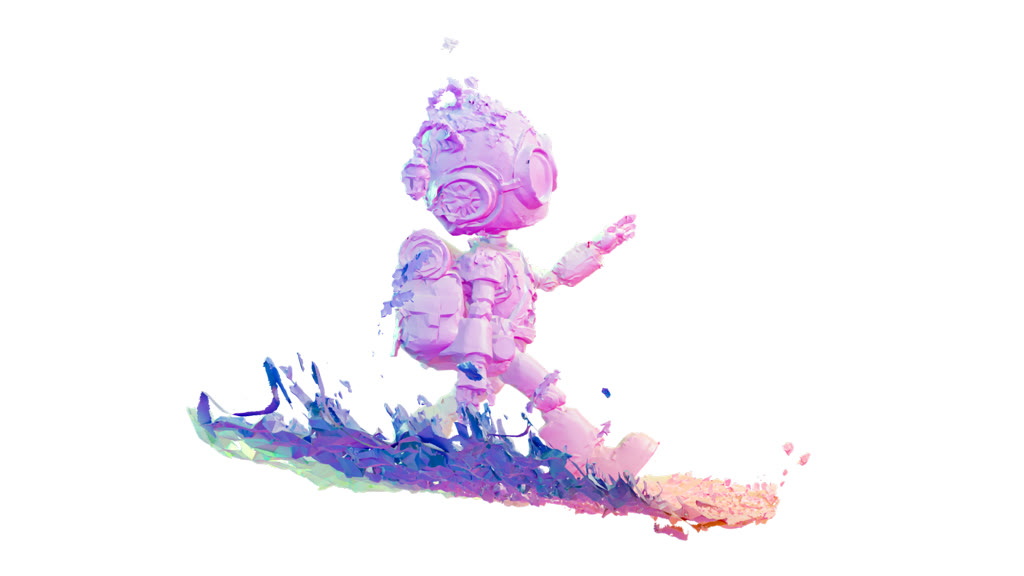}
    \tarow{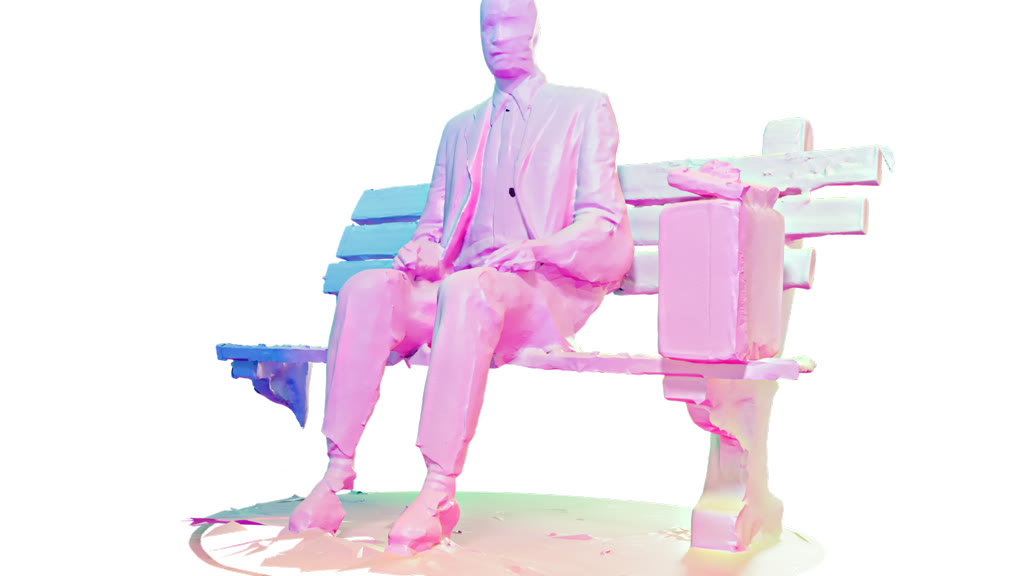}
    \tarow{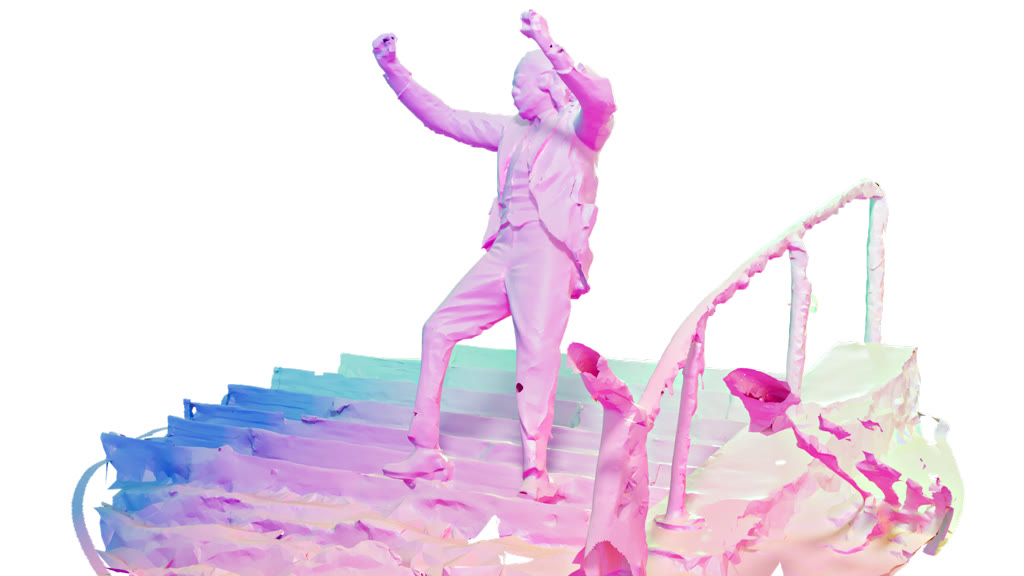}
  \end{tabular}
  \vspace{-4pt}
  \caption{\textbf{Single-view generations with \methodname, seen from all around.} For each scene, the figure shows the input image and the mesh seen from the input viewpoint, from three other viewpoints around the foreground, and from above. Our method generates plausible surfaces in occluded areas, such as the backs of the characters. For better visibility, the background is culled from the mesh.}
  \label{fig:turnaround}
\end{figure*}

\begin{figure*}[p]
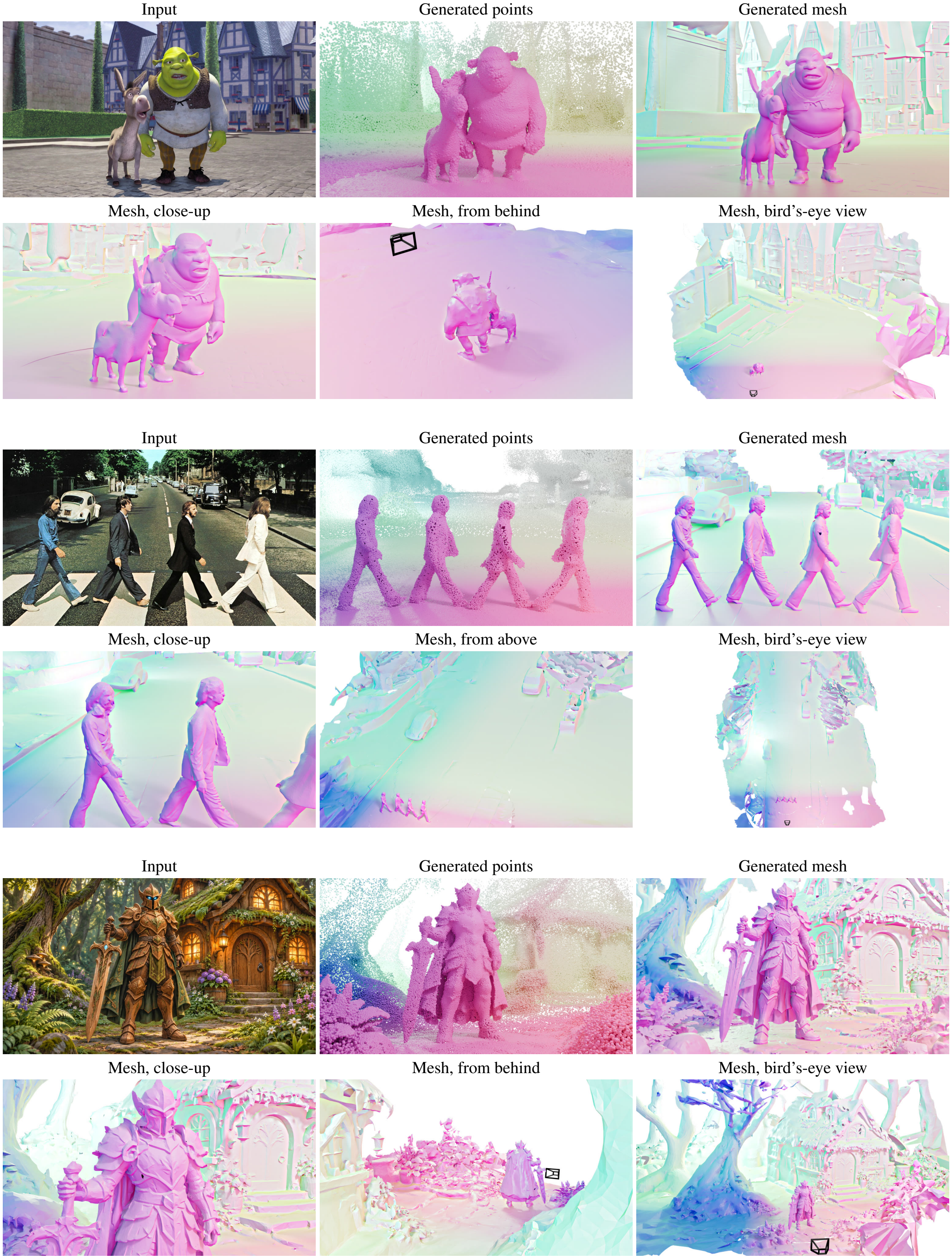

  \centering
  \newlength{\exw}\setlength{\exw}{0.30\textwidth}%
  \setlength{\tabcolsep}{1pt}%
  \renewcommand{\arraystretch}{1.0}%
  \newcommand{\eximg}[3]{\begin{minipage}[b]{\exw}\centering{\footnotesize\vphantom{Ag}#3}\par\nointerlineskip\vspace{1.5pt}%
      \IfFileExists{img/extrapolation_fig/#1/#2.jpg}%
        {\includegraphics[width=\exw,height=0.5625\exw]{img/extrapolation_fig/#1/#2.jpg}}%
        {\raisebox{\depth}{\phbox{\exw}{#1, #2}}}\end{minipage}}%
  \newcommand{\exscene}[2]{%
    \eximg{#1}{input}{Input} & \eximg{#1}{points}{Generated points} & \eximg{#1}{mesh}{Generated mesh} \\
    \eximg{#1}{closeup}{Mesh, close-up} & \eximg{#1}{back}{#2} & \eximg{#1}{birdseye}{Mesh, bird's-eye view} \\}%
  \begin{tabular}{@{}ccc@{}}
    \exscene{shrek}{Mesh, from behind} \noalign{\vspace{12pt}}
    \exscene{abbeyroad}{Mesh, from above} \noalign{\vspace{12pt}}
    \exscene{knight2}{Mesh, from behind}
  \end{tabular}
  \vspace{-4pt}
  \caption{\textbf{Extrapolation beyond the input view.} All scenes are generated from a single image. For each scene, the figure shows the input image, the generated points and mesh seen from the input viewpoint, and the mesh seen from close up, from behind or above, and from a bird's-eye view.}
  \label{fig:extrapolation}
\end{figure*}

\surflo decodes points from one deterministic latent. Under ambiguity, the points sample a blurry mixture of surfaces.
To solve this problem, we propose to first sample the latent.

\noindent\textbf{Flow matching.}
Flow matching~\cite{lipman2023flow,liu2023flow,albergo2023building} learns a velocity field $v(\bx, t \mid \bc)$ that transports a source distribution $p_0 = \calN(\mathbf{0},\bI)$ to a target $p_1(\cdot \mid \bc)$.
Given samples $\bx_0 \sim p_0$ and $\bx_1 \sim p_1(\cdot \mid \bc)$ and a time $t \in [0,1]$, the network regresses the velocity of the straight path $\xt = (1-t)\bx_0 + t\bx_1$:
\begin{equation}
  \calL_{\mathrm{FM}} = \IE_{t,\, \bx_0,\, (\bx_1, \bc)} \bigl\| v(\xt, t \mid \bc) - (\bx_1 - \bx_0) \bigr\|_2^2 \> .
  \label{eq:fm}
\end{equation}

\noindent\textbf{Effect of ambiguity.}
\surflo~\cite{guedon2026surflo} treats a surface $\scene$ as a distribution $p(\bx \mid \scene)$ supported on $\scene$.
A deterministic encoder compresses the images into a fixed-size scene latent $\bz = E(\imgs)$, and a flow decoder $v(\bx, t \mid \bz)$ transports each 3D point $\bx$ from noise onto the surface, along its own independent ODE.
When the images are ambiguous, different surfaces might share the same latent in the training set, so the decoder learns to sample their \emph{marginal}~\cite{lipman2023flow}
\begin{equation}
  p(\bx \mid \imgs) \;=\; \IE_{\scene \sim p(\scene \mid \imgs)} \bigl[\, p(\bx \mid \scene) \,\bigr] \> ,
  \label{eq:marginal}
\end{equation}
a mixture of all the surfaces compatible with the images, weighted by their plausibility.
A perfectly trained decoder learns to sample this mixture, since it is the solution of \cref{eq:fm}.
Each point falls on a surface drawn independently, and the points spread over all the possible surfaces (\cref{fig:ambiguity}b): small uncertainties, such as the depth of a surface seen from one view, become a thick shell, and larger ones, such as the shape of an occluded object, a diffuse fog (\cref{fig:comparison}).

\noindent\textbf{Two-step sampling.}
\Cref{eq:marginal} combines two sources of randomness: which surface produced the images, $p(\scene \mid \imgs)$, and where a point lies on this surface, $p(\bx \mid \scene)$.
\methodname separates them with two flows, and makes the scene latent $\bz$ a random variable that describes one scene:
\begin{equation}
  \bz \sim p_\psi(\bz \mid \imgs), \qquad \bx_m \overset{\text{i.i.d.}}{\sim} p_\theta(\bx \mid \bz) \> ,
  \label{eq:hierarchy}
\end{equation}
with $m = 1, \dots, M$. A \emph{latent flow} $\vlat$ samples a scene latent given the images, and a \emph{point flow} $\vpt$ samples points on the surface that this latent encodes: the surface is drawn once, and shared by all points.
Sampling a global latent before decoding outputs in parallel is a classical remedy~\cite{kaiser2018fast,li2024autoregressive}, also used to generate objects~\cite{yang2019pointflow,cai2020shapegf,luo2021diffusion,chang2024shapetokens}.
This requires each latent to describe a single surface, \ie the map from surfaces to latents must be injective.
The point flow then learns the distribution of exactly one surface, $p_\theta(\bx \mid \bz) = p(\bx \mid \scene)$, and all the ambiguity goes to the latent flow, which learns $p(\scene \mid \imgs)$ in latent space (\cref{fig:ambiguity}c,d).
Since different surfaces can produce the same images, the latent space is learned directly from 3D data~(\cref{sec:ae}). The latent flow then generates latents from images (\cref{sec:latentflow}).

\subsection{A Latent Space of Scene Geometry}
\label{sec:ae}

Vector-set autoencoders~\cite{zhang20233dshape2vecset,zhang2024clay,chen2025dora} compress a shape into a fixed set of tokens, without a grid, and decode each 3D query independently.
They are, however, trained on watertight, normalized objects, whereas scenes have open surfaces, large extents, and details at very different scales.
We start from Dora~\cite{chen2025dora}, pretrained on objects, and adapt it to \emph{crops} of real scenes: balls of arbitrary radius $r$ around a center $\bo \in \IR^3$, sampled randomly during training and mapped to the unit box of the autoencoder.
Since a latent has a fixed number of tokens, the encoder naturally learns to represent finer details with smaller crops.
A single model thus describes a scene at any resolution (\cref{sec:inference}).

\noindent\textbf{Encoder and readouts.}
As in Dora, an encoder compresses oriented points sampled on the ground-truth surface of a crop into latent tokens $\bz$ (\cref{sec:supp_ae}).
Self-attention layers process these tokens once per crop, and two modules read the result for each query point independently, through cross-attention.
The \emph{point-flow decoder} $\vpt(\xt, t \mid \bz) \in \IR^3$ predicts the velocity that transports a point $\xt$ onto the surface, as in \surflo.
The \emph{TSDF head} $\tsdf(\bx \mid \bz) \in [-1,1]$ predicts the truncated signed distance at a point $\bx$ near the surface.

\noindent\textbf{Role of each readout.}
The point flow finds the surface explicitly: each point reaches it along its own ODE, at a cost that grows with the number of points, not with the volume of the scene.
A TSDF describes the surface implicitly, and its zero level can only be found by evaluating it densely over the volume.
The point flow is also much more accurate than the level set of the TSDF extracted from the same latent (\cref{sec:pointflow}).
Still, we keep the TSDF head of Dora, as it provides a normal for each point, read from its gradient. These normals are smoother and more accurate than the normals flowed by \surflo. Coupled with the point flow, the TSDF can be meshed locally around the decoded points, enabling more efficient meshing than dense evaluation over the volume (\cref{sec:inference}).
More importantly, the TSDF head helps train the point flow, whose velocity near the surface is aligned with the TSDF gradient: the two objectives are closely related, so we initialize the point-flow readout from the pretrained TSDF head.
Finally, the TSDF loss acts as an implicit regularizer on the self-attention layers shared by both readouts, which stabilizes training and gives sharper, finer geometry near the surface (\cref{sec:supp_ae}).

\begin{table*}[t]
  \caption{\textbf{Single-view reconstruction with scene completion.} F-score (F1), precision (P), and recall (R) at $\tau = 0.1\%$ and $0.3\%$ of the diagonal $d$ of the ground truth, and spread (Spr., in $10^{-3}\,d$), averaged over the benchmarks with a pseudo ground truth (Tanks and Temples, Mip-NeRF~360, DeepBlending, BlendedMVS, and held-out scenes of DL3DV-10K-Meshed, never seen in training) or a measured or synthetic one (DTU, ML-Hypersim, and SCRREAM). Rank is the mean rank over benchmarks and metrics. Ours uses VGGT-$\Omega$ as its backbone, and Ours (VGGT) uses VGGT instead. \oursmoge is conditioned on additional MoGe-3~\cite{kong2026moge3} tokens. \colorbox{tableone}{Best}, \colorbox{tabletwo}{second}, and \colorbox{tablethree}{third}.}
  \label{tab:sv_completion}
  \centering
  \scriptsize
  \setlength{\tabcolsep}{2.4pt}
  \begin{tabularx}{\textwidth}{@{}l YYYYYYYY YYYYYYYY}
    \toprule
    & \multicolumn{8}{c}{\textit{Pseudo ground truth from dense views}} & \multicolumn{8}{c}{\textit{Measured or synthetic ground truth}} \\
    \cmidrule(lr){2-9}\cmidrule(lr){10-17}
    & \multicolumn{3}{c}{$\tau = 0.1\%$} & \multicolumn{3}{c}{$\tau = 0.3\%$} & & & \multicolumn{3}{c}{$\tau = 0.1\%$} & \multicolumn{3}{c}{$\tau = 0.3\%$} & & \\
    \cmidrule(lr){2-4}\cmidrule(lr){5-7}\cmidrule(lr){10-12}\cmidrule(lr){13-15}
    Method & F1$\uparrow$ & P$\uparrow$ & R$\uparrow$ & F1$\uparrow$ & P$\uparrow$ & R$\uparrow$ & Spr.$\downarrow$ & Rank$\downarrow$ & F1$\uparrow$ & P$\uparrow$ & R$\uparrow$ & F1$\uparrow$ & P$\uparrow$ & R$\uparrow$ & Spr.$\downarrow$ & Rank$\downarrow$ \\
    \hline
    NOVA3R~\cite{chen2026nova3r}    & 6.6 & 5.5 & 11.9 & 19.7 & 19.2 & 34.6 & 0.85 & 4.7 & 9.4 & 8.4 & 12.2 & 23.6 & 24.3 & \tbest 38.4 & 1.10 & 4.4 \\
    VolFill~\cite{ngo2026volfill}   & 5.6 & 5.3 & 8.0 & 18.9 & 19.0 & 25.6 & 1.16 & 5.7 & 7.6 & 5.8 & 12.9 & 25.8 & 20.5 & \sbest 42.5 & 1.21 & 4.3 \\
    \surflo~\cite{guedon2026surflo} & 14.3 & 10.3 & \best 27.0 & \best 40.7 & 30.7 & \best 70.7 & 0.99 & \tbest 2.8 & 9.7 & 6.8 & \best 19.6 & \tbest 30.5 & 21.3 & \best 70.3 & 1.16 & \tbest 3.6 \\
    \hline
    Ours (VGGT)                     & \tbest 14.8 & \tbest 16.1 & 14.7 & \sbest 38.1 & \tbest 41.0 & \sbest 37.7 & \tbest 0.35 & \tbest 2.8 & \tbest 12.2 & \tbest 13.4 & 12.0 & 28.5 & \tbest 29.6 & 29.2 & \sbest 0.39 & 3.7 \\
    \textbf{Ours}                   & \sbest 15.8 & \best 18.2 & \tbest 15.2 & \tbest 37.9 & \best 42.4 & \tbest 36.3 & \sbest 0.34 & \best 2.4 & \best 13.9 & \best 14.7 & \tbest 14.0 & \sbest 33.1 & \sbest 33.8 & 34.2 & \sbest 0.39 & \best 2.5 \\
    \textbf{\oursmoge}              & \best 16.0 & \sbest 18.0 & \sbest 15.4 & 37.7 & \sbest 42.1 & 35.8 & \best 0.33 & \sbest 2.5 & \best 13.9 & \sbest 14.6 & \sbest 14.1 & \best 33.8 & \best 34.1 & 35.2 & \best 0.37 & \best 2.5 \\
    \hline
  \end{tabularx}
  \vspace{-6pt}%
\end{table*}

\noindent\textbf{Training.}
Scenes are open surfaces, so the TSDF head is supervised with sign-agnostic labels~\cite{atzmon2020sal} built from the oriented ground-truth points.
The point-flow decoder is trained with \cref{eq:fm}, from a single Gaussian source to target points sampled on the ground-truth surface of the crop.
A single Gaussian is enough (\cref{tab:autoencoder}): unlike \surflo, whose sources are centered on the pointmaps of a geometry backbone~\cite{guedon2026surflo}, our source does not depend on the backbone.

\subsection{Generating the Latent from Images}
\label{sec:latentflow}
\begin{figure}[t]
\centering
\begin{minipage}[t]{0.48\linewidth}\centering
\begin{tikzpicture}[baseline=(ax.north)]
\begin{polaraxis}[spider axis, name=ax,  width=1.85cm, height=1.85cm,
  xtick={0,45,90,135,180,225,270,315}, xticklabels={}]
\node[spider label, anchor=270] at (axis cs:90,1.17) {SCRREAM};
\node[spider label, anchor=225] at (axis cs:45,1.17) {Mip-NeRF};
\node[spider label, anchor=180] at (axis cs:0,1.17) {DTU};
\node[spider label, anchor=135] at (axis cs:315,1.17) {BMVS};
\node[spider label, anchor=90] at (axis cs:270,1.17) {Hypersim};
\node[spider label, anchor=45] at (axis cs:225,1.17) {DeepBl.};
\node[spider label, anchor=0] at (axis cs:180,1.17) {TNT};
\node[spider label, anchor=315] at (axis cs:135,1.17) {DL3DV};
\addplot[spiderSurflo] coordinates {(90,0.5942) (45,1.0000) (0,0.7081) (315,0.8062) (270,0.7338) (225,0.9043) (180,0.8134) (135,0.8683) (90,0.5942)};
\addplot[spiderVolFill] coordinates {(90,0.6375) (45,0.3810) (0,0.7477) (315,0.3519) (270,0.3704) (225,0.4454) (180,0.2776) (135,0.3146) (90,0.6375)};
\addplot[spiderNOVAThreeR] coordinates {(90,1.0000) (45,0.5914) (0,0.1719) (315,0.3129) (270,0.5433) (225,0.5117) (180,0.2951) (135,0.3867) (90,1.0000)};
\addplot[spiderOurs] coordinates {(90,0.9232) (45,0.8329) (0,1.0000) (315,1.0000) (270,1.0000) (225,1.0000) (180,1.0000) (135,1.0000) (90,0.9232)};
\end{polaraxis}
\node[spider title, yshift=-0.4em] at (ax.south |- current bounding box.south) {F-score};
\end{tikzpicture}
\end{minipage}
\hfill
\begin{minipage}[t]{0.48\linewidth}\centering
\begin{tikzpicture}[baseline=(ax.north)]
\begin{polaraxis}[spider axis, name=ax,  width=1.85cm, height=1.85cm,
  xtick={0,45,90,135,180,225,270,315}, xticklabels={}]
\node[spider label, anchor=270] at (axis cs:90,1.17) {SCRREAM};
\node[spider label, anchor=225] at (axis cs:45,1.17) {Mip-NeRF};
\node[spider label, anchor=180] at (axis cs:0,1.17) {DTU};
\node[spider label, anchor=135] at (axis cs:315,1.17) {BMVS};
\node[spider label, anchor=90] at (axis cs:270,1.17) {Hypersim};
\node[spider label, anchor=45] at (axis cs:225,1.17) {DeepBl.};
\node[spider label, anchor=0] at (axis cs:180,1.17) {TNT};
\node[spider label, anchor=315] at (axis cs:135,1.17) {DL3DV};
\addplot[spiderSurflo] coordinates {(90,0.4156) (45,0.3424) (0,0.3956) (315,0.4621) (270,0.1507) (225,0.6751) (180,0.2286) (135,0.2292) (90,0.4156)};
\addplot[spiderVolFill] coordinates {(90,0.4358) (45,0.2617) (0,0.3951) (315,0.3028) (270,0.1181) (225,0.6094) (180,0.3011) (135,0.1779) (90,0.4358)};
\addplot[spiderNOVAThreeR] coordinates {(90,0.6684) (45,0.3276) (0,0.2648) (315,0.3860) (270,0.2513) (225,0.7985) (180,0.3752) (135,0.3439) (90,0.6684)};
\addplot[spiderOurs] coordinates {(90,1.0000) (45,1.0000) (0,1.0000) (315,1.0000) (270,1.0000) (225,1.0000) (180,1.0000) (135,1.0000) (90,1.0000)};
\end{polaraxis}
\node[spider title, yshift=-0.4em] at (ax.south |- current bounding box.south) {Spread};
\end{tikzpicture}
\end{minipage}
\par\smallskip
\begin{tikzpicture}
\begin{axis}[hide axis, scale only axis, xmin=0, xmax=1, ymin=0, ymax=1, width=1mm, height=1mm, legend columns=-1,
  legend style={draw=none, font=\scriptsize, at={(0.5,0.5)}, anchor=center, column sep=0.3em,
    /tikz/every odd column/.append style={column sep=0.2em}, /tikz/every even column/.append style={column sep=0.6em}}]
\addlegendimage{spiderOurs}
\addlegendentry{Ours}
\addlegendimage{spiderSurflo}
\addlegendentry{\surflo}
\addlegendimage{spiderNOVAThreeR}
\addlegendentry{NOVA3R}
\addlegendimage{spiderVolFill}
\addlegendentry{VolFill}
\end{axis}
\end{tikzpicture}
\par\vspace{-8pt}
\caption{\textbf{Single-view reconstruction per benchmark.} F-score at $\tau = 0.1\%$ of $d$ and spread, for the completion methods of \cref{tab:sv_completion}. Each axis is normalized by the best method on that benchmark, at 1 (the lowest value for the spread).}
\label{fig:spider_sv}
  \vspace{-6pt}%
\end{figure}
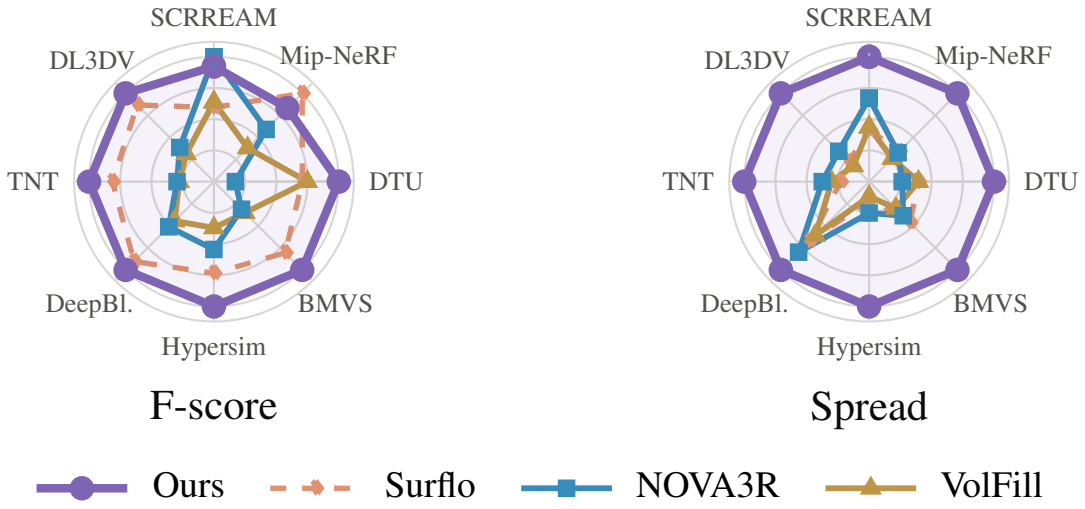

Once the autoencoder is trained, a flow-matching transformer $\vlat(\bz_\tau, \tau \mid \cond, \bo, r)$ learns $p_\psi(\bz \mid \imgs)$, with its own time $\tau$.
It transports high-dimensional Gaussian noise $\bz_0$ to the encodings $\bz_1$ of ground-truth crops (\cref{sec:supp_lf}).
Since the ground truth comes from a dense capture, these latents include surfaces that the input views miss, which the latent flow learns to complete.

\noindent\textbf{Conditioning.}
The images are encoded by a frozen multi-view backbone~\cite{wang2026vggtomega,wang2025vggt}, whose patch tokens form the conditioning $\cond$.
To locate its patch relative to the crop, each token receives a \emph{crop-aware positional encoding}: a Fourier encoding~\cite{tancik2020fourier} of the 3D point predicted at the center of the patch, expressed in the coordinates of the normalized crop.

\noindent\textbf{Architecture.}
The transformer has 16 blocks of width 768, each with self-attention among the latent tokens, cross-attention to the conditioning tokens, and an MLP, modulated by the time $\tau$ and the crop radius $r$ through adaLN-zero~\cite{peebles2023scalable}.
The conditioning is randomly dropped during training, enabling classifier-free guidance~\cite{ho2021classifier} at inference.

\noindent\textbf{Ordered latent slots.}
Vector-set latents are unordered, so the network must decide which noise token becomes which target token.
We give the tokens a canonical order with a nested sorting along each axis of their \emph{anchors}, the input points from which the encoder computes them~\cite{chen2025dora} (\cref{sec:supp_lf}).
This order gives noise tokens a positional encoding and a free pairing with target tokens, which slightly improves accuracy (\cref{tab:ablations}).

\noindent\textbf{Training.}
The latent flow is trained for 400K iterations with \cref{eq:fm} in latent space, on crops with random centers and radii. Each training item contains 1 to 16 views.

\subsection{Sampling and Meshing}
\label{sec:inference}
\begin{table*}[t]
  \caption{\textbf{Multi-view reconstruction from 2 to 16 unposed views.} \textbf{Top:} F-score at $\tau = \tauMV$ and $0.3\%$ of $d$ (F1$_{0.1}$, F1$_{0.3}$) and spread (Spr., in $10^{-3}\,d$), averaged over six benchmarks. Precision and recall are detailed per benchmark in \cref{fig:spider_mv}. \textbf{Bottom:} normal accuracy on the four benchmarks with ground-truth normals (Err.: median angular error, Comp.: median angular error from the ground truth, NR$_{20}$: share of ground-truth points with an accurate normal, details in \cref{sec:supp_eval}). Pointmaps are merged by depth fusion. Rank is the mean rank over view counts, benchmarks, and metrics, in each part. Ours and its variants as in \cref{tab:sv_completion}.}
  \label{tab:mv_global}
  \centering
  \scriptsize
  \setlength{\tabcolsep}{2.4pt}
  \begin{tabularx}{\textwidth}{@{}l YYY YYY YYY YYY Y}
    \toprule
    & \multicolumn{3}{c}{2 views} & \multicolumn{3}{c}{4 views} & \multicolumn{3}{c}{8 views} & \multicolumn{3}{c}{16 views} & \\
    \cmidrule(lr){2-4}\cmidrule(lr){5-7}\cmidrule(lr){8-10}\cmidrule(lr){11-13}
    Method & F1$_{0.1}$$\uparrow$ & F1$_{0.3}$$\uparrow$ & Spr.$\downarrow$ & F1$_{0.1}$$\uparrow$ & F1$_{0.3}$$\uparrow$ & Spr.$\downarrow$ & F1$_{0.1}$$\uparrow$ & F1$_{0.3}$$\uparrow$ & Spr.$\downarrow$ & F1$_{0.1}$$\uparrow$ & F1$_{0.3}$$\uparrow$ & Spr.$\downarrow$ & Rank$\downarrow$ \\
    \hline
    VGGT~\cite{wang2025vggt} + fusion               & 13.3 & 31.9 & \best 0.27 & 16.2 & 39.9 & \best 0.30 & 19.4 & 46.5 & 0.34 & 20.0 & 49.5 & 0.35 & 4.2 \\
    VGGT-$\Omega$~\cite{wang2026vggtomega} + fusion & 13.1 & 30.8 & \sbest 0.28 & 15.6 & 38.0 & \best 0.30 & 19.7 & 46.3 & 0.35 & 20.4 & 48.9 & 0.36 & 4.4 \\
    DA3~\cite{lin2025depth} + fusion                & 8.0 & 20.3 & \sbest 0.28 & 11.0 & 27.7 & 0.33 & 14.5 & 36.0 & 0.36 & 15.1 & 38.4 & 0.37 & 6.2 \\
    \surflo~\cite{guedon2026surflo}                 & 15.7 & 42.0 & 1.00 & 17.4 & 45.6 & 0.99 & 19.6 & 48.5 & 1.00 & 21.1 & 51.1 & 1.00 & 5.3 \\
    \hline
    Ours (VGGT)                                     & \best 19.4 & \best 43.6 & 0.29 & \best 25.1 & \best 51.6 & \best 0.30 & \sbest 28.8 & \best 56.8 & \sbest 0.32 & \tbest 31.9 & \best 59.8 & \tbest 0.31 & \sbest 2.6 \\
    \textbf{Ours}                                   & \tbest 18.8 & \tbest 42.2 & 0.30 & \sbest 24.5 & \sbest 49.5 & 0.31 & \sbest 28.8 & \tbest 55.9 & \best 0.31 & \sbest 32.1 & \sbest 59.3 & \best 0.29 & \sbest 2.6 \\
    \textbf{\oursmoge}                              & \sbest 19.2 & \sbest 42.6 & 0.31 & \tbest 23.8 & \tbest 49.1 & 0.32 & \best 29.1 & \sbest 56.2 & \sbest 0.32 & \best 32.3 & \tbest 58.6 & \best 0.29 & \best 2.5 \\
    \hline
  \end{tabularx}
  \begin{tabularx}{\textwidth}{@{}l YYY YYY YYY YYY Y}
    & \multicolumn{3}{c}{2 views} & \multicolumn{3}{c}{4 views} & \multicolumn{3}{c}{8 views} & \multicolumn{3}{c}{16 views} & \\
    \cmidrule(lr){2-4}\cmidrule(lr){5-7}\cmidrule(lr){8-10}\cmidrule(lr){11-13}
    Method & Err.$\downarrow$ & Comp.$\downarrow$ & NR$_{20}$$\uparrow$ & Err.$\downarrow$ & Comp.$\downarrow$ & NR$_{20}$$\uparrow$ & Err.$\downarrow$ & Comp.$\downarrow$ & NR$_{20}$$\uparrow$ & Err.$\downarrow$ & Comp.$\downarrow$ & NR$_{20}$$\uparrow$ & Rank$\downarrow$ \\
    \hline
    VGGT~\cite{wang2025vggt} + fusion               & 37.7 & 55.1 & 9.3 & 35.7 & 52.3 & 13.5 & 33.6 & 48.2 & 18.7 & 32.5 & 44.4 & 21.6 & 5.6 \\
    VGGT-$\Omega$~\cite{wang2026vggtomega} + fusion & 37.2 & 55.2 & 9.1 & 34.7 & 52.1 & 14.1 & 33.4 & 47.9 & 19.5 & 31.8 & 44.5 & 22.2 & 5.2 \\
    DA3~\cite{lin2025depth} + fusion                & 39.9 & 55.0 & 8.4 & 37.0 & 52.8 & 12.2 & 35.5 & 48.9 & 16.5 & 34.4 & 45.6 & 19.6 & 6.6 \\
    \surflo~\cite{guedon2026surflo}                 & 36.9 & 42.8 & 23.6 & 35.2 & 39.4 & 27.4 & 35.0 & 37.7 & 29.1 & 35.0 & 37.8 & 29.0 & 4.5 \\
    \hline
    Ours (VGGT)                                     & \sbest 24.1 & \sbest 33.6 & \sbest 32.0 & \best 20.8 & \tbest 27.8 & \tbest 39.3 & \tbest 20.7 & \tbest 24.7 & \tbest 43.5 & \tbest 19.6 & \tbest 24.0 & \tbest 45.4 & \tbest 2.4 \\
    \textbf{Ours}                                   & \tbest 24.8 & \sbest 33.6 & \tbest 31.6 & \tbest 21.2 & \sbest 27.2 & \sbest 39.4 & \sbest 19.7 & \sbest 23.7 & \sbest 45.1 & \sbest 19.5 & \sbest 23.3 & \best 46.2 & \sbest 2.2 \\
    \textbf{\oursmoge}                              & \best 24.0 & \best 32.0 & \best 33.3 & \sbest 20.9 & \best 26.7 & \best 39.8 & \best 19.3 & \best 23.3 & \best 45.5 & \best 18.4 & \best 23.0 & \sbest 45.9 & \best 1.4 \\
    \hline
  \end{tabularx}
  \vspace{-6pt}%
\end{table*}

\begin{figure*}[t]
\centering
\begin{minipage}[t]{0.195\linewidth}\centering
\begin{tikzpicture}[baseline=(ax.north)]
\begin{polaraxis}[spider axis, name=ax,  width=2.0cm, height=2.0cm,
  xtick={30,90,150,210,270,330}, xticklabels={}]
\node[spider label, anchor=270] at (axis cs:90,1.17) {Mip-NeRF};
\node[spider label, anchor=210] at (axis cs:30,1.17) {DTU};
\node[spider label, anchor=150] at (axis cs:330,1.17) {DL3DV};
\node[spider label, anchor=90] at (axis cs:270,1.17) {Hypersim};
\node[spider label, anchor=30] at (axis cs:210,1.17) {BMVS};
\node[spider label, anchor=330] at (axis cs:150,1.17) {TNT};
\addplot[spiderSurflo] coordinates {(90,0.7028) (30,0.5207) (330,0.7080) (270,0.6710) (210,0.6229) (150,0.6097) (90,0.7028)};
\addplot[spiderDAThreeTSDF] coordinates {(90,0.4601) (30,0.2466) (330,0.4819) (270,0.6647) (210,0.4582) (150,0.4290) (90,0.4601)};
\addplot[spiderVGGTTSDF] coordinates {(90,0.5484) (30,0.8142) (330,0.5526) (270,0.8129) (210,0.7175) (150,0.5406) (90,0.5484)};
\addplot[spiderVGGTOmegaTSDF] coordinates {(90,0.5723) (30,0.9081) (330,0.5505) (270,0.7675) (210,0.6568) (150,0.6082) (90,0.5723)};
\addplot[spiderOurs] coordinates {(90,1.0000) (30,1.0000) (330,1.0000) (270,1.0000) (210,1.0000) (150,1.0000) (90,1.0000)};
\end{polaraxis}
\node[spider title, yshift=-0.4em] at (ax.south |- current bounding box.south) {F-score};
\end{tikzpicture}
\end{minipage}
\hfill
\begin{minipage}[t]{0.195\linewidth}\centering
\begin{tikzpicture}[baseline=(ax.north)]
\begin{polaraxis}[spider axis, name=ax,  width=2.0cm, height=2.0cm,
  xtick={30,90,150,210,270,330}, xticklabels={}]
\node[spider label, anchor=270] at (axis cs:90,1.17) {Mip-NeRF};
\node[spider label, anchor=210] at (axis cs:30,1.17) {DTU};
\node[spider label, anchor=150] at (axis cs:330,1.17) {DL3DV};
\node[spider label, anchor=90] at (axis cs:270,1.17) {Hypersim};
\node[spider label, anchor=30] at (axis cs:210,1.17) {BMVS};
\node[spider label, anchor=330] at (axis cs:150,1.17) {TNT};
\addplot[spiderSurflo] coordinates {(90,0.4778) (30,0.3731) (330,0.5321) (270,0.5074) (210,0.4282) (150,0.4492) (90,0.4778)};
\addplot[spiderDAThreeTSDF] coordinates {(90,0.5539) (30,0.2506) (330,0.4682) (270,0.7421) (210,0.4569) (150,0.4882) (90,0.5539)};
\addplot[spiderVGGTTSDF] coordinates {(90,0.6916) (30,0.7877) (330,0.5383) (270,0.8955) (210,0.6993) (150,0.6120) (90,0.6916)};
\addplot[spiderVGGTOmegaTSDF] coordinates {(90,0.6880) (30,0.8314) (330,0.5377) (270,0.8618) (210,0.6488) (150,0.6946) (90,0.6880)};
\addplot[spiderOurs] coordinates {(90,1.0000) (30,1.0000) (330,1.0000) (270,1.0000) (210,1.0000) (150,1.0000) (90,1.0000)};
\end{polaraxis}
\node[spider title, yshift=-0.4em] at (ax.south |- current bounding box.south) {Precision};
\end{tikzpicture}
\end{minipage}
\hfill
\begin{minipage}[t]{0.195\linewidth}\centering
\begin{tikzpicture}[baseline=(ax.north)]
\begin{polaraxis}[spider axis, name=ax,  width=2.0cm, height=2.0cm,
  xtick={30,90,150,210,270,330}, xticklabels={}]
\node[spider label, anchor=270] at (axis cs:90,1.17) {Mip-NeRF};
\node[spider label, anchor=210] at (axis cs:30,1.17) {DTU};
\node[spider label, anchor=150] at (axis cs:330,1.17) {DL3DV};
\node[spider label, anchor=90] at (axis cs:270,1.17) {Hypersim};
\node[spider label, anchor=30] at (axis cs:210,1.17) {BMVS};
\node[spider label, anchor=330] at (axis cs:150,1.17) {TNT};
\addplot[spiderSurflo] coordinates {(90,1.0000) (30,1.0000) (330,1.0000) (270,1.0000) (210,1.0000) (150,0.9618) (90,1.0000)};
\addplot[spiderDAThreeTSDF] coordinates {(90,0.3873) (30,0.2269) (330,0.4523) (270,0.5314) (210,0.4081) (150,0.3870) (90,0.3873)};
\addplot[spiderVGGTTSDF] coordinates {(90,0.4564) (30,0.7499) (330,0.5133) (270,0.6521) (210,0.6780) (150,0.4876) (90,0.4564)};
\addplot[spiderVGGTOmegaTSDF] coordinates {(90,0.4810) (30,0.8993) (330,0.5091) (270,0.6099) (210,0.6061) (150,0.5454) (90,0.4810)};
\addplot[spiderOurs] coordinates {(90,0.9301) (30,0.8648) (330,0.9181) (270,0.8858) (210,0.8703) (150,1.0000) (90,0.9301)};
\end{polaraxis}
\node[spider title, yshift=-0.4em] at (ax.south |- current bounding box.south) {Recall};
\end{tikzpicture}
\end{minipage}
\hfill
\begin{minipage}[t]{0.195\linewidth}\centering
\begin{tikzpicture}[baseline=(ax.north)]
\begin{polaraxis}[spider axis, name=ax,  width=2.0cm, height=2.0cm,
  xtick={30,90,150,210,270,330}, xticklabels={}]
\node[spider label, anchor=270] at (axis cs:90,1.17) {Mip-NeRF};
\node[spider label, anchor=210] at (axis cs:30,1.17) {DTU};
\node[spider label, anchor=150] at (axis cs:330,1.17) {DL3DV};
\node[spider label, anchor=90] at (axis cs:270,1.17) {Hypersim};
\node[spider label, anchor=30] at (axis cs:210,1.17) {BMVS};
\node[spider label, anchor=330] at (axis cs:150,1.17) {TNT};
\addplot[spiderSurflo] coordinates {(90,0.2835) (30,0.4093) (330,0.2814) (270,0.1617) (210,0.3752) (150,0.2508) (90,0.2835)};
\addplot[spiderDAThreeTSDF] coordinates {(90,0.8729) (30,0.7954) (330,0.8252) (270,0.6744) (210,0.7417) (150,0.8335) (90,0.8729)};
\addplot[spiderVGGTTSDF] coordinates {(90,0.9811) (30,0.8209) (330,0.8142) (270,0.7277) (210,0.7992) (150,0.8408) (90,0.9811)};
\addplot[spiderVGGTOmegaTSDF] coordinates {(90,1.0000) (30,0.7320) (330,0.8230) (270,0.7432) (210,0.7585) (150,0.8694) (90,1.0000)};
\addplot[spiderOurs] coordinates {(90,0.9926) (30,1.0000) (330,1.0000) (270,1.0000) (210,1.0000) (150,1.0000) (90,0.9926)};
\end{polaraxis}
\node[spider title, yshift=-0.4em] at (ax.south |- current bounding box.south) {Spread};
\end{tikzpicture}
\end{minipage}
\hfill
\begin{minipage}[t]{0.195\linewidth}\centering
\begin{tikzpicture}[baseline=(ax.north)]
\begin{polaraxis}[spider axis, name=ax,  width=2.0cm, height=2.0cm,
  xtick={0,90,180,270}, xticklabels={}]
\node[spider label, anchor=270] at (axis cs:90,1.17) {Mip-NeRF};
\node[spider label, anchor=180] at (axis cs:0,1.17) {TNT};
\node[spider label, anchor=90] at (axis cs:270,1.17) {Hypersim};
\node[spider label, anchor=0] at (axis cs:180,1.17) {DL3DV};
\addplot[spiderSurflo] coordinates {(90,0.5681) (0,0.5006) (270,0.5083) (180,0.5096) (90,0.5681)};
\addplot[spiderDAThreeTSDF] coordinates {(90,0.5972) (0,0.4454) (270,0.5531) (180,0.5328) (90,0.5972)};
\addplot[spiderVGGTTSDF] coordinates {(90,0.6947) (0,0.4619) (270,0.5790) (180,0.5199) (90,0.6947)};
\addplot[spiderVGGTOmegaTSDF] coordinates {(90,0.7212) (0,0.4719) (270,0.5806) (180,0.5334) (90,0.7212)};
\addplot[spiderOurs] coordinates {(90,1.0000) (0,1.0000) (270,1.0000) (180,1.0000) (90,1.0000)};
\end{polaraxis}
\node[spider title, yshift=-0.4em] at (ax.south |- current bounding box.south) {Normal error};
\end{tikzpicture}
\end{minipage}
\par\smallskip
\begin{tikzpicture}
\begin{axis}[hide axis, scale only axis, xmin=0, xmax=1, ymin=0, ymax=1, width=1mm, height=1mm, legend columns=-1,
  legend style={draw=none, font=\footnotesize, at={(0.5,0.5)}, anchor=center, column sep=0.3em,
    /tikz/every odd column/.append style={column sep=0.2em}, /tikz/every even column/.append style={column sep=1.2em}}]
\addlegendimage{spiderOurs}
\addlegendentry{Ours}
\addlegendimage{spiderSurflo}
\addlegendentry{\surflo}
\addlegendimage{spiderVGGTOmegaTSDF}
\addlegendentry{VGGT-$\Omega$ + fusion}
\addlegendimage{spiderVGGTTSDF}
\addlegendentry{VGGT + fusion}
\addlegendimage{spiderDAThreeTSDF}
\addlegendentry{DA3 + fusion}
\end{axis}
\end{tikzpicture}
\par\vspace{-8pt}
\caption{\textbf{Multi-view reconstruction per benchmark, from 16 views.} F-score, precision, and recall at $\tau = \tauMV$ of $d$, spread, and median normal error on the benchmarks with ground-truth normals (\cref{tab:mv_global}). Each axis is normalized by the best method on that benchmark, at 1 (the lowest value for the spread and the normal error).}
\label{fig:spider_mv}
  \vspace{-6pt}%
\end{figure*}
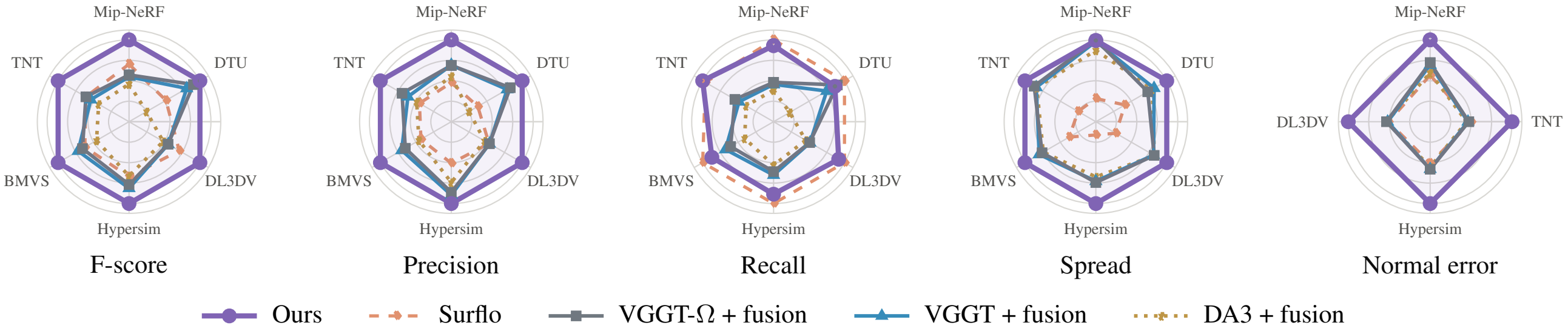
\begin{figure*}[t]
  \centering
  \newlength{\cmpw}\setlength{\cmpw}{0.160\textwidth}%
  \setlength{\tabcolsep}{1.2pt}%
  \renewcommand{\arraystretch}{1.0}%
  \newcommand{\cmpimg}[1]{\begin{minipage}[c]{\cmpw}\includegraphics[width=\cmpw]{#1}\end{minipage}}%
  \begin{tabular}{@{}cccc@{\hspace{5pt}}cc@{}}
    \footnotesize Input image &
    \footnotesize VolFill~\cite{ngo2026volfill} &
    \footnotesize NOVA3R~\cite{chen2026nova3r} &
    \footnotesize \surflo~\cite{guedon2026surflo} &
    {\color{oursAccent}\footnotesize\textbf{Ours (points)}} &
    {\color{oursAccent}\footnotesize\textbf{Ours (mesh)}} \\[1pt]
    \cmpimg{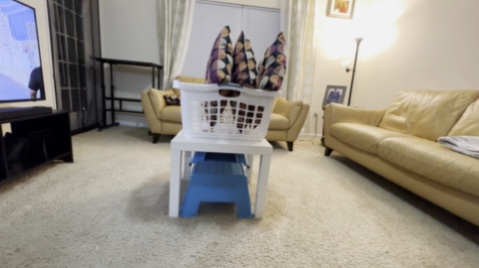} & \cmpimg{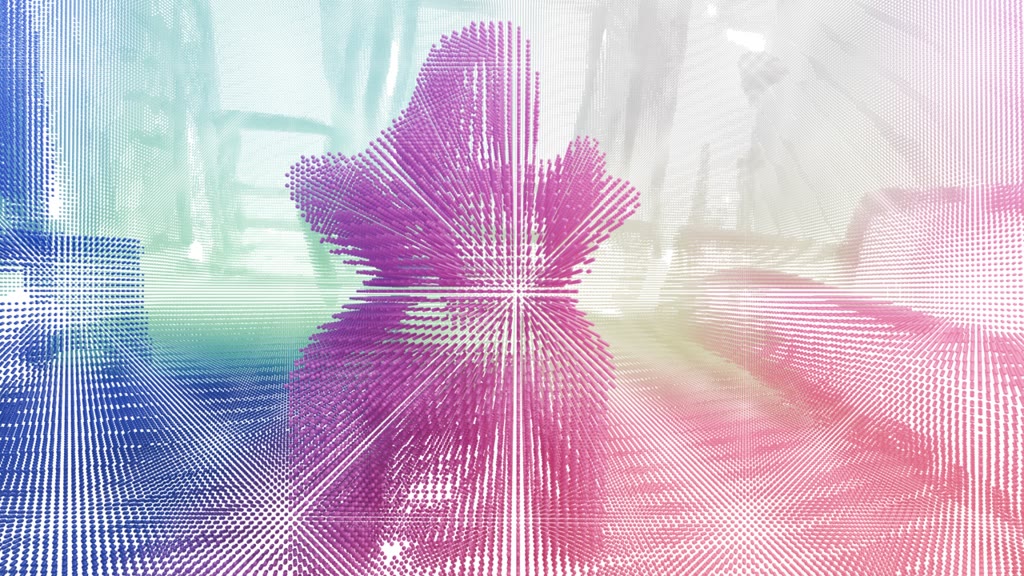} & \cmpimg{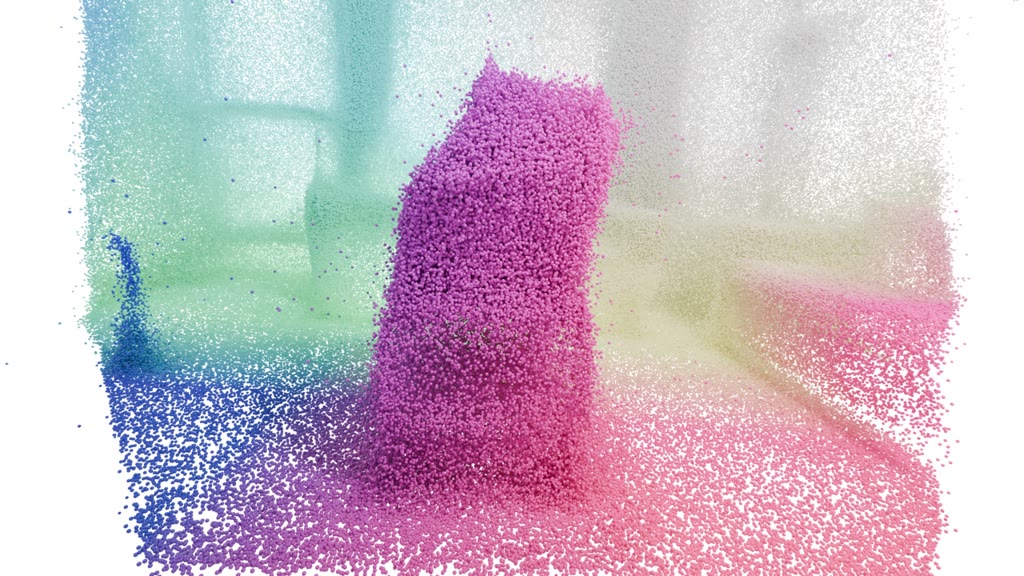} & \cmpimg{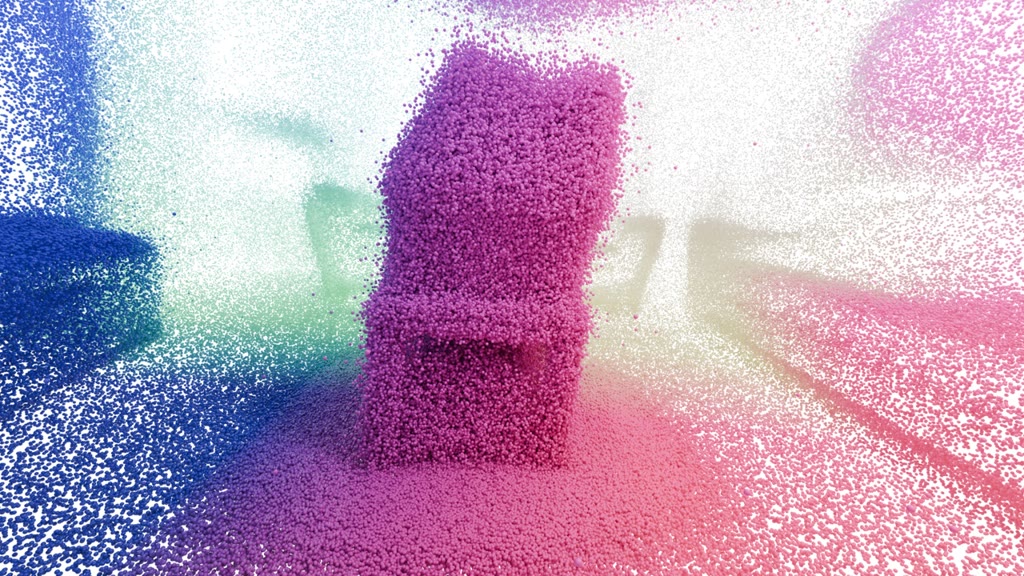} & \cmpimg{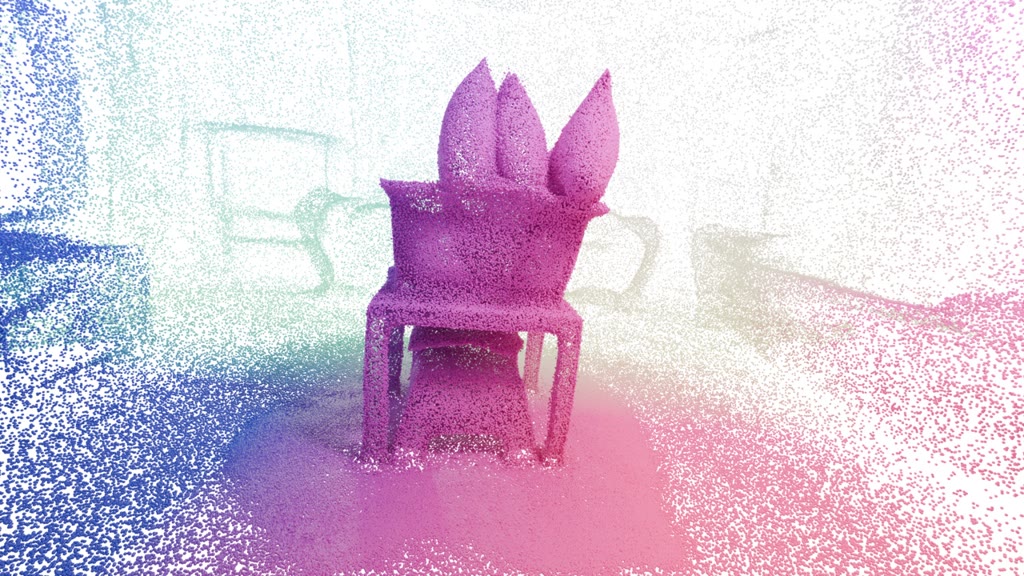} & \cmpimg{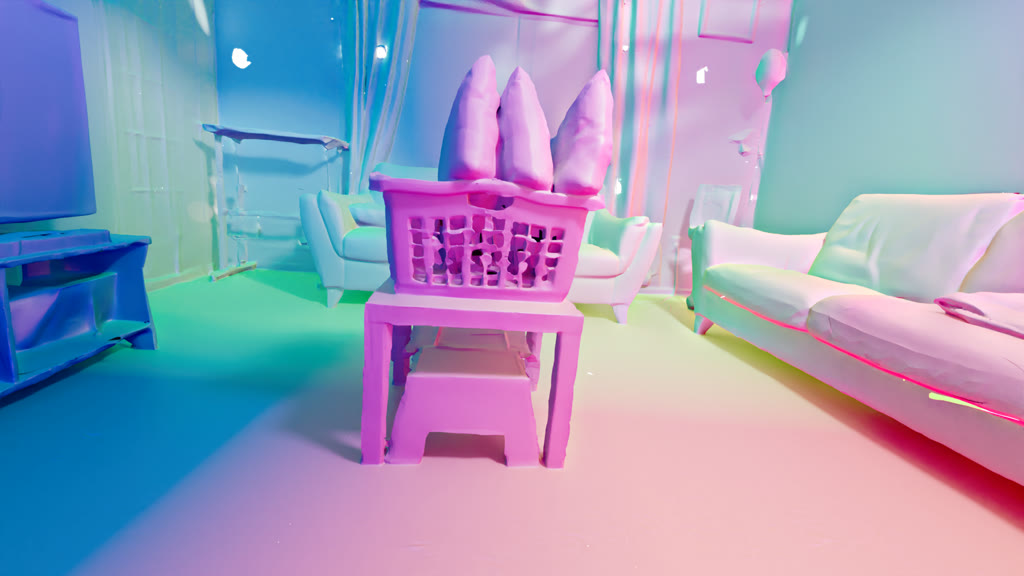} \\
    \cmpimg{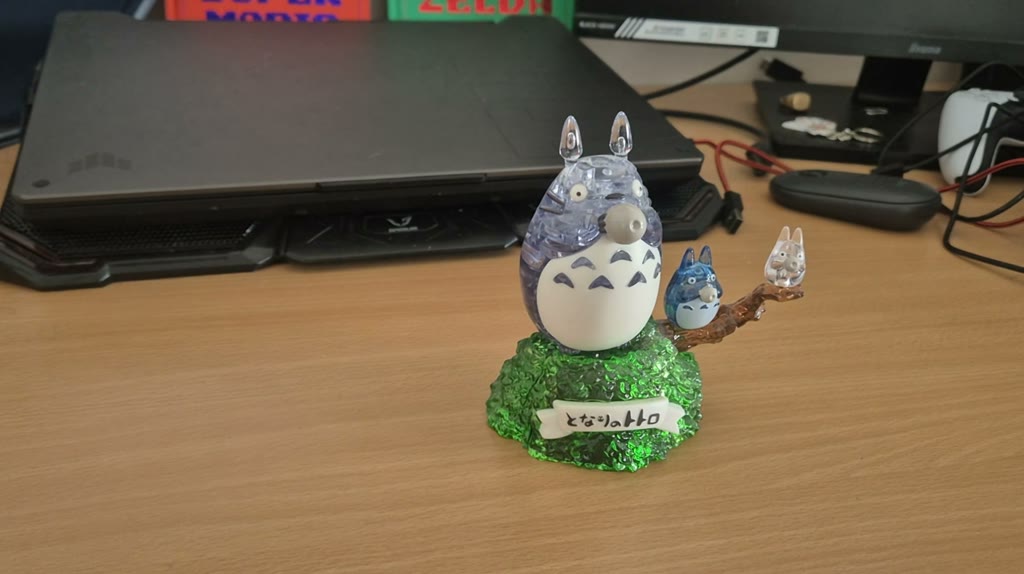} & \cmpimg{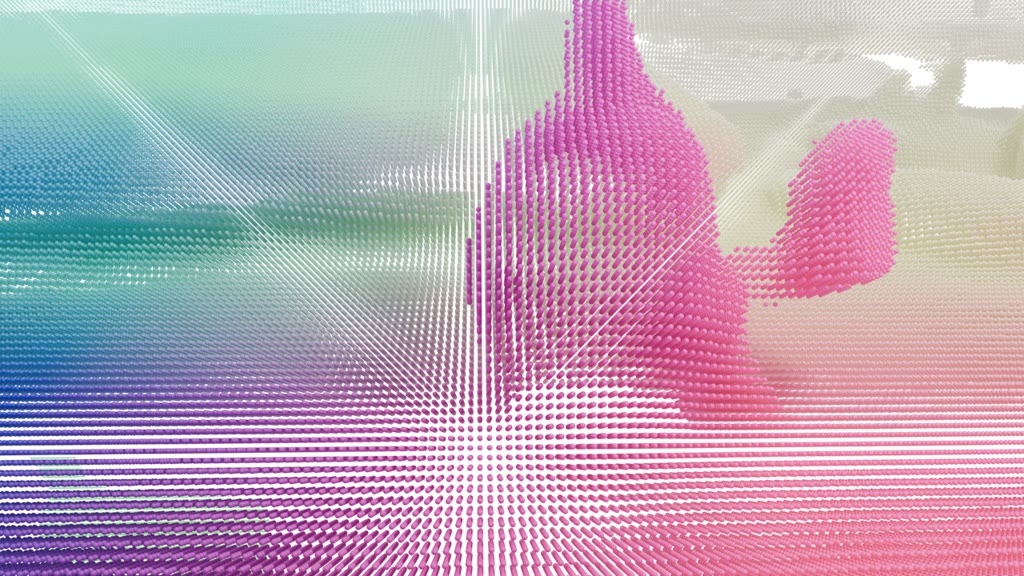} & \cmpimg{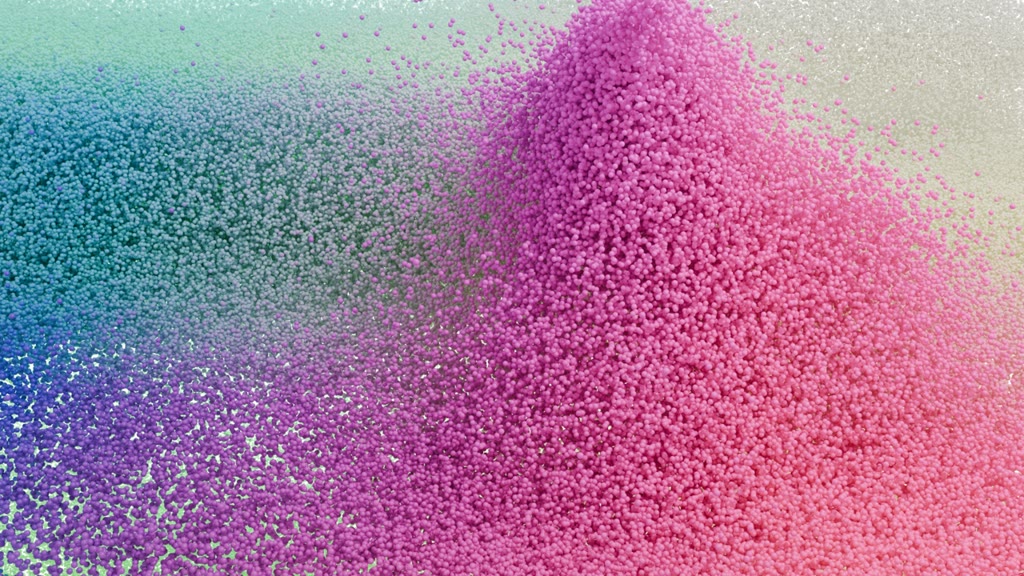} & \cmpimg{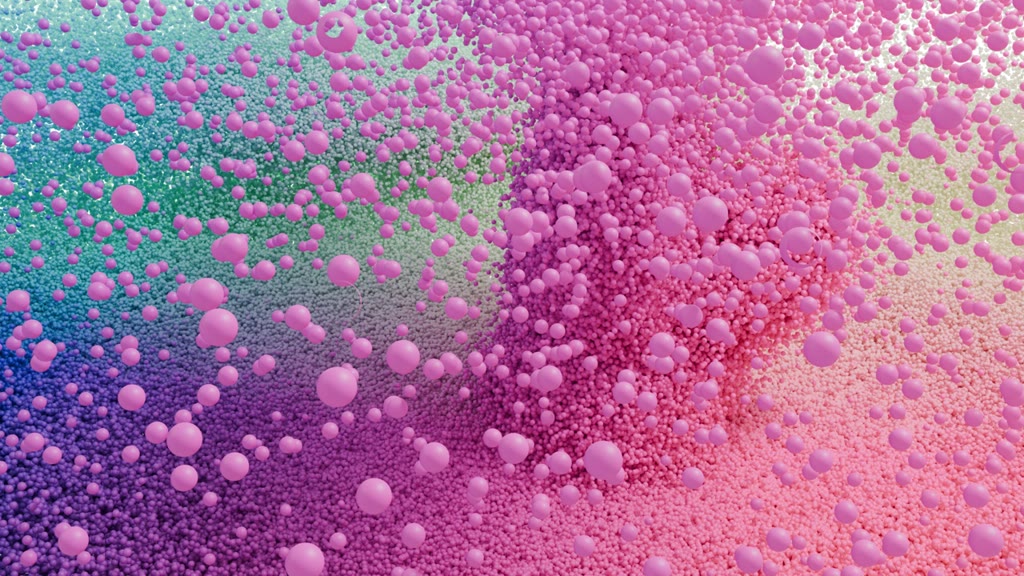} & \cmpimg{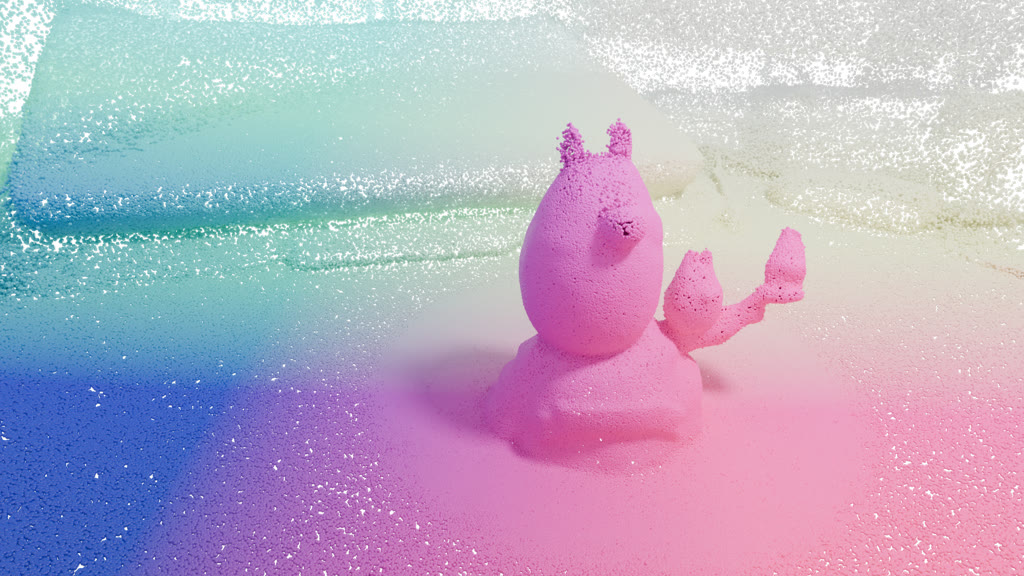} & \cmpimg{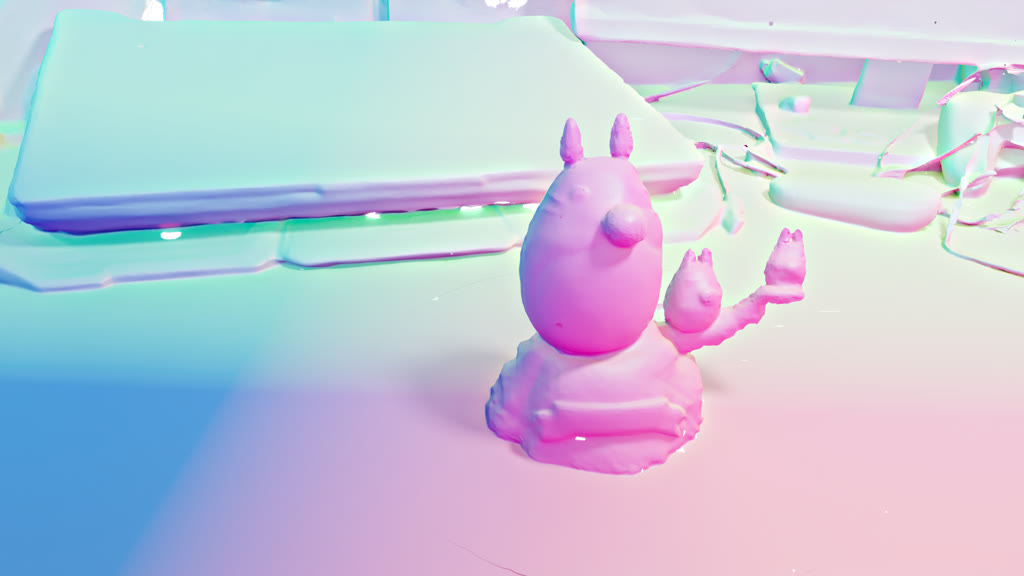} \\[4pt]
    \footnotesize Input (1 of 16 views) &
    \footnotesize VGGT~\cite{wang2025vggt} &
    \footnotesize VGGT-$\Omega$~\cite{wang2026vggtomega} &
    \footnotesize \surflo~\cite{guedon2026surflo} &
    {\color{oursAccent}\footnotesize\textbf{Ours (points)}} &
    {\color{oursAccent}\footnotesize\textbf{Ours (mesh)}} \\[1pt]
    \cmpimg{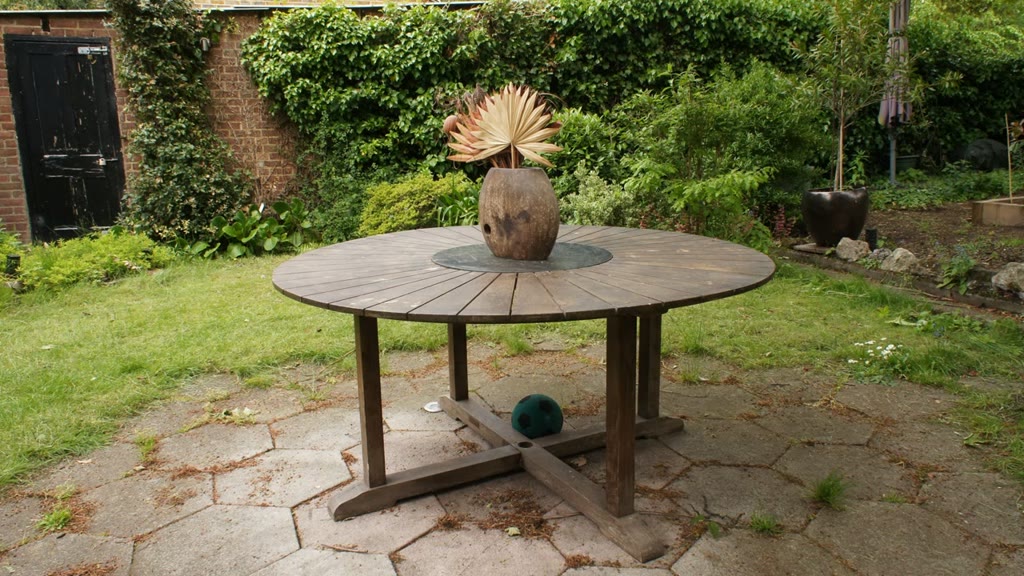} & \cmpimg{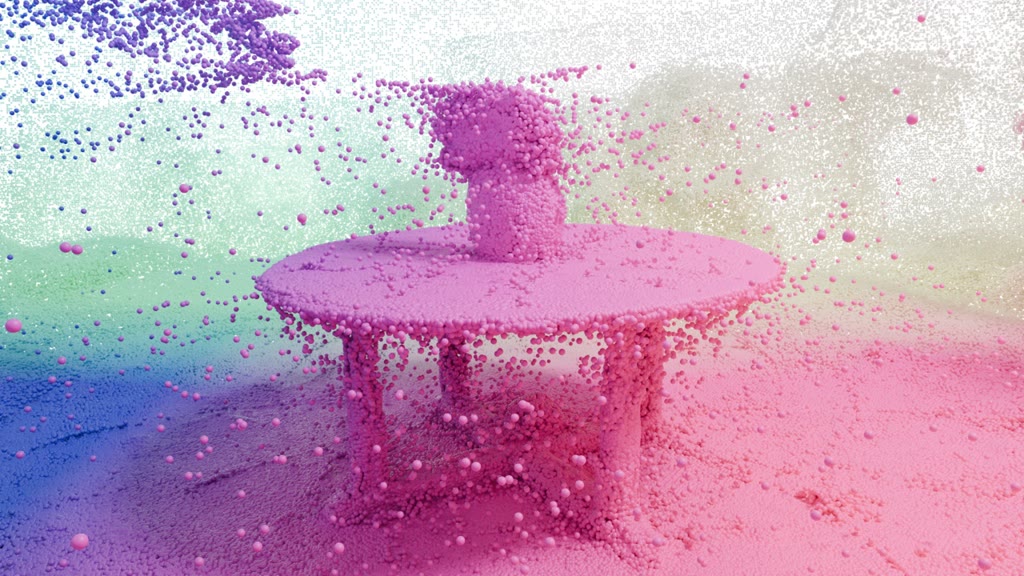} & \cmpimg{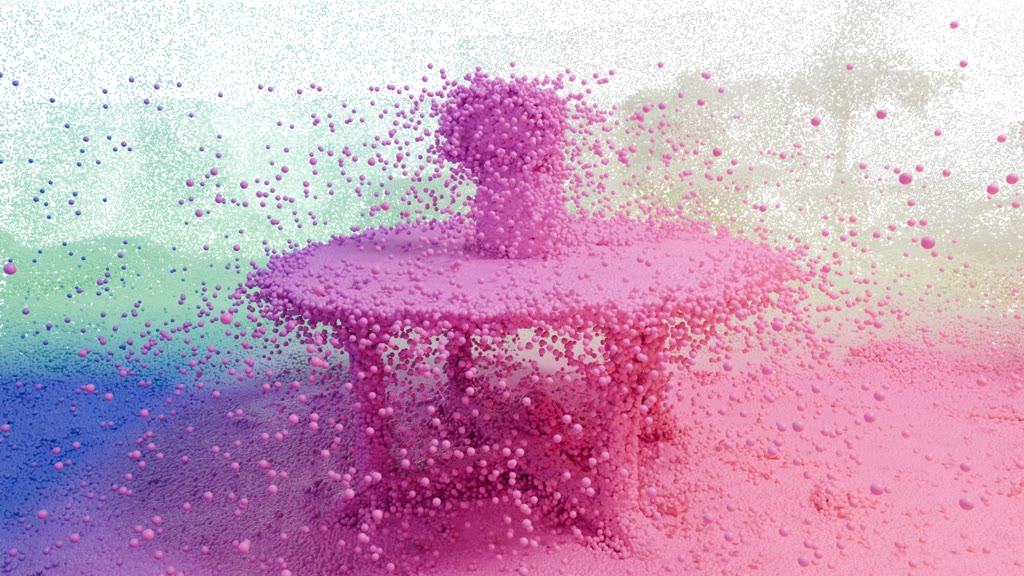} & \cmpimg{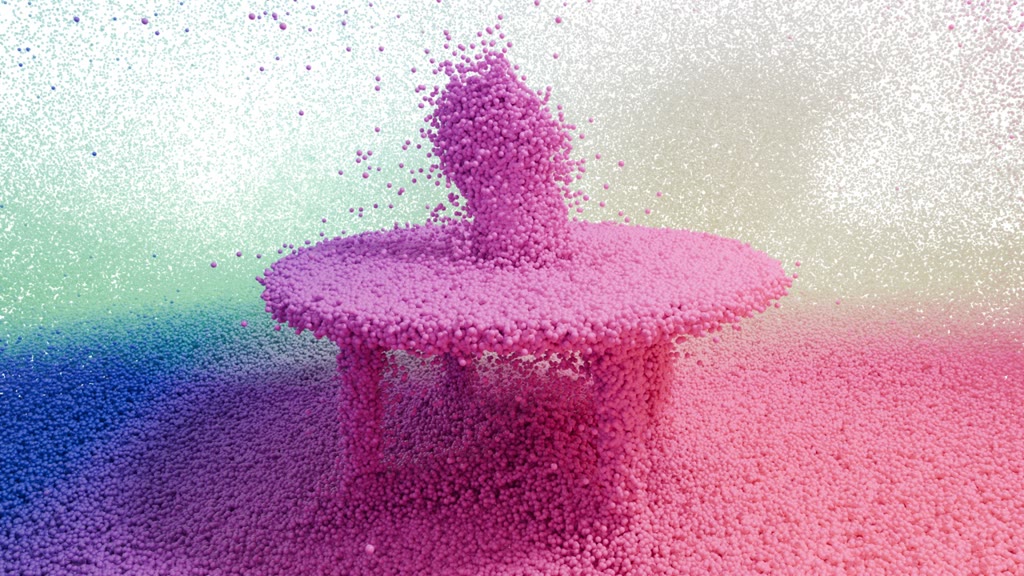} & \cmpimg{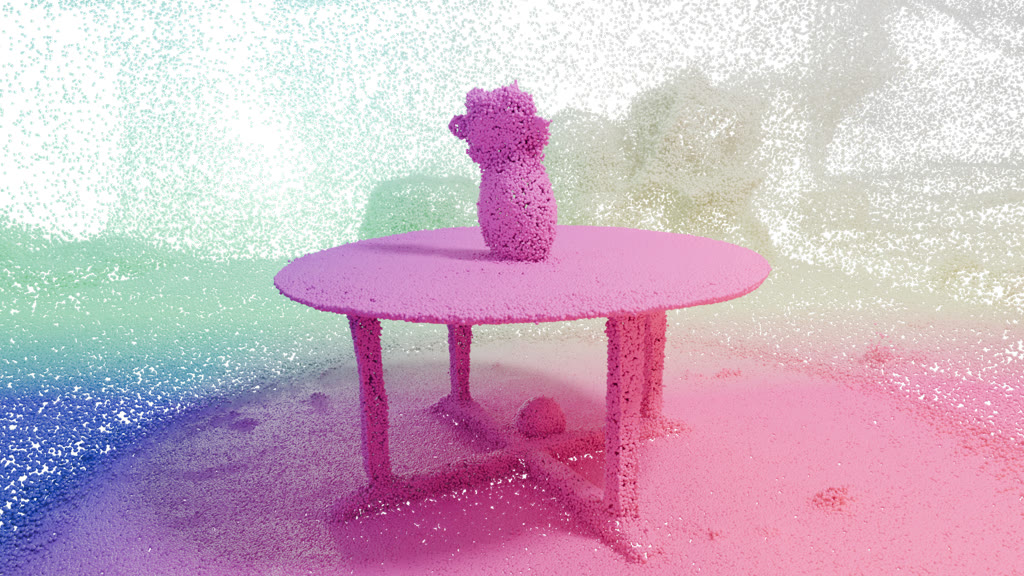} & \cmpimg{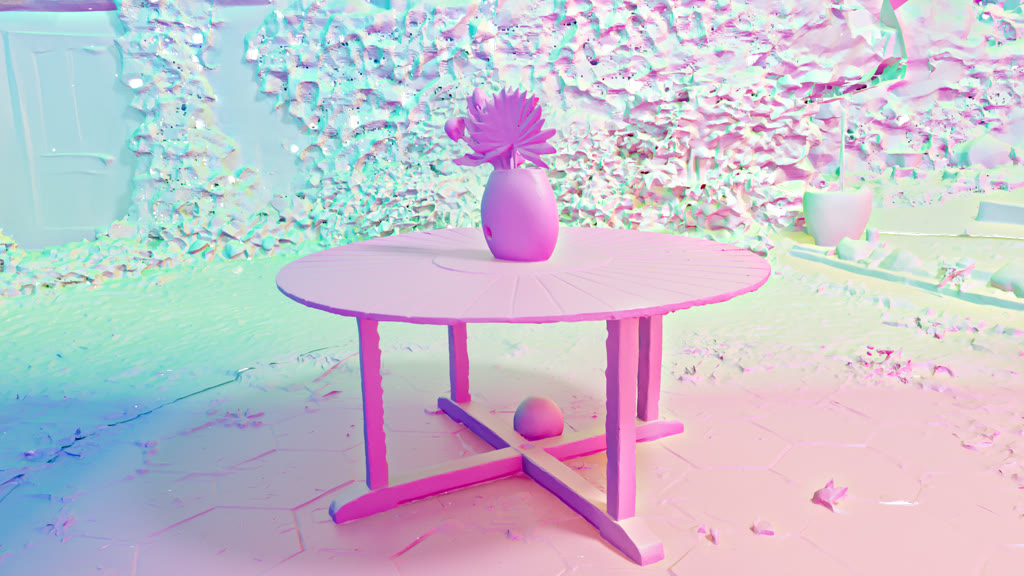} \\
    \cmpimg{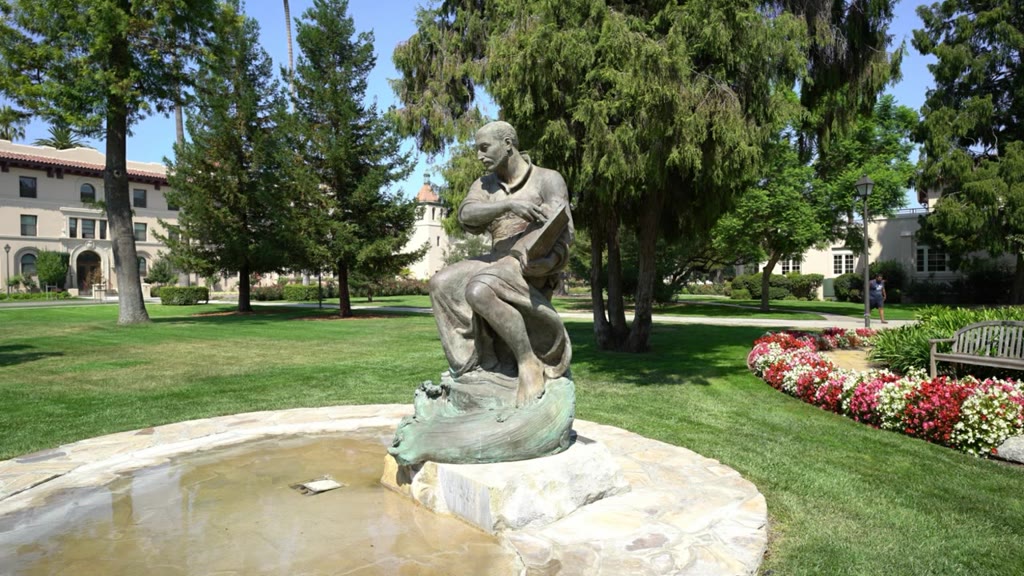} & \cmpimg{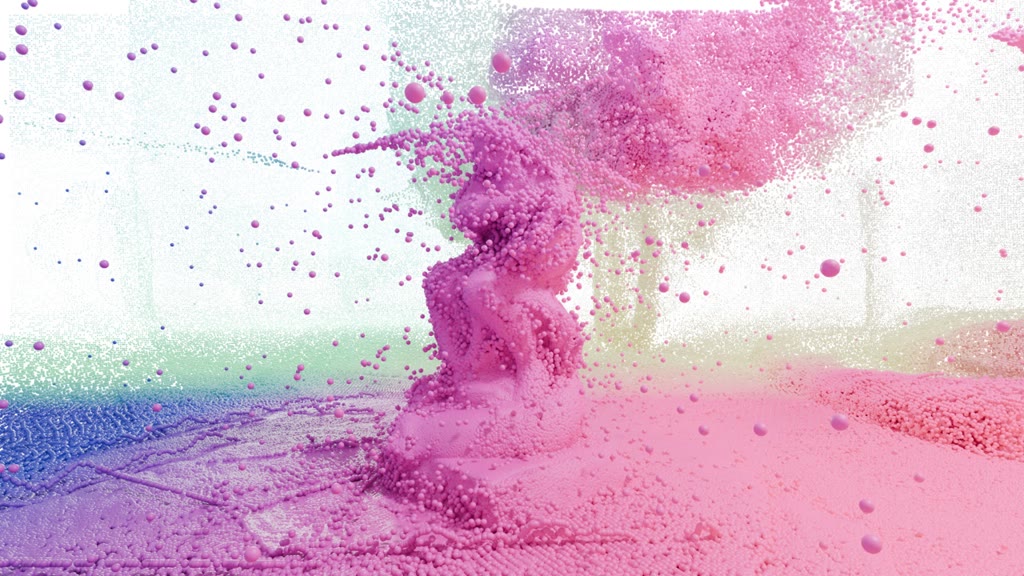} & \cmpimg{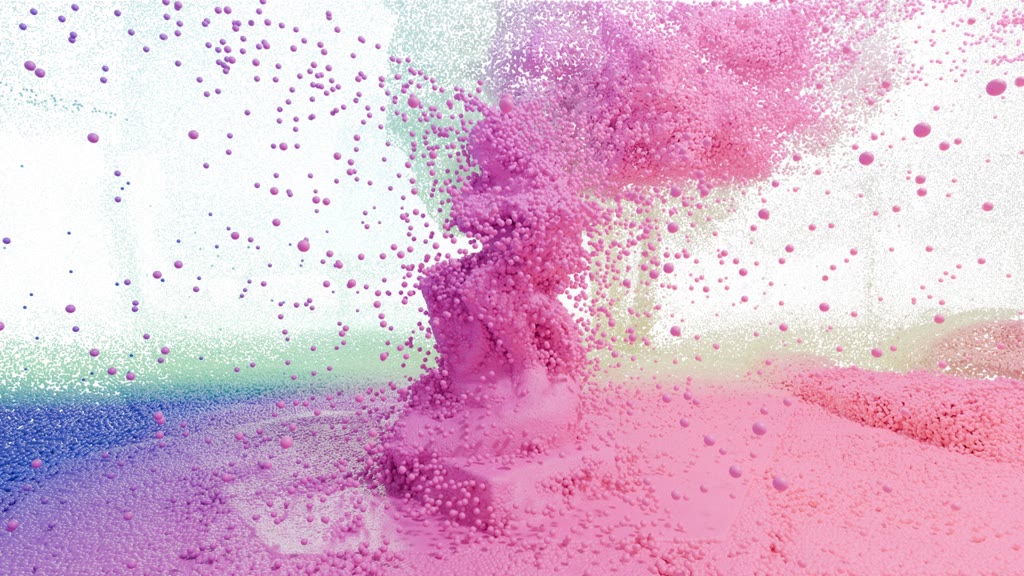} & \cmpimg{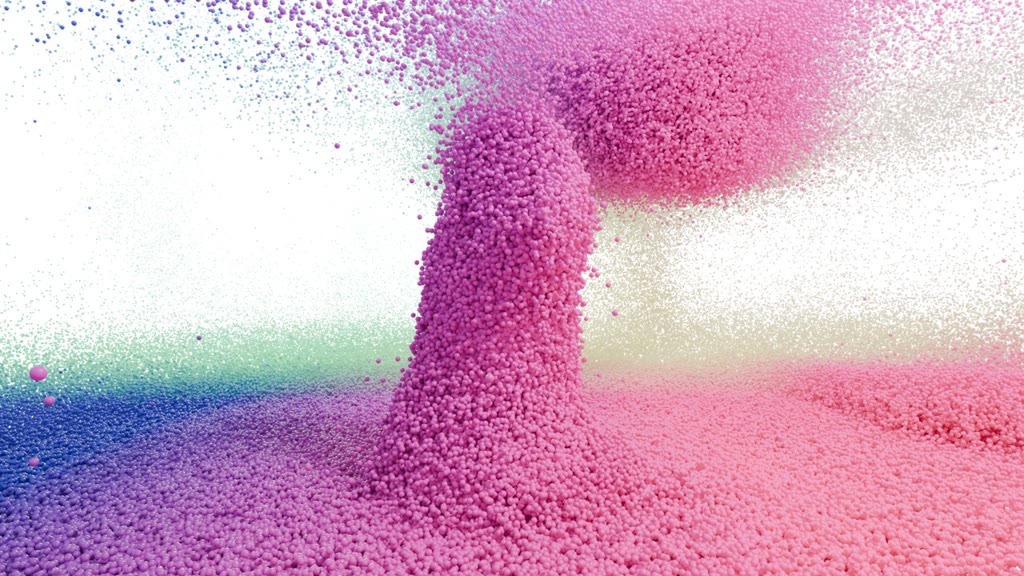} & \cmpimg{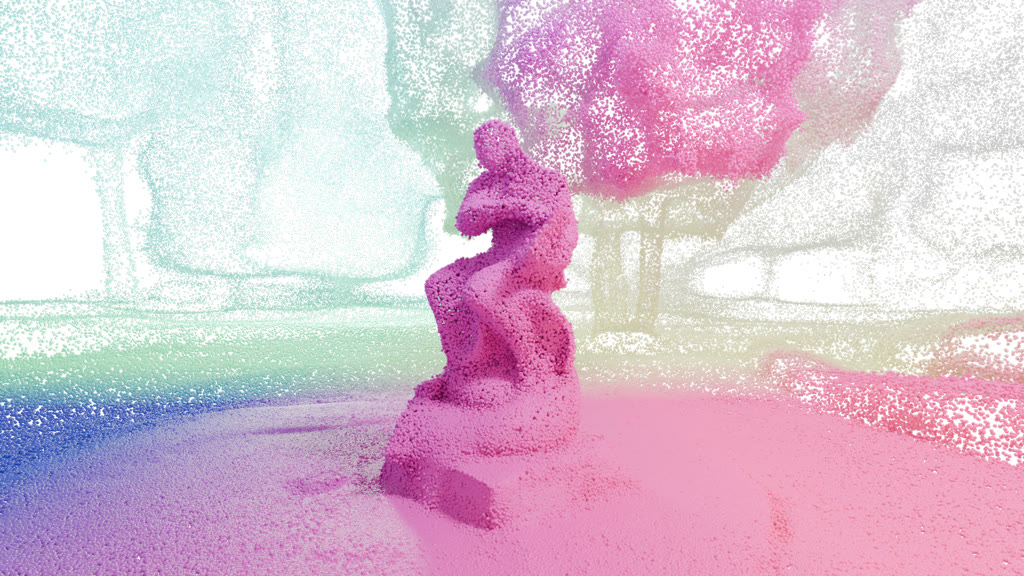} & \cmpimg{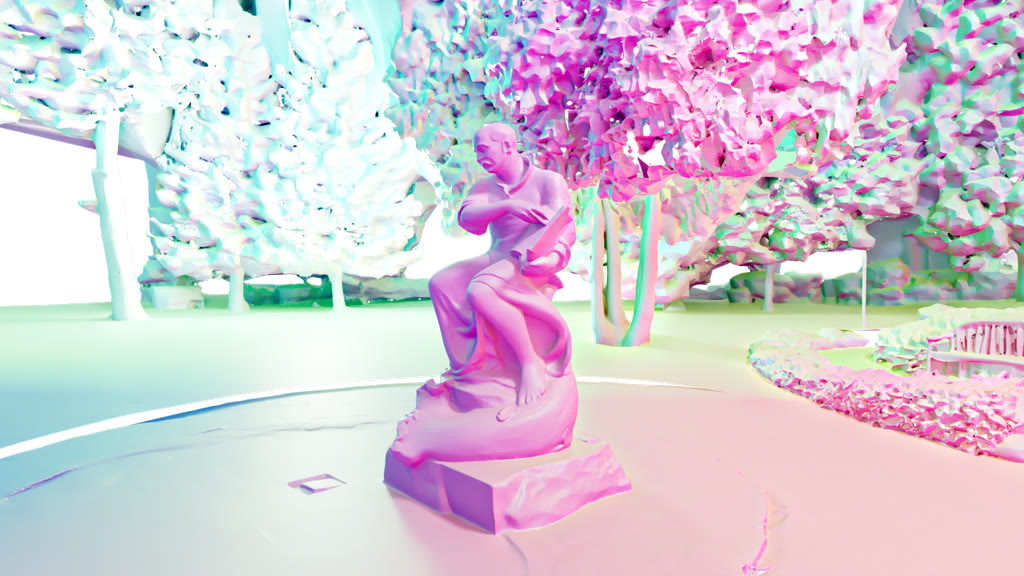} \\
  \end{tabular}
  \vspace{-4pt}
  \caption{\textbf{Qualitative comparison.}
    The top two rows compare reconstructions from a single image, and the bottom two rows compare reconstructions from 16 unposed views, one of which is shown.
    The pointmaps of VGGT and VGGT-$\Omega$ only cover what the images show, and the points from different views do not agree on a single surface.
    VolFill, NOVA3R, and \surflo produce thick or noisy surfaces, which are not aligned with the true surface.
    Our method \methodname generates thin and sharp surfaces, shown as points and as meshes.}
  \label{fig:comparison}
  \vspace{-6pt}%
\end{figure*}

\noindent\textbf{Sampling.}
For each crop, the latent flow samples a latent $\hat\bz_1$ from Gaussian noise, with classifier-free guidance.
The point flow then decodes any number $M$ of points from this latent, each along its own independent ODE. The gradient of the TSDF head provides a normal for each point.

\noindent\textbf{Level of detail.}
The crops can be chosen freely, with one latent per crop: small crops cover the regions near the cameras, which the images resolve best, and larger crops cover the rest of the scene.
Their points and TSDFs are then easily blended into one scene (\cref{sec:supp_inference}).

\noindent\textbf{Meshing.}
We propose two different feed-forward methods to turn the decoded scene into a mesh.
The first extracts the zero level of the TSDF head with marching tetrahedra~\cite{doi1991efficient} in an adaptive octree whose cells are sized by their projection in the images, which keeps detail near the cameras while the mesh stays fast to extract.
The second, our \emph{generative mesher}, is a model derived from TRELLIS.2~\cite{xiang2026trellis2} that generates a detailed mesh on a sparse voxel structure built directly from our decoded points.
Since TRELLIS.2 reads a single image without cameras, we add new conditioning branches and LoRA adapters~\cite{hu2022lora} to adjust the model to multi-view inputs, and train it on scene crops for 100K iterations (details in \cref{sec:supp_genmesh}).

\section{Experiments}
\label{sec:experiments}

\subsection{Setup}
\label{sec:setup}

\noindent\textbf{Data.}
We train on DL3DV-10K-Meshed~\cite{guedon2026surflo}, which pairs the $\sim$10.5K real scenes of DL3DV~\cite{ling2024dl3dv} with meshes reconstructed from dense captures.
We evaluate on eight benchmarks.
From 2 to 16 views, the benchmarks are Tanks and Temples~\cite{knapitsch2017tanks}, DTU~\cite{aanaes2016dtu}, BlendedMVS~\cite{yao2020blendedmvs}, ML-Hypersim~\cite{roberts2021hypersim}, Mip-NeRF~360~\cite{barron2022mip}, and held-out scenes of DL3DV-10K-Meshed, never seen in training.
From a single view, two more benchmarks are added: SCRREAM~\cite{jung2024scrream}, as in VolFill~\cite{ngo2026volfill}, and DeepBlending~\cite{hedman2018deep}.
DTU, ML-Hypersim, and SCRREAM provide measured or synthetic surfaces, and the other benchmarks a mesh reconstructed from dense captures, following the protocol of \surflo~\cite{guedon2026surflo}.

\noindent\textbf{Protocol and metrics.}
All methods receive the same unposed views.
Each prediction is aligned to the ground truth as in \surflo~\cite{guedon2026surflo}, then cropped to the ground-truth region (\cref{sec:supp_eval}).
From a single view, the ground truth is limited to a region around the surface visible in the input image, including the hidden surfaces of this region.
We report the precision (P), recall (R), and F-score (F1) at a threshold $\tau$, in \% of the diagonal $d$ of the bounding box of the ground truth.
Since a scene is large, the usual threshold of $1\%$ of $d$~\cite{knapitsch2017tanks,guedon2026surflo} accepts large errors, so we use tighter thresholds, $\tau \in \{0.1\%, 0.3\%\}$, together with the \emph{spread}, which measures the thickness of the predicted surface (\cref{sec:supp_eval}).
A noisy point cloud can reach a high recall by scattering points around the true surface, but both precision and spread reveal the noise.
All metrics compare $10^6$ points of each prediction with $10^6$ ground-truth points, a density at which the tight thresholds remain meaningful.
With several views, normals are also evaluated on the benchmarks with ground-truth normals~\cite{knapitsch2017tanks,barron2022mip,roberts2021hypersim,guedon2026surflo}.

\noindent\textbf{Baselines.}
With several views, the baselines are the pointmap models VGGT~\cite{wang2025vggt}, VGGT-$\Omega$~\cite{wang2026vggtomega}, and DA3~\cite{lin2025depth}, and \surflo~\cite{guedon2026surflo}, which regresses a scene latent from the images.
\surflo is evaluated without its test-time guidance, like our model.
Since raw pointmaps do not form a consistent global surface, they are merged by standard volumetric depth fusion~\cite{curless1996volumetric,newcombe2011kinectfusion} for evaluation, tuned for each baseline.
From a single view, the baselines are the scene-completion methods NOVA3R~\cite{chen2026nova3r}, VolFill~\cite{ngo2026volfill}, and \surflo.
The raw pointmaps of VGGT-$\Omega$ and MoGe-3~\cite{kong2026moge3} are compared separately (\cref{tab:sv_pointmaps}).

\noindent\textbf{Implementation.}
The autoencoder (236M parameters) is fine-tuned from Dora~\cite{chen2025dora} on scene crops, and the latent flow (248M parameters) is trained for 400K iterations on 4 H100 GPUs.
The generative mesher adds 201M trainable parameters to each of the two 1.3B-parameter shape transformers of TRELLIS.2, at $512^3$ and $1024^3$, trained for 100K iterations each on 8 A100 GPUs.
Training details and compute are given in the appendix (\cref{tab:supp_hyperparams}).
Our main model reads VGGT-$\Omega$ tokens.
Two variants appear in the tables: Ours (VGGT), which reads VGGT tokens instead, and \oursmoge, which also reads the tokens of the monocular model MoGe-3~\cite{kong2026moge3} for fine image detail (\cref{sec:supp_lf}).
At inference, three concentric crops are centered on the scene, with radii of 1, 3, and 5 times the scene scale (\cref{sec:supp_inference}), and the points are decoded without any filter.
Sampling one latent and decoding 300K points takes 14.0\,s on one H100 GPU from one image, and 15.8\,s from 16 images, with a peak memory of 12.6\,GB.

\subsection{Single-View Reconstruction}
\label{sec:singleview}
\begin{table}[t]
  \caption{\textbf{Single view: completion against the pointmaps of the visible surface.} The per-pixel pointmaps of VGGT-$\Omega$ and MoGe-3 reconstruct only what the image sees, whereas \methodname reconstructs the whole scene. F-score at thresholds $\tau$ from $0.1\%$ to $5\%$ of $d$, and F1-AUC, the area under the F-score as a function of $\log\tau$, averaged over the two groups of benchmarks of \cref{tab:sv_completion}. Precision and recall are in \cref{tab:supp_sv_pointmaps}.}
  \label{tab:sv_pointmaps}
  \centering
  \scriptsize
  \setlength{\tabcolsep}{2pt}
  \begin{tabularx}{\linewidth}{@{}l YYYYYY Y}
    \toprule
    & \multicolumn{6}{c}{F1$\uparrow$ at $\tau$ (\% of $d$)} & \\
    \cmidrule(lr){2-7}
    Method & 0.1 & 0.3 & 0.5 & 1 & 2 & 5 & AUC$\uparrow$ \\
    \hline
    \multicolumn{8}{@{}l}{\textit{Pseudo ground truth from dense views}} \\
    VGGT-$\Omega$~\cite{wang2026vggtomega} & 12.6 & 30.1 & 38.7 & 50.3 & 62.6 & 77.6 & 44.8 \\
    MoGe-3~\cite{kong2026moge3}            & \tbest 13.1 & \tbest 30.6 & \tbest 39.4 & \tbest 51.5 & \tbest 63.7 & \tbest 79.0 & \tbest 45.6 \\
    \textbf{Ours}                          & \sbest 15.8 & \best 37.9 & \best 49.0 & \best 63.9 & \best 77.6 & \best 90.8 & \best 55.4 \\
    \textbf{\oursmoge}                     & \best 16.0 & \sbest 37.7 & \sbest 48.1 & \sbest 62.0 & \sbest 75.0 & \sbest 89.4 & \sbest 54.3 \\
    \hline
    \multicolumn{8}{@{}l}{\textit{Measured or synthetic ground truth}} \\
    VGGT-$\Omega$~\cite{wang2026vggtomega} & \sbest 18.3 & \sbest 35.9 & \sbest 43.8 & 54.9 & 65.4 & 79.6 & 49.2 \\
    MoGe-3~\cite{kong2026moge3}            & \best 19.5 & \best 37.0 & \best 44.4 & \tbest 55.0 & \tbest 65.7 & \tbest 80.0 & \tbest 49.9 \\
    \textbf{Ours}                          & \tbest 13.9 & 33.1 & 42.7 & \sbest 56.6 & \sbest 70.8 & \sbest 87.5 & \sbest 50.1 \\
    \textbf{\oursmoge}                     & \tbest 13.9 & \tbest 33.8 & \tbest 43.6 & \best 57.7 & \best 72.2 & \best 88.7 & \best 51.0 \\
    \hline
  \end{tabularx}
\end{table}

\begin{figure*}[t]
  \centering
  \newlength{\grw}\setlength{\grw}{0.30\textwidth}%
  \setlength{\tabcolsep}{1pt}%
  \renewcommand{\arraystretch}{1.0}%
  \newcommand{\grimg}[2]{\begin{minipage}[t]{\grw}\centering\includegraphics[width=\grw,height=0.5625\grw]{#1}\par\nointerlineskip\vspace{2pt}{\footnotesize #2}\end{minipage}}%
  \newcommand{\grph}[2]{\begin{minipage}[t]{\grw}\centering\phbox{\grw}{#1}\par\nointerlineskip\vspace{2pt}{\footnotesize #2}\end{minipage}}%
  \begin{tabular}{@{}ccc@{}}
    \grimg{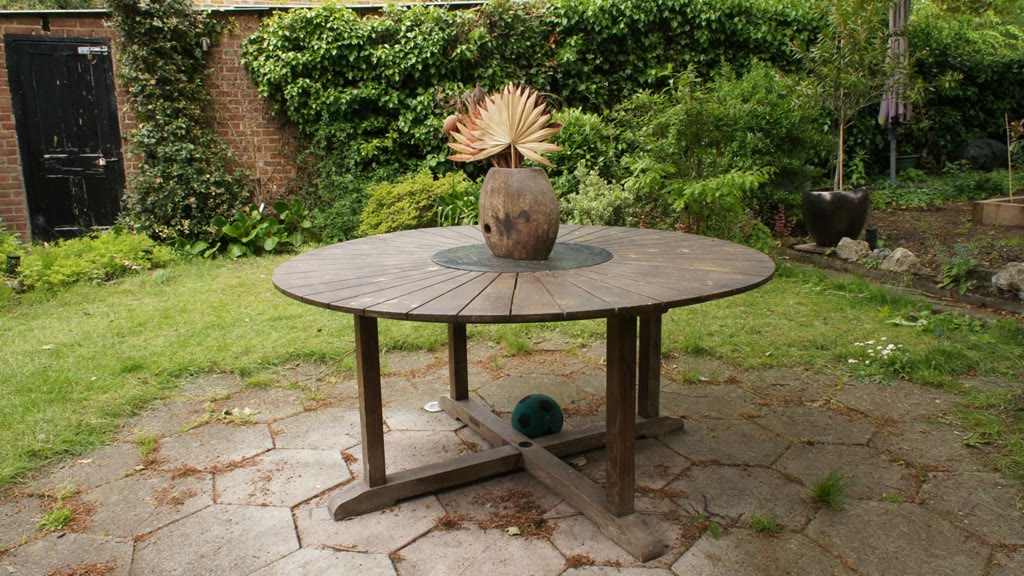}{Reference} & \grimg{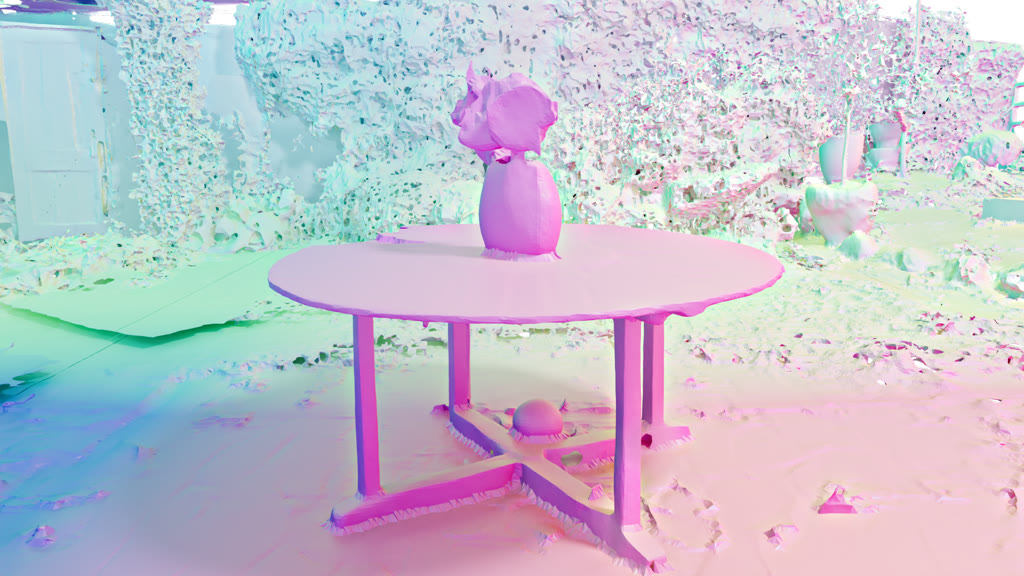}{Grog3D from 4 views} & \grimg{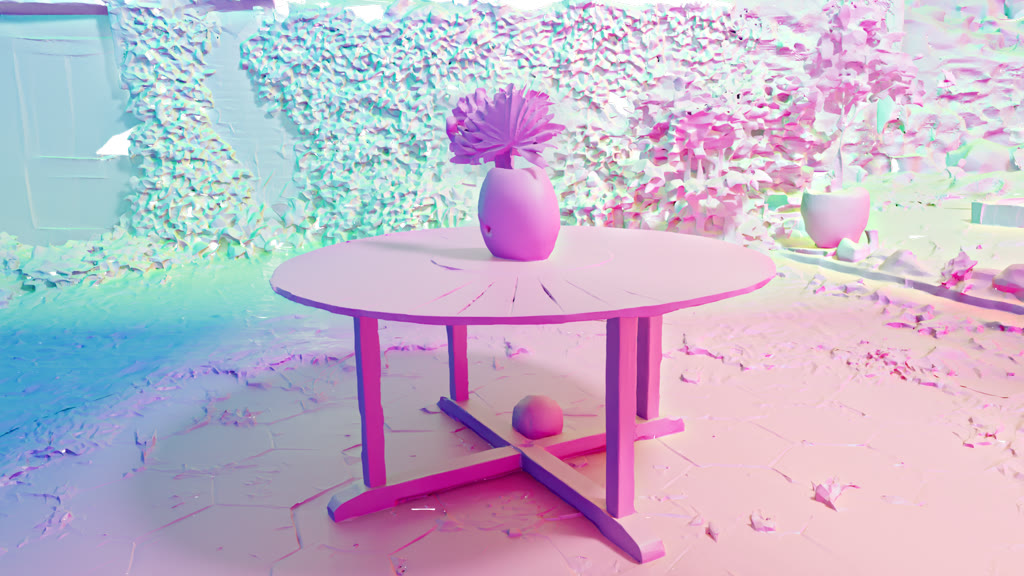}{Ours from 1 view} \\[7pt]
    \grimg{img/multiview/ignatius/input.jpg}{Reference} & \grimg{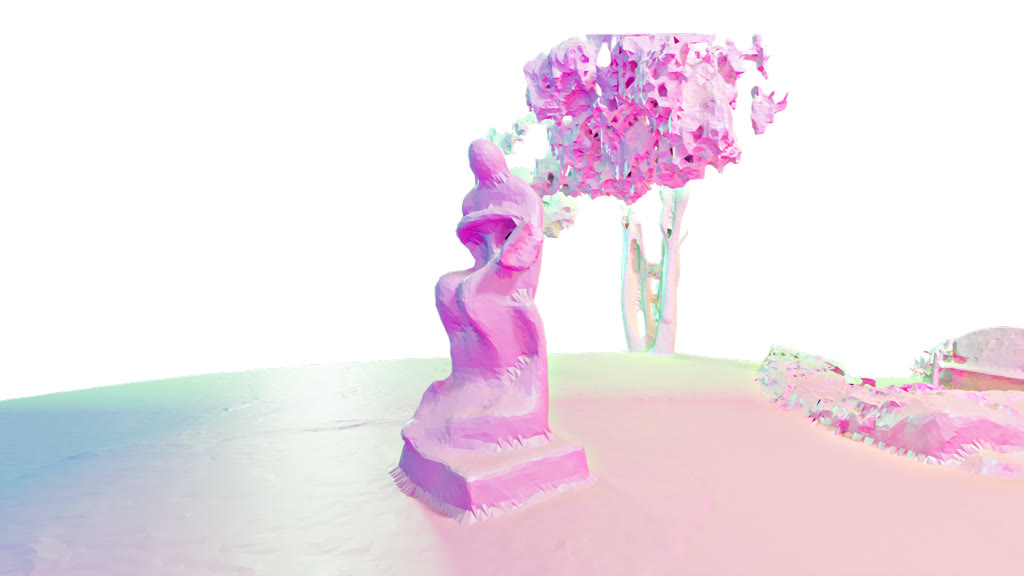}{Grog3D from 16 views} & \grimg{img/comparison/ignatius_16v/mesh.jpg}{Ours from 16 views} \\
  \end{tabular}
  \vspace{-4pt}
  \caption{\textbf{Comparison with the concurrent Grog3D~\cite{talegaonkar2026grog3d}.} The top row shows the garden scene, reconstructed by Grog3D from 4 views and by \methodname from the single view shown. Even with a single view, our method generates cleaner and more detailed meshes than Grog3D. The bottom row shows the Ignatius scene, reconstructed by both methods from the same 16 views. With the same inputs, our method generates more detailed and more complete results.}
  \label{fig:grog3d}
\end{figure*}

\Cref{tab:sv_completion} compares \methodname with the methods that complete the scene from one image, \cref{fig:spider_sv} details the comparison for each benchmark, and \cref{fig:comparison} (top) shows examples.
\methodname has the best mean rank on both groups of benchmarks.
Its surfaces are also more than twice as thin as those of the other methods.
The lead is clearest on measured or synthetic ground truth, where \methodname has a higher F-score than every baseline at both thresholds.
\surflo reaches a high recall, but with a low precision and a large spread: its points form a thick cloud around the ground truth (\cref{fig:spider_sv}).
For \methodname, latents sampled from the same image give scenes that agree on visible parts but differ on unseen geometry with different plausible completions, such as the back of objects or the space behind occluders (\cref{fig:diversity}).

From a single image, \cref{tab:sv_pointmaps} also compares \methodname with the pointmaps of VGGT-$\Omega$ and MoGe-3, which stay aligned with the image and only reconstruct the visible surface.
Our view-agnostic latent recovers much more of the scene, including its occluded and out-of-frustum parts (\cref{fig:teaser,fig:turnaround,fig:extrapolation}): its recall is higher from a threshold of $0.3\%$ on (\cref{tab:supp_sv_pointmaps}), its F-score from $1\%$ on, and its F1-AUC, which integrates the F-score over all thresholds, is higher than that of both pointmap models on both groups of benchmarks.
It is less precise at very tight thresholds, and thus trades a little precision for a much more complete scene.
\Cref{fig:supp_sv_specialized} shows more single-view reconstructions.

\subsection{Multi-View Reconstruction}
\label{sec:sota}

\Cref{tab:mv_global} compares the global surfaces reconstructed from 2 to 16 views, and \cref{fig:spider_mv} details each benchmark with 16 views.
\methodname has the best F-score at every number of views and at both thresholds, and with 16 views, the best F-score, precision, and normal error on every benchmark.
The fused pointmaps of VGGT and VGGT-$\Omega$ are about as thin as our surfaces, since depth fusion keeps a single level set, but they are less complete: their recall is lower than ours on every benchmark but DTU.
\surflo also decodes points from a fixed-size scene latent, and has a high recall, but its precision is about half of ours and its surfaces are about three times thicker.
With a regressed latent, its points spread in a thick shell wherever the views leave room for doubt (\cref{fig:comparison}), which inflates its recall but not its precision.
With a generated latent, \methodname reaches 1.2 to 1.5 times the F-score of \surflo at $\tau = \tauMV$, and is the only method whose surfaces are both complete and thin.
Its normals are also the most accurate, with a median angular error of $20^\circ$ to $25^\circ$, against $32^\circ$ to $40^\circ$ for the other methods (bottom of \cref{tab:mv_global}).
\Cref{fig:multiview} shows more reconstructions from 16 views.
\Cref{fig:grog3d} compares our meshes with those of the concurrent Grog3D~\cite{talegaonkar2026grog3d}, which also generates complete scenes from sparse views.

\subsection{Decoding and Meshing}
\label{sec:pointflow}
\label{sec:meshing}
\begin{table}[t]
  \caption{\textbf{Scaling autoencoders to scenes with point flow.} Ground-truth crops of held-out DL3DV scenes are encoded, then read as the level set of a TSDF ($384^3$ grid, as in Dora) or with our point-flow decoder. A second GT sample gives an upper bound.}
  \label{tab:autoencoder}
  \centering
  \footnotesize
  \setlength{\tabcolsep}{3pt}
  \begin{tabularx}{\linewidth}{@{}l YYYY}
    \toprule
    & \multicolumn{2}{c}{Crop radius 1} & \multicolumn{2}{c}{Crop radius 3} \\
    \cmidrule(lr){2-3}\cmidrule(lr){4-5}
    Method & F1$_{0.1}\uparrow$ & F1$_{0.3}\uparrow$ & F1$_{0.1}\uparrow$ & F1$_{0.3}\uparrow$ \\
    \hline
    \textcolor{mygrey}{Ground truth, resampled} & \textcolor{mygrey}{95.6} & \textcolor{mygrey}{100.0} & \textcolor{mygrey}{91.9} & \textcolor{mygrey}{99.9} \\
    Dora, TSDF~\cite{chen2025dora} & \tbest 52.3 & \tbest 70.7 & \tbest 32.9 & \sbest 64.4 \\
    Ours, TSDF                     & \sbest 58.0 & \sbest 72.4 & \sbest 36.7 & \sbest 64.4 \\
    \textbf{Ours, point flow}      & \best 78.4 & \best 98.3 & \best 66.5 & \best 96.4 \\
    \hline
  \end{tabularx}
  \vspace{-10pt}%
\end{table}

\noindent\textbf{Point flow \vs TSDF.}
\Cref{tab:autoencoder} evaluates the autoencoder alone. We encode ground-truth crops of the held-out DL3DV scenes and read each latent in two ways: either as the zero level set of a TSDF head, extracted on a $384^3$ grid as in Dora~\cite{chen2025dora}, or as points flowed by our point-flow decoder.
Fine-tuning on scene crops improves the F-score of the released Dora, but reading the latent with the point-flow decoder matters much more: the F-score at $0.1\%$ rises by 20 to 30 points, and reaches 96 to 98 at $0.3\%$, close to the ceiling given by a second ground-truth sample.
The point flow thus finds the surface without dense sampling, while the TSDF describes it around the decoded points (\cref{sec:ae}).

\begin{figure*}[tp]
  \centering
  \newlength{\dvw}\setlength{\dvw}{0.242\textwidth}%
  \setlength{\tabcolsep}{1pt}%
  \renewcommand{\arraystretch}{1.0}%
  \newcommand{\dvimg}[1]{\begin{minipage}[c]{\dvw}\includegraphics[width=\dvw,height=0.5625\dvw]{#1}\end{minipage}}%
  \newcommand{\dvph}[1]{\begin{minipage}[c]{\dvw}\phbox{\dvw}{#1}\end{minipage}}%
  \begin{tabular}{@{}cccc@{}}
    \footnotesize Input & \footnotesize Mesh from seed 1 & \footnotesize Mesh from seed 2 & \footnotesize Mesh from seed 3 \\[1pt]
    \dvimg{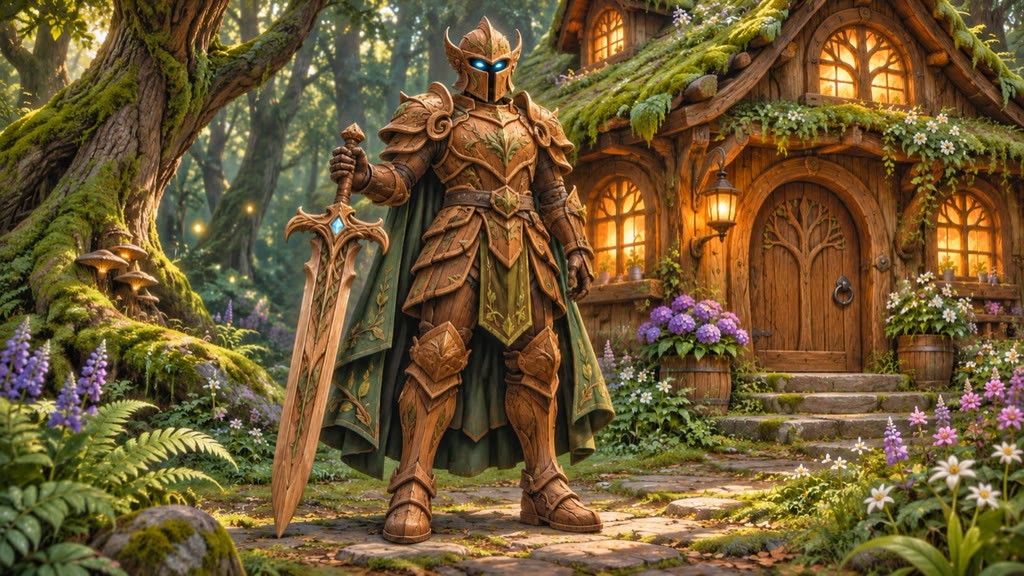} & \dvimg{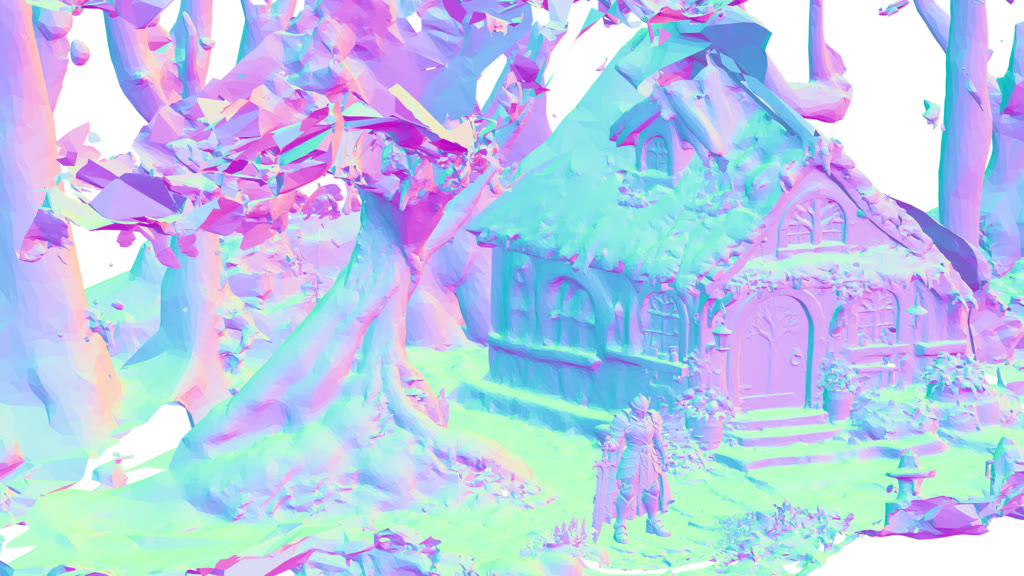} & \dvimg{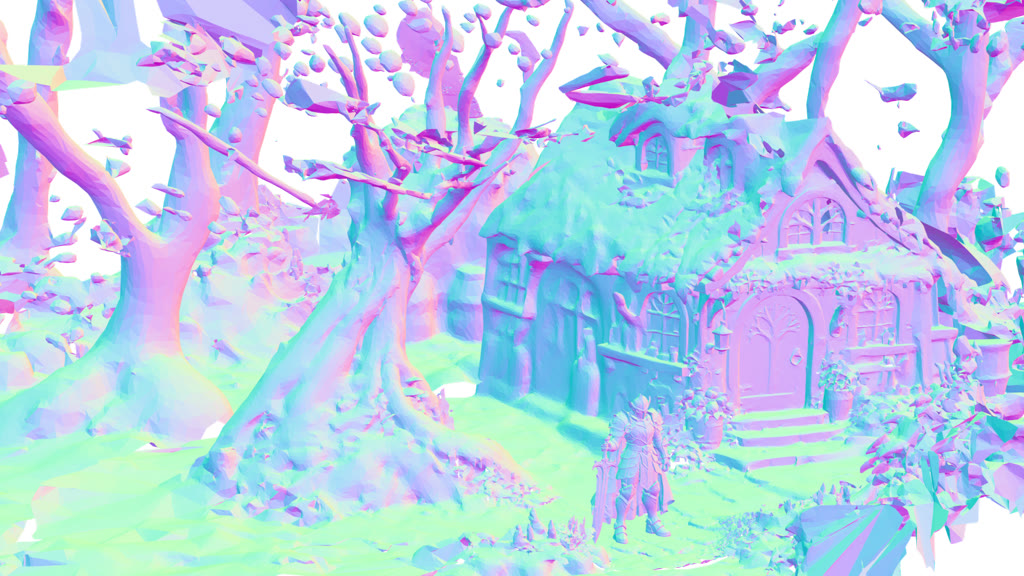} & \dvimg{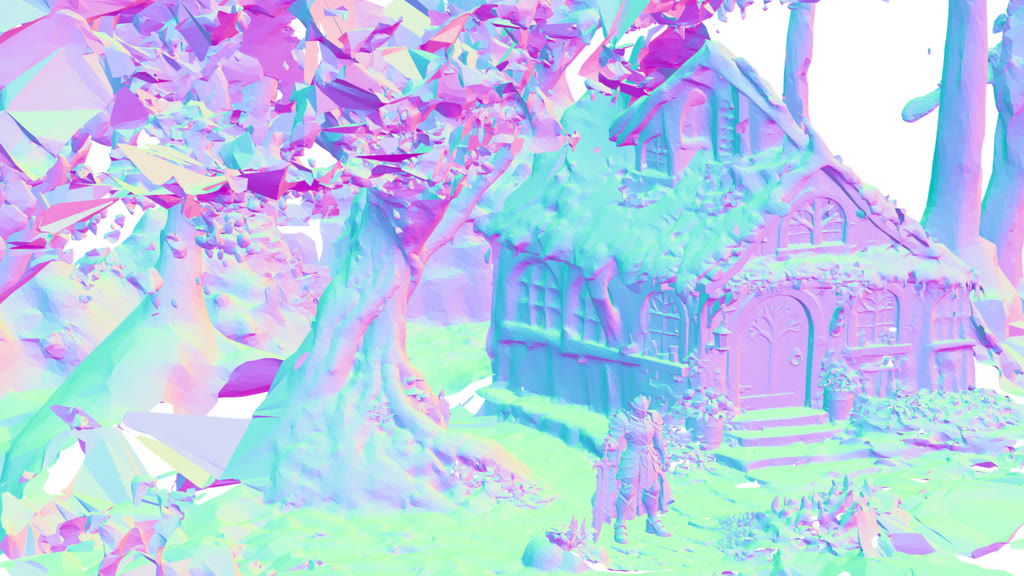} \\
    \dvimg{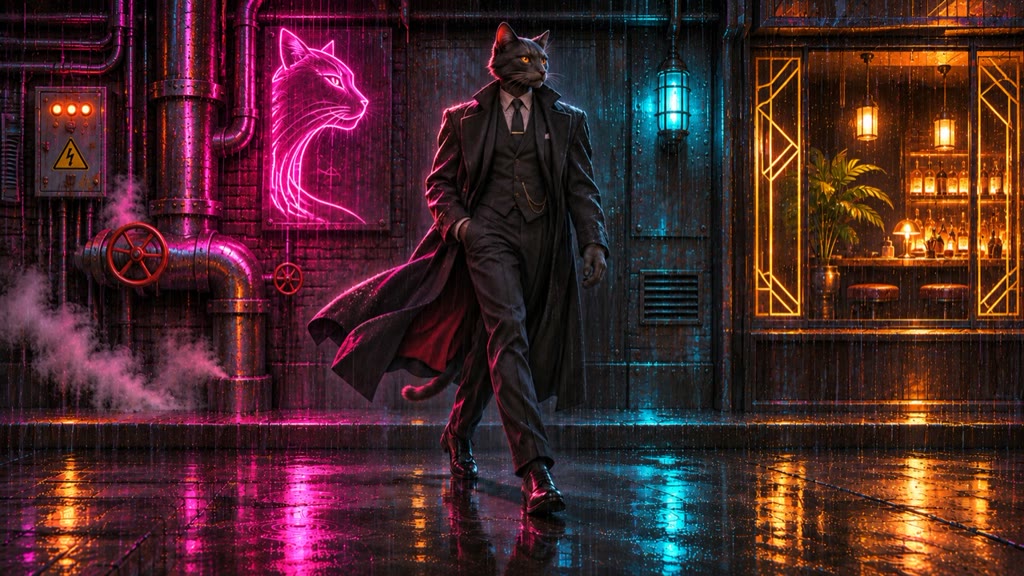} & \dvimg{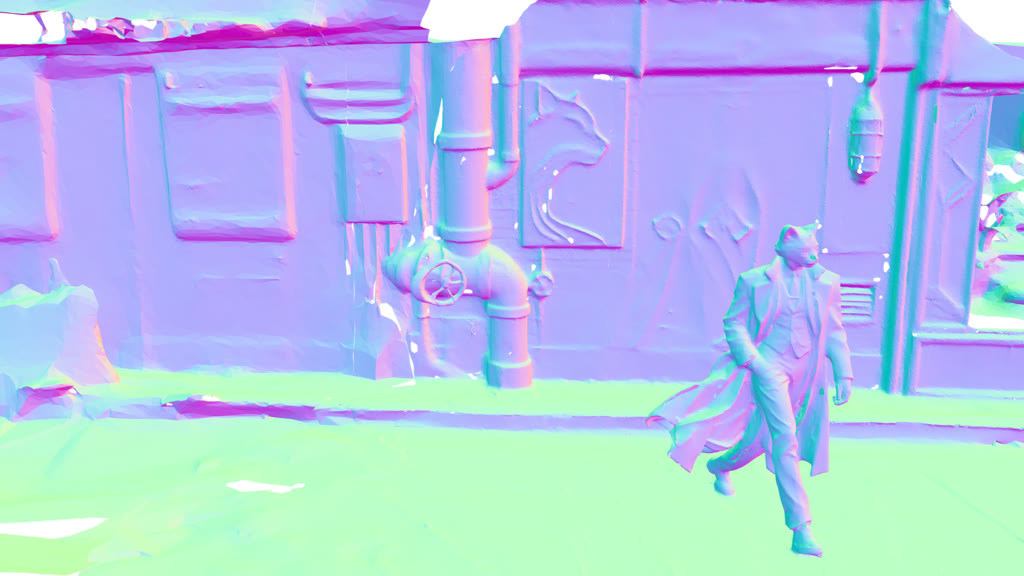} & \dvimg{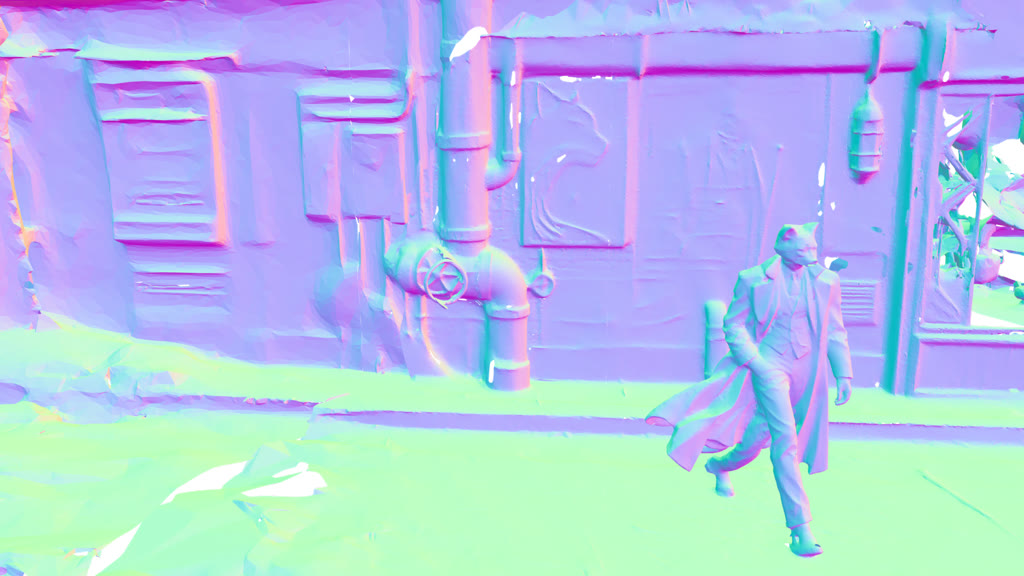} & \dvimg{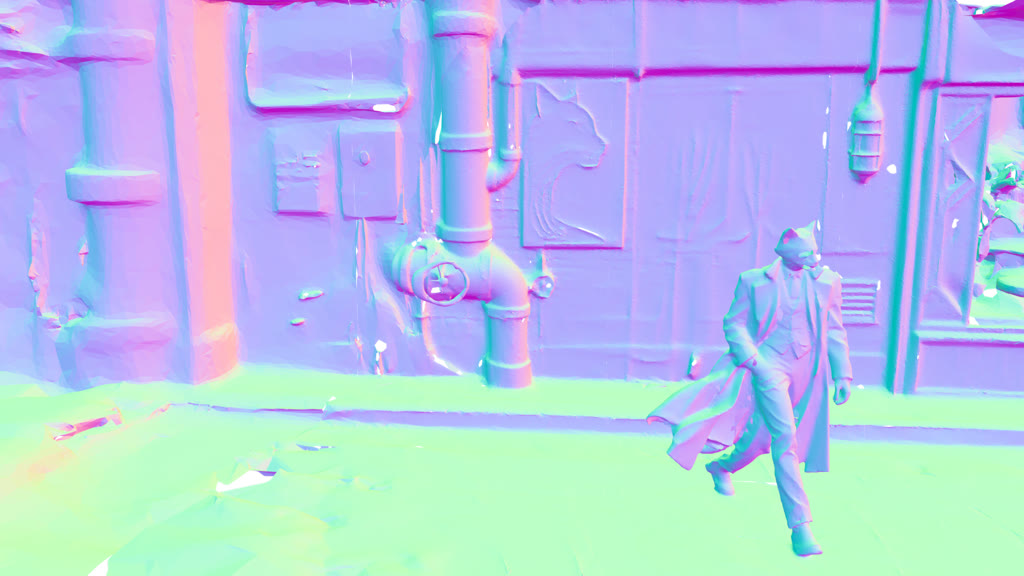} \\
  \end{tabular}
  \vspace{-4pt}
  \caption{\textbf{Diversity of the samples generated with different seeds.} For each scene, the figure shows the input image and the meshes generated from this single image with three different seeds. The meshes are rendered from another viewpoint that shows parts of the scene hidden in the input image. The parts of the scene seen in the input vary very little across seeds, while the occluded and out-of-frustum areas change. In the first scene, the extrapolated trees of the forest are placed differently for each seed, and those of seed 2 have fewer leaves. The part of the house hidden by the character is also completed with windows of different shapes. In the second scene, the seeds extend the street in different ways: for instance, seed 3 adds a structured object on the left, a large pipe, to complete the scene.}
  \label{fig:diversity}
\end{figure*}

\begin{table}[t]
  \caption{\textbf{From points to meshes.} Meshes extracted from our generated latent and decoded points, on the held-out DL3DV scenes, either as the level set of the TSDF head or with our generative mesher. The spread measures the sharpness (lower is sharper).}
  \label{tab:meshing}
  \centering
  \scriptsize
  \setlength{\tabcolsep}{2.4pt}
  \begin{tabularx}{\linewidth}{@{}l YYYY YYYY}
    \toprule
    & \multicolumn{4}{c}{16 views} & \multicolumn{4}{c}{Single view} \\
    \cmidrule(lr){2-5}\cmidrule(lr){6-9}
    Output & F1$_{0.1}$ & F1$_{0.3}$ & F1$_{1}$ & Spr. & F1$_{0.1}$ & F1$_{0.3}$ & F1$_{1}$ & Spr. \\
    \hline
    \textcolor{mygrey}{Decoded points} & \textcolor{mygrey}{45.4} & \textcolor{mygrey}{73.7} & \textcolor{mygrey}{90.6} & \textcolor{mygrey}{0.24} & \textcolor{mygrey}{22.6} & \textcolor{mygrey}{47.1} & \textcolor{mygrey}{72.4} & \textcolor{mygrey}{0.21} \\
    TSDF mesh            & \tbest 35.5 & \tbest 60.9 & \tbest 84.8 & \best 0.14  & \tbest 15.1 & \tbest 32.5 & \tbest 58.4 & \tbest 0.17 \\
    Generated, $512^3$   & \sbest 41.2 & \sbest 69.1 & \sbest 88.1 & \sbest 0.15 & \best 17.4  & \sbest 37.0 & \best 60.5  & \best 0.15 \\
    Generated, $1024^3$  & \best 42.0  & \best 70.1  & \best 88.5  & \sbest 0.15 & \sbest 17.3 & \best 37.2  & \sbest 60.3 & \best 0.15 \\
    \hline
  \end{tabularx}
  \vspace{-10pt}%
\end{table}

\noindent\textbf{From points to meshes.}
\Cref{tab:meshing} compares our points with the meshes extracted from the same latents, on the held-out DL3DV scenes, and \cref{fig:supp_sv_specialized,fig:multiview} show both on several scenes.
The TSDF mesh loses detail: with 16 views, its F-score at $0.1\%$ is $35.5$, against $45.4$ for the points.
The generative mesher recovers most of this gap, and improves on the TSDF mesh at every threshold.
The points keep the best F-score, while the meshes are thinner by construction.

\subsection{Ablations}
\label{sec:analysis}

\begin{table}[t]
  \caption{\textbf{Ablations of the latent flow} at 100K training iterations, on held-out DL3DV scenes. F1 at $\tau = 0.1\%$ from one view (SV) and averaged over 2 to 16 views (MV), and median normal error (N.~err.). PE: positional encoding. CFG: classifier-free guidance.}
  \label{tab:ablations}
  \centering
  \footnotesize
  \setlength{\tabcolsep}{3pt}
  \begin{tabularx}{\linewidth}{@{}l YYY}
    \toprule
    Variant & SV F1$_{0.1}\uparrow$ & MV F1$_{0.1}\uparrow$ & N.~err. (deg.)$\downarrow$\\
    \hline
    \textbf{Ours}        & \sbest 21.6 & \sbest 35.8 & \best 19.1 \\
    \textbf{Ours + MoGe-3 tokens} & \best 21.8 & \best 36.4 & 19.5 \\
    Ours, VGGT tokens    & 20.8 & 34.7 & \sbest 19.3 \\
    W/o ordered slots    & \tbest 21.1 & \tbest 35.6 & \tbest 19.4 \\
    W/o crop-aware PE    & 13.8 & 21.2 & 25.4 \\
    W/o CFG              & 16.0 & 29.1 & 23.3 \\
    \hline
  \end{tabularx}
  \vspace{-10pt}%
\end{table}

\Cref{tab:ablations} reports ablations of the latent flow on the held-out DL3DV scenes, after 100K training iterations (full results in \cref{tab:supp_ablations}).
The crop-aware positional encoding matters most: without it, the F-score at $0.1\%$ drops by about 40\%, and the normal error rises by $6^\circ$.
Classifier-free guidance comes next, while the ordered latent slots and the MoGe-3 tokens bring small gains, and VGGT costs about one point of F-score against VGGT-$\Omega$.

\section{Limitations and Conclusion}
\label{sec:conclusion}

We presented \methodname, a feed-forward model that reconstructs full 3D scenes from one or several unposed images by learning a \emph{distribution over surface distributions}.
A latent flow samples one plausible scene latent from the images, unseen parts included, and a point flow decodes any number of points from it, which agree on one surface, whereas the points of \surflo blur under ambiguity.
A generative mesher turns these points into detailed meshes, without test-time optimization or rendering.
In future work, the scene latent could also encode the appearance of the scene.

\noindent\textbf{Limitations.}
\methodname relies on a frozen backbone to place and condition its crops, and fails when this backbone fails, \eg on extreme viewpoints.
The detail a latent can hold is bounded by its number of tokens relative to the crop size: nested crops mitigate this, but fine structures far from the scene center remain coarse.
The generative mesher only generates surfaces in the cells that hold decoded points, so it cannot recover missing surfaces, and it takes minutes per scene.
Since training surfaces are themselves reconstructions~\cite{gomez2026gaussian}, \methodname can reproduce their errors: missing transparent objects, sky artifacts, \etc.

\section*{Acknowledgments}
This work was granted access to the HPC resources of IDRIS under the allocations 2026-A0201017525 and 2026-AD011013387R4 made by GENCI.
This work is supported in part by the Google Cloud Research Credits program and the Gemini Academic Program.
Large language models (Claude by Anthropic and Gemini by Google) helped edit the text and write code.
The authors checked every reference and take full responsibility for the content.

\clearpage
{
    \small
    \bibliographystyle{ieeenat_fullname}
    \bibliography{main}
}

\twocolumn[{\centering\Large\bfseries Appendix\par\vspace{1.5em}}]
\appendix
\renewcommand{\thesection}{\Alph{section}}
\crefalias{section}{appendix}%

This appendix is organized as follows.
\begin{itemize}
  \item \Cref{sec:supp_ae}: the architecture and training of the scene autoencoder, including our point-flow decoder.
  \item \Cref{sec:supp_lf}: the architecture, conditioning, and training of the latent flow.
  \item \Cref{sec:supp_inference}: the sampling of latents over nested crops, TSDF meshing, and runtimes.
  \item \Cref{sec:supp_genmesh}: the generative mesher, derived from TRELLIS.2~\cite{xiang2026trellis2}.
  \item \Cref{sec:supp_eval}: the evaluation protocol, from alignment to metrics and baselines.
  \item \Cref{sec:supp_results}: additional results, namely the comparison with single-view pointmaps, the full ablations, and the effect of the crop size on detail.
\end{itemize}
Code and models will be released on the project page.

\section{Scene Autoencoder}
\label{sec:supp_ae}
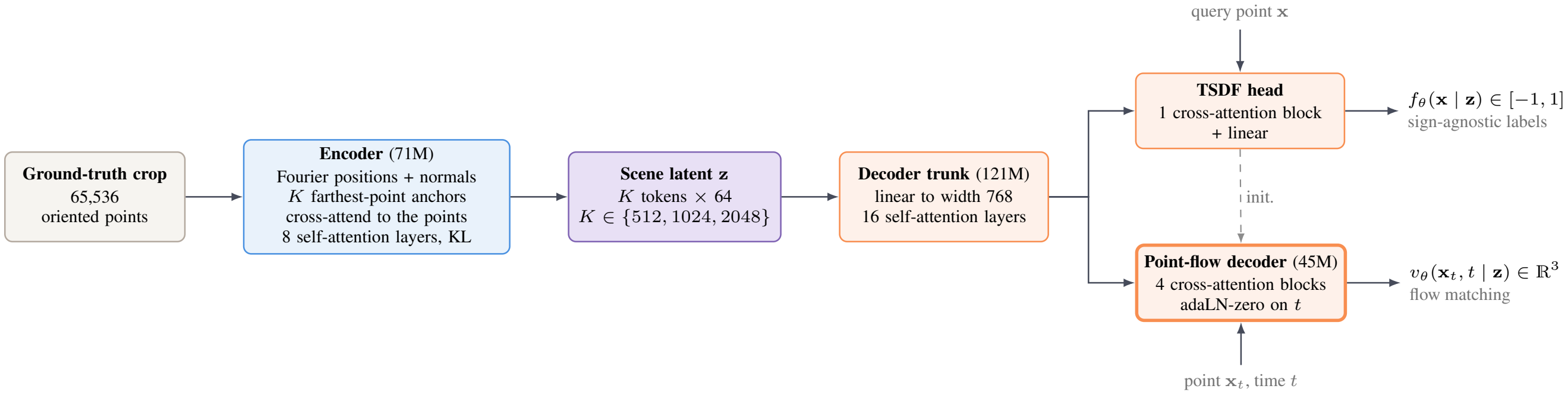
\begin{figure*}[t]
  \centering
  \resizebox{\textwidth}{!}{%
  \begin{tikzpicture}[
      font=\scriptsize,
      box/.style={rounded corners=3pt, line width=0.6pt, align=center, inner sep=3pt, minimum height=1.25cm},
      enc/.style={box, draw=pipeBlue, fill=pipeBlue!12},
      dec/.style={box, draw=pipeOrange, fill=pipeOrange!12},
      lat/.style={box, draw=latBorder, fill=latFill},
      dat/.style={box, draw=imgBorder, fill=imgFill},
      arr/.style={-{Latex[length=1.6mm]}, flowArrow, line width=0.6pt},
      note/.style={font=\scriptsize, text=black!55, align=center}]
    \node[dat, text width=2.3cm] (in) {\textbf{Ground-truth crop}\\[1pt]65,536\\oriented points};
    \node[enc, text width=3.5cm, right=0.8cm of in] (enc) {\textbf{Encoder} (71M)\\[1pt]Fourier positions + normals\\$\Ntok$ farthest-point anchors\\cross-attend to the points\\8 self-attention layers, KL};
    \node[lat, text width=2.75cm, right=0.8cm of enc] (z) {\textbf{Scene latent} $\bz$\\[1pt]$\Ntok$ tokens $\times$ 64\\\mbox{$\Ntok \in \{512, 1024, 2048\}$}};
    \node[dec, text width=2.7cm, right=0.8cm of z] (trunk) {\textbf{Decoder trunk} (121M)\\[1pt]linear to width 768\\16 self-attention layers};
    \node[dec, text width=2.7cm, minimum height=1.05cm, anchor=west] (tsdf) at ($(trunk.east) + (1.2, 1.2)$) {\textbf{TSDF head}\\[1pt]1 cross-attention block\\+ linear};
    \node[dec, line width=1.3pt, text width=2.7cm, minimum height=1.05cm, anchor=west] (flow) at ($(trunk.east) + (1.2, -1.2)$) {\textbf{Point-flow decoder} (45M)\\[1pt]4 cross-attention blocks\\adaLN-zero on $t$};
    \node[align=left, anchor=west] (otsdf) at ($(tsdf.east) + (0.75, 0)$) {$\tsdf(\bx \mid \bz) \in [-1, 1]$\\[1pt]\textcolor{black!55}{sign-agnostic labels}};
    \node[align=left, anchor=west] (oflow) at ($(flow.east) + (0.75, 0)$) {$\vpt(\xt, t \mid \bz) \in \IR^3$\\[1pt]\textcolor{black!55}{flow matching}};
    \node[note, above=0.6cm of tsdf] (qt) {query point $\bx$};
    \node[note, below=0.6cm of flow] (qf) {point $\xt$, time $t$};
    \draw[arr] (in) -- (enc);
    \draw[arr] (enc) -- (z);
    \draw[arr] (z) -- (trunk);
    \draw[arr] (trunk.east) -- ++(0.55, 0) |- (tsdf.west);
    \draw[arr] (trunk.east) -- ++(0.55, 0) |- (flow.west);
    \draw[arr] (qt) -- (tsdf);
    \draw[arr] (qf) -- (flow);
    \draw[arr] (tsdf) -- (otsdf);
    \draw[arr] (flow) -- (oflow);
    \draw[-{Latex[length=1.4mm]}, black!45, dashed, line width=0.5pt] (tsdf.south) -- node[note, right, inner sep=2pt] {init.} (flow.north);
  \end{tikzpicture}}
  \vspace{-12pt}
  \caption{\textbf{Scene autoencoder.} The encoder compresses 65,536 oriented points of a ground-truth crop into a scene latent $\bz$ of $\Ntok$ tokens with 64 channels, a trunk of 16 self-attention layers processes $\bz$ once, and two readouts query it through cross-attention, for each 3D point independently. Our point-flow decoder samples any number of surface points directly from the latent, whereas Dora~\cite{chen2025dora} reads its latent only as the level set of a TSDF. Its first block is initialized from the TSDF head (dashed). The encoder, the trunk, and the TSDF head are fine-tuned from Dora on scene crops.}
  \label{fig:supp_arch_ae}
\end{figure*}

\begin{table*}[t]
  \caption{\textbf{Training hyperparameters, model sizes, and compute} of the autoencoder, the latent flow, and the generative mesher. Parameter counts exclude the frozen backbones (VGGT or VGGT-$\Omega$, MoGe-3, and DINOv3). Training times sum the per-step times of the final runs, without validation. The time of the latent flow is for the model with MoGe-3 tokens.}
  \label{tab:supp_hyperparams}
  \centering
  \scriptsize
  \setlength{\tabcolsep}{3pt}
  \begin{tabularx}{\textwidth}{@{}l LLL}%
    \toprule
    & Autoencoder & Latent flow & Generative mesher ($512^3$ / $1024^3$) \\
    \hline
    Initialization        & Dora v1.1~\cite{chen2025dora}          & random                                  & TRELLIS.2~\cite{xiang2026trellis2}, frozen ($1024^3$: from $512^3$) \\
    Parameters            & 236M (192M + 45M point-flow decoder)       & 248M (317M with MoGe-3)                 & 1.3B frozen + 201M trainable, each \\
    Latent                & $\{512, 1024, 2048\}$ tokens, $\dlat = 64$ & same, curriculum             & 32 channels on $32^3$ / $64^3$ cells \\
    Crops                 & 50\% centered, 50\% off-center          & 50\% centered, 50\% off-center          & 3 centered, 3 off-center per scene \\
    Views per item        & --                                      & 1 to 16                                 & 2 to 16 \\
    Iterations            & 22K (TSDF) + 22K (+ point flow)          & 400K                                    & 100K per resolution \\
    Batch                 & 32 crops                                 & 24 crops (12 scenes)                  & up to 12K / 20K tokens per GPU \\
    Optimizer             & AdamW, $\beta = (0.9, 0.99)$            & Muon + AdamW                            & Muon + AdamW \\
    Learning rate         & $10^{-5}$ (head: $10^{-4}$), cosine     & $10^{-4}$, constant                     & $10^{-4}$ (LoRA: $3 \times 10^{-5}$) \\
    Warm-up               & 1K                                       & 2K                                      & 2K \\
    Time distribution     & logit-normal $(2.0, 1.6)$               & logit-normal $(0, 1)$                   & uniform \\
    Other                 & KL weight $10^{-3}$, fp16               & CFG drop 0.1, EMA 0.9999, bf16          & CFG drop 0.1, EMA 0.9999, bf16 \\
    Hardware              & 4 H100                                   & 4 H100                                  & 8 A100 \\
    Training time         & 3.2\,h + 4.8\,h (32 H100-hours)          & 59.1\,h (236 H100-hours)                 & 70.0\,h / 136.6\,h (560 / 1,090 A100-hours) \\
    \hline
  \end{tabularx}
\end{table*}

\noindent\textbf{Architecture.}
\Cref{fig:supp_arch_ae} presents the architecture of our autoencoder.
We start from the released weights of Dora~\cite{chen2025dora} (version 1.1, 192M parameters).
The encoder (71M parameters) embeds the positions of 65,536 points of the crop with Fourier features and appends their normals.
We use farthest point sampling with a random start to select 512 to 2048 points as anchors: their embeddings then cross-attend to all input points.
Eight self-attention layers and a KL bottleneck follow, producing $\dlat = 64$ channels per token.
The scene latent $\bz$ thus has $\Ntok \times 64$ entries, with one token per anchor point.
The decoder trunk (121M parameters) projects the latent back to a width of 768 and applies 16 self-attention layers.
The TSDF head, a single cross-attention block followed by a linear layer, predicts the TSDF at any query point $\bq \in \IR^3$.
The point-flow decoder, which is new and has no counterpart in Dora, stacks four such blocks, whose layer normalizations are modulated by the flow time $t$ through adaLN-zero~\cite{peebles2023scalable}, and a zero-initialized output layer that predicts the velocity of any point $\xt$ (45M parameters in all).
Neither head lets query points interact, so the points follow independent ODEs, and any number of them can be decoded in chunks.

\noindent\textbf{Crops and inputs.}
The ground-truth surfaces of DL3DV-10K-Meshed~\cite{guedon2026surflo}, reconstructed with Gaussian Wrapping~\cite{gomez2026gaussian}, come with $10^7$ oriented points per scene.
A crop is the part of a scene inside a ball of any center and radius.
Each crop is mapped to the unit box, so the autoencoder sees every crop in the same canonical frame, wherever it lies in the scene.
During training, crops have random centers and random radii between 1 and 3 scene units.
They are augmented with a random rotation and mirroring.
The 65,536 input points are drawn at random from the ground-truth points within the crop.
The number of anchor points $\Ntok$ is drawn at each iteration in $\{512, 1024, 2048\}$ with probabilities $\{0.25, 0.25, 0.5\}$, as in Dora.

\noindent\textbf{TSDF labels.}
Dora supervises its TSDF with the inside and outside of watertight meshes, but scene surfaces are open and have no inside.
The labels therefore come from the oriented ground-truth points alone, and their normals are fed to the encoder as they are, without making the surface watertight.
Let $\bq$ be a query in box units, $\bp$ its nearest ground-truth point, $\bn$ the normal of $\bp$, $d = \lVert \bq - \bp \rVert$ and $\delta = 0.015$ the truncation.
Within a band $d < \delta$ around the surface, we regress the truncated signed distance $\mathrm{clip}((\bp - \bq)\cdot\bn, -\delta, \delta)/\delta$ (positive inside, as in Dora) with a squared error on $\tsdf(\bq)$.
Beyond the band, the sign is undefined for open surfaces, and we regress $\min(d, \delta)/\delta$ with a squared error on $\lvert \tsdf(\bq) \rvert$, following sign-agnostic learning~\cite{atzmon2020sal}.
Free-space labels turn some of these far queries into signed ones: a uniform query farther than $\delta$ from the ground truth, which at least two input views see in front of the backbone's depth by a relative margin of $10\%$, is labeled outside ($-1$).
Queries are drawn near the input points (with Gaussian offsets of $10^{-3}$ to $10^{-2}$ box units) and uniformly in the box, in the same proportions as Dora.

\noindent\textbf{Point-flow decoder.}
For each crop, the targets are 8,192 ground-truth points of the crop, paired at random with as many source points drawn from a Gaussian $\calN(\mathbf{0}, \bI)$ in box units.
Times follow a logit-normal distribution of location $2.0$ and scale $1.6$, which favors times close to the data.
Unlike in \surflo, normals are not flowed: they are read from the gradient of the TSDF at the decoded points.
Near the surface, the velocity of a point is aligned with the gradient of the TSDF, up to its sign, so the features learned for the TSDF also serve the point flow.
We therefore initialize the first block of the point-flow decoder with the weights of the TSDF head.
In our experiments, the TSDF loss, which also trains the trunk shared with the point flow (\cref{eq:supp_ae}), acts as an implicit regularizer: it stabilizes training and helps recover sharper, finer geometry near the surface.

\noindent\textbf{Training.}
Training has two phases.
We first fine-tune the encoder, the trunk, and the TSDF head for 22K iterations with $\calL_{\mathrm{TSDF}} + \beta\,\calL_{\mathrm{KL}}$, where $\calL_{\mathrm{TSDF}}$ is the squared error on the TSDF labels above and $\calL_{\mathrm{KL}}$ the KL term of the bottleneck.
We then add the point-flow decoder and train everything for 22K more iterations with the full loss
\begin{equation}
  \calL_{\mathrm{AE}} = \calL_{\mathrm{TSDF}} + \lambda\, \calL_{\mathrm{FM}} + \beta\, \calL_{\mathrm{KL}} \> ,
  \label{eq:supp_ae}
\end{equation}
where $\calL_{\mathrm{FM}}$ is the flow-matching loss of \cref{eq:fm}, $\lambda = 1$, and $\beta = 10^{-3}$ (\cref{tab:supp_hyperparams}).

\section{Latent Flow}
\label{sec:supp_lf}
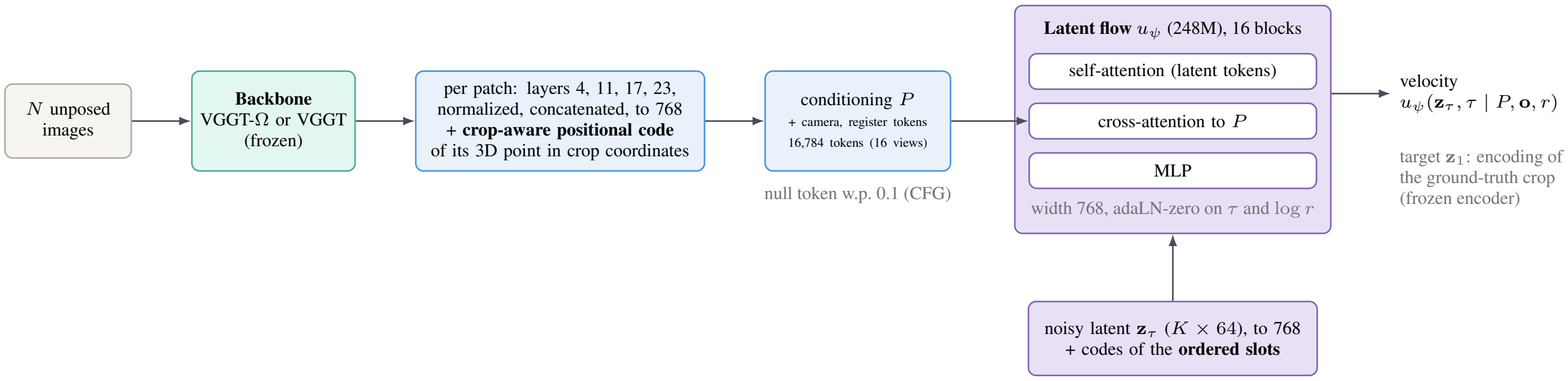
\begin{figure*}[t]
  \centering
  \resizebox{\textwidth}{!}{%
  \begin{tikzpicture}[
      font=\scriptsize,
      box/.style={rounded corners=3pt, line width=0.6pt, align=center, inner sep=3pt},
      frz/.style={box, draw=pipeMint!80!black, fill=pipeMint!18},
      cond/.style={box, draw=pipeBlue, fill=pipeBlue!12},
      lat/.style={box, draw=latBorder, fill=latFill},
      sub/.style={box, draw=latBorder, fill=white, text width=3.75cm, minimum height=0.48cm, inner sep=2pt},
      dat/.style={box, draw=imgBorder, fill=imgFill},
      arr/.style={-{Latex[length=1.6mm]}, flowArrow, line width=0.6pt},
      note/.style={font=\scriptsize, text=black!55, align=center}]
    \node[dat, text width=1.5cm, minimum height=1.0cm] (img) {$N$ unposed\\images};
    \node[frz, text width=2.0cm, minimum height=1.35cm, right=0.8cm of img] (vggt) {\textbf{Backbone}\\VGGT-$\Omega$ or VGGT\\(frozen)};
    \node[cond, text width=3.7cm, minimum height=1.35cm, right=0.8cm of vggt] (patch) {per patch: layers 4, 11, 17, 23,\\normalized, concatenated, to 768\\+ \textbf{crop-aware positional code}\\of its 3D point in crop coordinates};
    \node[cond, text width=2.3cm, minimum height=1.35cm, right=0.8cm of patch] (P) {conditioning $\cond$\\{\tiny + camera, register tokens}\\{\tiny 16,784 tokens (16 views)}};
    \node[note, below=0.08cm of P] {null token w.p.\ 0.1 (CFG)};
    \coordinate (col) at ($(P.east) + (3.0, 0)$);
    \node[sub] (ca) at (col) {cross-attention to $\cond$};
    \node[sub, above=0.17cm of ca] (sa) {self-attention (latent tokens)};
    \node[sub, below=0.17cm of ca] (mlp) {MLP};
    \node[inner sep=1pt, above=0.14cm of sa] (title) {\textbf{Latent flow} $\vlat$ (248M), 16 blocks};
    \node[note, inner sep=1pt, below=0.12cm of mlp] (ada) {width 768, adaLN-zero on $\tau$ and $\log r$};
    \begin{scope}[on background layer]
      \node[lat, fit=(title)(sa)(mlp)(ada), inner sep=5pt] (blk) {};
    \end{scope}
    \node[lat, text width=3.7cm, minimum height=1.0cm, below=0.9cm of blk] (zt) {noisy latent $\bz_\tau$ ($\Ntok \times 64$), to 768\\+ codes of the \textbf{ordered slots}};
    \node[align=left, anchor=west] (out) at ($(blk.east) + (0.8, 0.35)$) {velocity\\$\vlat(\bz_\tau, \tau \mid \cond, \bo, r)$};
    \node[note, align=left, anchor=north west] at ($(out.south west) + (0, -0.25)$) {target $\bz_1$: encoding of\\the ground-truth crop\\(frozen encoder)};
    \draw[arr] (img) -- (vggt);
    \draw[arr] (vggt) -- (patch);
    \draw[arr] (patch) -- (P);
    \draw[arr] (P.east) -- (ca.west);
    \draw[arr] (zt) -- (blk);
    \draw[arr] (blk.east |- out.west) -- (out.west);
  \end{tikzpicture}}
  \vspace{-12pt}
  \caption{\textbf{Latent flow.} The frozen backbone gives one token per image patch, with a crop-aware positional code of the 3D point it predicts for the patch, plus camera and register tokens. Each of the 16 blocks updates the noisy latent tokens, which carry the codes of their ordered slots, with self-attention, cross-attention to the conditioning tokens $\cond$, and an MLP, modulated by the flow time $\tau$ and the crop radius $r$.}
  \label{fig:supp_arch_lf}
\end{figure*}

\noindent\textbf{Scene frame.}
All quantities are expressed in the frame of the backbone, whose origin is the first camera.
The scene center is the median of the backbone's 3D points, and the scene scale $s$, our scene unit, is the median distance of these points to the scene center.
A crop is a ball of any center $\bo$ and radius $r \times s$, \ie equal to $r$ in scene units.

\noindent\textbf{Architecture.}
\Cref{fig:supp_arch_lf} illustrates the architecture of the latent flow.
Each of the 16 blocks applies self-attention among the latent tokens, cross-attention to the conditioning tokens, and an MLP.
Their layer normalizations are modulated by the flow time $\tau$ and the log radius $\log r$ of the crop through adaLN-zero~\cite{peebles2023scalable}.
For classifier-free guidance~\cite{ho2021classifier}, the conditioning set of a crop is replaced by a learned null token with probability $0.1$ during training.

\noindent\textbf{Conditioning tokens.}
For each image patch, the tokens of layers 4, 11, 17, and 23 of the multi-view backbone are layer-normalized, concatenated, and projected to the width of the transformer.
The 3D point $\bx$ predicted for each patch is expressed in crop coordinates $\bu = (\bx - \bo)/(r s)$, in which the crop is the unit ball.
Beyond a radius of 2, the norm of $\bu$ is compressed logarithmically, so that distant context is kept but does not dominate.
The coordinates are then encoded with Fourier features of frequencies $2^k\pi$, $k < 8$, and an MLP, and added to the patch token.
The conditioning tokens are thus crop-aware: each patch token tells the latent flow where the content it describes lies in the crop.
The \emph{special tokens} of each view (one camera token and 4 registers for VGGT, 16 for VGGT-$\Omega$) are projected and receive learned type embeddings.
The camera token also receives the code of the camera center, in the same crop coordinates.
The crop center $\bo$ enters the model only through these coordinates.
With 16 views of $384 \times 688$ pixels, VGGT-$\Omega$ gives 1,049 tokens per view, and the conditioning set holds 16,784 tokens, which every block reads by cross-attention (11,920 with VGGT, at $280 \times 518$ pixels).

\noindent\textbf{Optional MoGe-3 tokens.}
Our main model does not use this branch, which only the variant \oursmoge adds.
The monocular model MoGe-3~\cite{kong2026moge3} is another strong geometry backbone, but it predicts each view separately, so its geometry is not consistent across views and cannot replace the multi-view backbone.
We use it instead as an additional conditioning, which brings fine image detail.
We use the feature map that its ViT-g encoder passes to all its prediction heads ($25 \times 47$ tokens of 1,536 channels per view, at a budget of 1,200 tokens), and its class token.
We precompute and store them with 8 bits per channel.
Each token also receives the position code of the backbone's 3D point at its pixel, a code of its viewing ray, and a type embedding, and four learned register tokens are appended.
After every block, a cross-attention to these tokens, with its own adaLN-zero modulation, updates the latent tokens.
Its gate starts at zero, so the branch starts as the identity.
The branch adds 69M parameters to the 248M of the latent flow.

\noindent\textbf{Ordered slots.}
Our latent tokens have no order: permuting the tokens of a latent does not change the decoded surface, and Dora uses no positional encoding over tokens.
A flow from noise to such a set must therefore decide, for every sample, which noise token becomes which target token: with independent noise, each noise token can be paired with any target token of the latent, and the network has to learn this assignment implicitly.
We remove this ambiguity by giving the target tokens a canonical order, and each noisy token the positional code of its index in this order.
The order relies on the \emph{anchor} of each target token, \ie the input point whose embedding served as its query in the encoder, chosen by farthest point sampling (\cref{sec:supp_ae}).
Let $\{\ba_k\}_{k=1}^{n}$ be the anchors of one crop, in crop coordinates.
We first decompose $n = A \times B \times C$ with $A \geq B \geq C$ powers of two (\eg $16 \times 8 \times 8$ for $n = 1024$).
We sort the anchors along a first axis and split them into $A$ blocks of equal size.
We sort each block along a second axis and split it into $B$ blocks, and finally sort each of these along the third axis.
We use the axes of the first camera: its right axis first, then its forward axis, then its vertical axis.
A token in block $a$ along the first axis, in block $b$ along the second, and at position $c$ along the third receives the slot index $i = (a B + b) C + c$.
Each slot thus covers a coarse region of the crop, and has a consistent meaning across scenes.
Since each block has the same number of anchors, slots adapt to the density of the surface instead of following a fixed grid.
The slot code $((a + \tfrac12)/A, (b + \tfrac12)/B, (c + \tfrac12)/C)$, mapped to $[-1, 1]^3$, is encoded with Fourier features and an MLP and added to the $i$-th noisy token after its input projection.
The noise is not permuted: noise token $i$ is always trained to become the target token of slot $i$.
A noise token with a given code is therefore always paired with the same kind of target token, rather than with a random one, and its code tells it from the first step which region of the crop it is responsible for.
This structured coupling between noise and data is in the spirit of minibatch optimal-transport couplings~\cite{tong2024improving,pooladian2023multisample}, without any assignment cost.
At inference, the slot codes are known, and the anchors are not needed.
In our experiments, ordered slots sped up the convergence of the latent flow compared with an unordered set of tokens.
After 100K iterations, they slightly improve the F-score at $0.1\%$ and the normal error (\cref{tab:ablations}).

\noindent\textbf{Training.}
The latent flow is trained for 400K iterations on 4 H100 GPUs, with 3 scenes per GPU and 2 crops per scene.
Times follow a logit-normal distribution of location 0 and scale 1~\cite{esser2024scaling}.
We use Muon~\cite{jordan2024muon,liu2025muon} (momentum 0.95, with the update scale of~\cite{liu2025muon}) for the weight matrices of the blocks and AdamW for the other parameters, a learning rate of $10^{-4}$ after a warm-up of 2K iterations, gradient clipping at 1, and an exponential moving average of the weights with a decay of 0.9999.
As in Dora, training starts with $\Ntok = 512$ tokens, 1024 and 2048 tokens join after 20K and 40K iterations, and $\Ntok$ is then drawn with the probabilities of the autoencoder.
Each scene is seen through 1 to 16 input views, 16 being twice as likely as each other number.
Half of the crops are centered on the scene center, with $r \sim \mathcal{U}[1, 3]$.
The others are centered on a ground-truth point seen by an input view, within 3 scene units of the scene center, moved randomly within the crop, with $\log r \sim \mathcal{U}[\log 0.5, \log 2]$.
Training samples whose ground truth is poorly aligned with the backbone's prediction are excluded.

\section{Inference}
\label{sec:supp_inference}

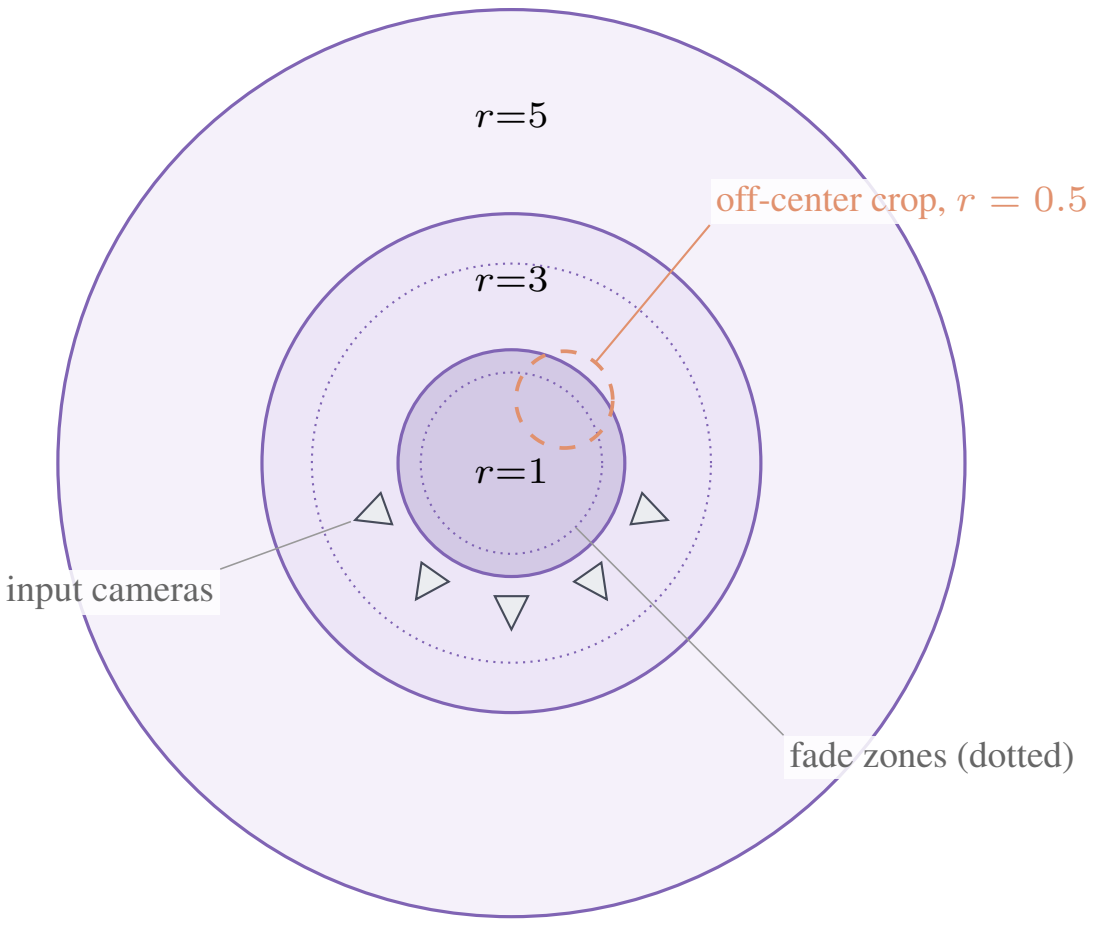
\begin{figure}[t]
  \centering
  \begin{tikzpicture}[font=\scriptsize]
    \fill[latFill!45] (0,0) circle (3.0);
    \fill[latFill!80] (0,0) circle (1.65);
    \fill[latBorder!35] (0,0) circle (0.75);
    \draw[latBorder, line width=0.6pt] (0,0) circle (3.0) (0,0) circle (1.65) (0,0) circle (0.75);
    \draw[latBorder, densely dotted] (0,0) circle (0.60) (0,0) circle (1.32);
    \foreach \a in {200,235,270,305,340}{%
      \begin{scope}[shift={(\a:1.1)}, rotate=\a]
        \filldraw[draw=flowArrow, fill=frozenFill, line width=0.4pt] (0,0) -- (-0.22,0.11) -- (-0.22,-0.11) -- cycle;
      \end{scope}}
    \draw[decBorder, line width=0.7pt, dashed] (0.35,0.42) circle (0.32);
    \draw[decBorder, line width=0.4pt] (50.2:0.87) -- (50.2:2.05);
    \node[text=decBorder, anchor=south west, fill=white, fill opacity=0.85, text opacity=1, inner sep=1pt] at (50.2:2.05) {off-center crop, $r = 0.5$};
    \node at (0,-0.05) {$r{=}1$};
    \node at (0,1.22) {$r{=}3$};
    \node at (0,2.3) {$r{=}5$};
    \draw[black!40, line width=0.3pt] (1.80,-1.80) -- (-45:0.60);
    \node[anchor=north west, text=black!60, fill=white, fill opacity=0.85, text opacity=1, inner sep=1pt] at (1.80,-1.80) {fade zones (dotted)};
    \draw[black!40, line width=0.3pt] (200:1.13) -- (200:2.05);
    \node[anchor=north east, text=black!60, fill=white, fill opacity=0.85, text opacity=1, inner sep=1pt] at (200:2.05) {input cameras};
  \end{tikzpicture}
  \vspace{-4pt}
  \caption{\textbf{Nested crops} (top view, not to scale). Each crop has its own latent with the same number of tokens, so smaller crops hold finer detail. By default, we use three concentric crops ($r = 1$, $3$, and $5$), so that detail is finest at the center of the scene and coarser in the background, where the images observe it at a lower resolution. Crops can also be chosen and combined freely: small crops on several regions of interest (like the dashed orange crop in the figure), larger crops for the far background, or any mix of both. Each point is decoded by the smallest crop that contains it, and neighboring crops fade into each other.}
  \label{fig:supp_crops}
\end{figure}

\noindent\textbf{Latents.}
The latents of all crops are sampled in one batch, with 50 Euler steps on a uniform time grid and a classifier-free guidance scale of $w = 5$:
$\tilde\vlat = \vlat(\cdot \mid \varnothing) + w\,(\vlat(\cdot \mid \cond) - \vlat(\cdot \mid \varnothing))$.
We use $\Ntok = 2048$ tokens.

\noindent\textbf{Nested crops.}
By default, we use three crops of radius $1$, $3$, and $5$ around the scene center (\cref{fig:supp_crops}), and more crops can cover the far background.
A point belongs to the smallest crop that contains it.
Over the last 20\% of the radius of a crop, its TSDF fades into the next one with a smoothstep weight.
TSDFs are converted to world units before blending.
For the points, each latent flows its own points from a Gaussian source in its own box, with 100 Euler steps, and keeps those that fall in its zone.
For the evaluation, we decode and evaluate $10^6$ points per scene.

\noindent\textbf{TSDF meshing.}
To mesh the TSDF efficiently, we build an adaptive octree around the decoded points, whose leaves are split until they span 4 pixels in the closest input view at twice the input resolution.
We then tetrahedralize the cells, and extract the zero level of the field with marching tetrahedra~\cite{doi1991efficient} and a binary search along edges.
This meshing is not part of our default pipeline, which relies on the generative mesher described in \cref{sec:supp_genmesh}.

\begin{table}[t]
  \caption{\textbf{Runtime and memory} of \methodname on one H100 GPU, for one latent and 300K flowed points.}
  \label{tab:supp_timing}
  \centering
  \scriptsize
  \setlength{\tabcolsep}{4pt}
  \begin{tabularx}{\linewidth}{@{}l YY}
    \toprule
    Step & 1 image & 16 images \\
    \hline
    Image encoding (backbone)              & 0.04\,s & 0.31\,s \\
    Latent sampling (50 steps, guidance)   & 1.03\,s & 2.53\,s \\
    Point flow (100 steps)                 & 12.9\,s & 12.9\,s \\
    Normals (TSDF gradient)                & 0.06\,s & 0.06\,s \\
    \hline
    \textbf{Total}                         & \textbf{14.0\,s} & \textbf{15.8\,s} \\
    Peak GPU memory                        & 12.6\,GB & 12.6\,GB \\
    \hline
  \end{tabularx}
\end{table}

\noindent\textbf{Runtime.}
\Cref{tab:supp_timing} breaks down the runtime of \methodname on one H100 GPU, for one latent and 300K flowed points.
The point flow dominates, with 12.9\,s for 100 steps, and does not depend on the number of input views.
Only the image encoding and the latent sampling grow with the number of views, from 1.1\,s in total with one image to 2.8\,s with 16, and the peak memory stays at 12.6\,GB.

\section{Generative Meshing}
\label{sec:supp_genmesh}
\begin{figure}[t]
  \centering
  \includegraphics[width=\linewidth, page=1]{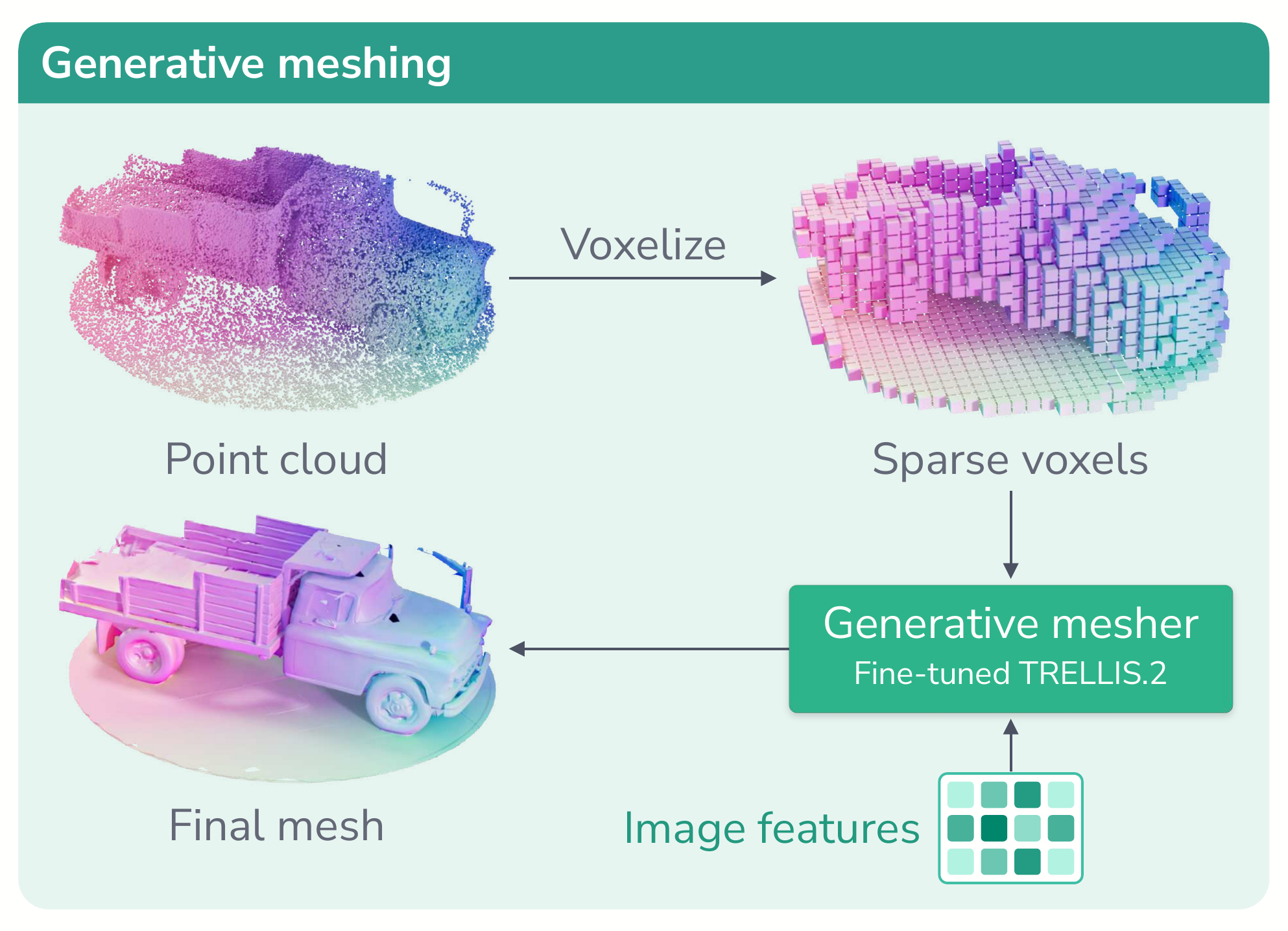}
  \vspace{-14pt}
  \caption{\textbf{Generative meshing.} The decoded points are voxelized into the occupied cells of a sparse grid, which form the sparse structure of TRELLIS.2~\cite{xiang2026trellis2}. The generative mesher, the shape flow transformer of TRELLIS.2 with new conditioning branches on the input images (\cref{fig:supp_arch_mesher}), then generates a latent for each of these cells, and the decoder of TRELLIS.2 turns these latents into a detailed mesh.}
  \label{fig:supp_genmesh}
\end{figure}

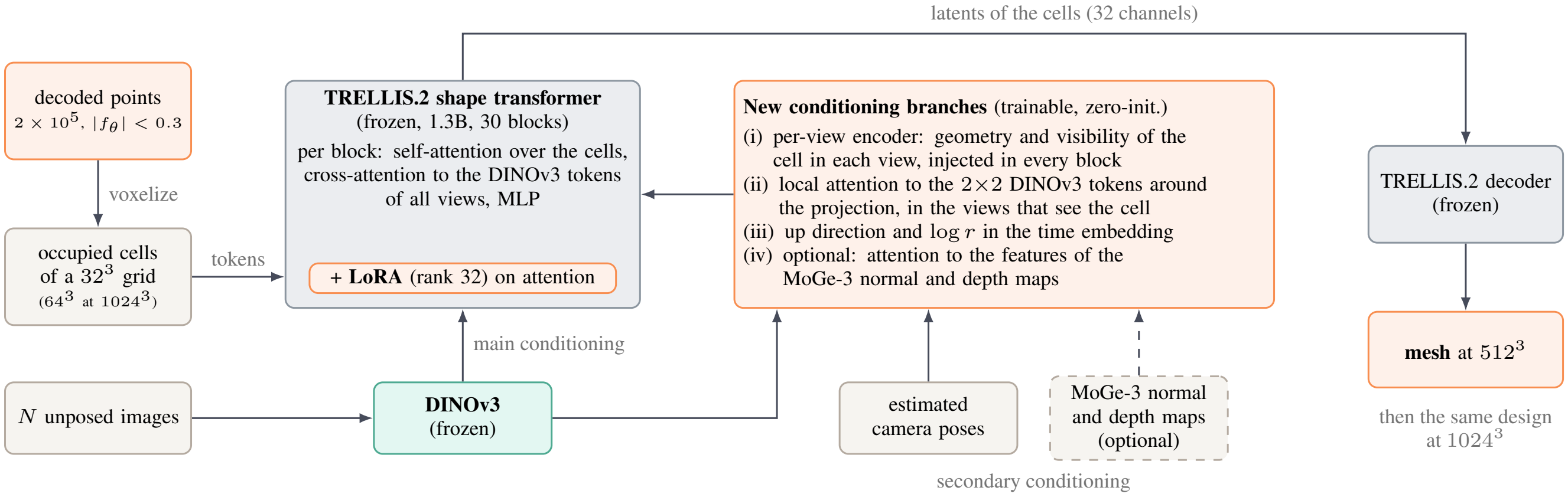
\begin{figure*}[t]
  \centering
  \resizebox{\textwidth}{!}{%
  \begin{tikzpicture}[
      font=\scriptsize,
      box/.style={rounded corners=3pt, line width=0.6pt, align=center, inner sep=3pt},
      frz/.style={box, draw=frozenBorder, fill=frozenFill},
      mint/.style={box, draw=pipeMint!80!black, fill=pipeMint!18},
      new/.style={box, draw=pipeOrange, fill=pipeOrange!12},
      dec/.style={box, draw=pipeOrange, fill=pipeOrange!12},
      dat/.style={box, draw=imgBorder, fill=imgFill},
      arr/.style={-{Latex[length=1.6mm]}, flowArrow, line width=0.6pt},
      note/.style={font=\scriptsize, text=black!55, align=center}]
    \node[dec, text width=2.0cm, minimum height=1.15cm] (pts) {decoded points\\{\tiny $2 \times 10^5$, $|\tsdf| < 0.3$}};
    \node[dat, text width=2.0cm, minimum height=1.15cm, below=0.8cm of pts] (vox) {occupied cells\\of a $32^3$ grid\\{\tiny ($64^3$ at $1024^3$)}};
    \node[frz, text width=4.0cm, minimum height=2.7cm, anchor=west] (dit) at ($(vox.east) + (1.1, 0.98)$) {};
    \node[anchor=north, align=center, text width=4.0cm] at (dit.north) {\textbf{TRELLIS.2 shape transformer}\\(frozen, 1.3B, 30 blocks)\\[2pt]per block: self-attention over the cells,\\cross-attention to the DINOv3 tokens\\of all views, MLP};
    \node[new, anchor=south, text width=3.5cm, inner sep=2pt] (lora) at ([yshift=5pt]dit.south) {+ \textbf{LoRA} (rank 32) on attention};
    \node[new, text width=6.2cm, minimum height=2.7cm, align=left, right=1.1cm of dit] (br) {\textbf{New conditioning branches} (trainable, zero-init.)\\[2pt]
      (i)\enspace per-view encoder: geometry and visibility of the\\\hphantom{(i)\enspace}cell in each view, injected in every block\\
      (ii)\enspace local attention to the $2{\times}2$ DINOv3 tokens around\\\hphantom{(ii)\enspace}the projection, in the views that see the cell\\
      (iii)\enspace up direction and $\log r$ in the time embedding\\
      (iv)\enspace optional: attention to the features of the\\\hphantom{(iv)\enspace}MoGe-3 normal and depth maps};
    \node[frz, text width=2.1cm, minimum height=1.15cm, right=1.1cm of br] (decoder) {TRELLIS.2 decoder\\(frozen)};
    \node[dec, text width=2.1cm, minimum height=0.9cm, below=0.8cm of decoder] (mesh) {\textbf{mesh} at $512^3$};
    \node[note, below=0.12cm of mesh] {then the same design\\at $1024^3$};
    \node[dat, text width=2.0cm, minimum height=0.85cm] (img) at ($(pts |- dit.south) + (0, -1.3)$) {$N$ unposed images};
    \node[mint, text width=1.9cm, minimum height=0.85cm] (feat) at (dit.south |- img) {\textbf{DINOv3}\\(frozen)};
    \node[dat, text width=1.9cm, minimum height=0.85cm] (cam) at ($(br.south |- img) + (-0.9, 0)$) {estimated\\camera poses};
    \node[dat, dashed, text width=1.9cm, minimum height=0.85cm] (mg) at ($(br.south |- img) + (1.6, 0)$) {MoGe-3 normal\\and depth maps\\(optional)};
    \node[note, anchor=north] at ($($(cam.south)!0.5!(mg.south)$) + (0, -0.06)$) {secondary conditioning};
    \draw[arr] (pts) -- node[note, right] {voxelize} (vox);
    \draw[arr] (vox.east) -- node[note, above] {tokens} (vox.east -| dit.west);
    \draw[arr] (img) -- (feat);
    \draw[arr] (feat.north) -- node[note, right] {main conditioning} (feat.north |- dit.south);
    \draw[arr] (feat.east) -| ($(br.south) + (-2.7, 0)$);
    \draw[arr] (cam.north) -- (cam.north |- br.south);
    \draw[arr, dashed] (mg.north) -- (mg.north |- br.south);
    \draw[arr] (br.west) -- (dit.east);
    \draw[arr] (dit.north) -- ++(0, 0.55) -| node[note, above, pos=0.3] {latents of the cells (32 channels)} (decoder.north);
    \draw[arr] (decoder) -- (mesh);
  \end{tikzpicture}}
  \vspace{-12pt}
  \caption{\textbf{Generative mesher.} The cells that hold our decoded points form the sparse structure of an adapted TRELLIS.2~\cite{xiang2026trellis2}, whose shape transformer generates their latents. Its main conditioning is the DINOv3 tokens of every input view. We train LoRA adapters and new conditioning branches, which read secondary inputs: the camera poses estimated by the backbone and, optionally, the MoGe-3 maps (dashed). The same design at $1024^3$ refines the result.}
  \label{fig:supp_arch_mesher}
\end{figure*}

The generative mesher converts our decoded points into a detailed mesh, and is based on TRELLIS.2~\cite{xiang2026trellis2}. 

TRELLIS.2 generates a mesh in two stages:
a first flow model generates a sparse structure made of the occupied cells of a coarse grid, and a second one generates a latent for each of these cells. A decoder finally turns the latents into a detailed surface.
Because the first model relies on a dense voxel grid to generate the sparse structure, it does not scale to scenes and is limited to objects.

Our decoded points, however, provide a detailed layout of the full scene, unseen parts included, and thus give the occupied cells at any resolution, over a large extent.
We therefore build the sparse structure directly from our points, and skip the first stage, whose dense grid grows cubically with the extent of the scene (\cref{fig:supp_genmesh}).
Specifically, we adapt the shape flow transformer of TRELLIS.2 to our scene crops and multi-view inputs with new conditioning branches, which we train together with LoRA adapters on its frozen weights.

\noindent\textbf{Sparse structure.}
TRELLIS.2~\cite{xiang2026trellis2} describes a shape in a box by the occupied cells of a coarse grid, $32^3$ for a mesh at $512^3$ and $64^3$ at $1024^3$, each with a 32-dimensional latent that its decoder turns into the surface inside the cell.
For a crop of radius $r$, we enclose the ball of radius $r s$ with a margin of 2\% in a box, and rotate it so that its vertical axis follows the up direction of the first camera, since TRELLIS.2 expects upright objects.
We flow $2 \times 10^5$ points from the latent of the crop, and keep those inside the ball with $|\tsdf| < 0.3$: every cell of the $32^3$ or $64^3$ grid that holds a point then becomes a token.
Each crop is meshed from its own latent.

\noindent\textbf{Architecture.}
\Cref{fig:supp_arch_mesher} shows the architecture.
The generator is the shape flow transformer of TRELLIS.2 at $512^3$ (1.3B parameters, 30 blocks of width 1536), which cross-attends to the DINOv3~\cite{simeoni2025dinov3} tokens of one image.
We keep its weights frozen and feed it the DINOv3 tokens of all input views, each frame padded to a square, the input
shape TRELLIS.2 expects.
We add LoRA adapters~\cite{hu2022lora} of rank 32 to the linear layers of its self-attention and cross-attention, and new
conditioning branches, all initialized to zero so that training starts from TRELLIS.2 itself.
For each cell and each view that frames its center, we determine whether the cell is visible or occluded with a depth
buffer of the crop's own cells. The new branches are:
\begin{itemize}
  \item For each view that frames the center of a cell, a vector made of the geometry of the cell in the view: viewing ray, log depth, and pixel position of the cell center, the up and forward axes of the camera, and whether the cell is visible. These vectors are pooled over the views by attention and added to the token of the cell before every block, through one linear layer per block.
  \item In every block, an attention of each cell to the $2 \times 2$ DINOv3 tokens around its projection in every view where it is not occluded.
  \item The mean up direction of the cameras and the log radius of the crop, added to the time embedding.
  \item \textbf{(Optional)} In every block, an attention over the views to the features of a small CNN applied to the MoGe-3 normal and relative depth maps, sampled at the projections of the cell. This branch adds fine geometric detail.
\end{itemize}

We build a generator at $1024^3$ in the same way, on the $1024^3$ transformer of TRELLIS.2, with DINOv3 tokens at its input size of 1,024 pixels, initializing its new modules from the trained $512^3$ generator and its LoRA from zero.

Each generator has 201M trainable parameters, including 19M in the LoRA.

\noindent\textbf{Training.}
The targets are the TRELLIS.2 latents of ground-truth crops of DL3DV-10K-Meshed, computed by its frozen shape encoder at $512^3$ and $1024^3$, with three centered and three off-center crops per scene, drawn as for the latent flow (\cref{sec:supp_lf}).
The loss is the flow-matching loss on all tokens.
Both the $512^3$ and $1024^3$ generators are trained for 100K iterations on 8 A100 GPUs, from 2 to 16 views per scene, with up to 12K tokens per GPU at $512^3$ and 20K at $1024^3$. We use learning rates of $10^{-4}$ for the new branches and $3 \times 10^{-5}$ for the LoRA, an exponential moving average of the weights with a decay of 0.9999, and a conditioning dropout of 10\% for classifier-free guidance.

\noindent\textbf{Sampling.}
We use the sampler of TRELLIS.2: 12 Euler steps with its rescaled time grid, and a classifier-free guidance scale of 7.5 with a guidance rescaling of 0.5, over the first 40\% of the trajectory from noise.
As in the cascade of TRELLIS.2, the $1024^3$ generator then generates the latents of the occupied cells of the $64^3$ grid.
Several crops can be denoised at the same time: at every Euler step, the velocity of a cell is then the average of its velocities in the crops that contain it, weighted by $\cos^2$ of its distance to their centers, so that the crops agree.

\noindent\textbf{Fidelity and detail.}
In our experiments, the conditioning branches matter most for placing the generated surface in the frame of the cameras and for adapting the generator from objects to scenes.
The LoRA mostly aligns the content with the input images. It also smooths the geometry slightly and reduces the variability of the finest details.
Scaling the LoRA weights at inference, by the same factor at both resolutions, thus trades fidelity to the images for generated detail.

\begin{figure*}[t]
  \centering
  \newlength{\mmw}\setlength{\mmw}{0.163\textwidth}%
  \setlength{\tabcolsep}{1pt}%
  \renewcommand{\arraystretch}{1.0}%
  \newcommand{\mmimg}[1]{\begin{minipage}[c]{\mmw}\includegraphics[width=\mmw,height=0.541\mmw]{img/moge_maps/#1.jpg}\end{minipage}}%
  \newcommand{\mmlabel}[1]{\rotatebox[origin=c]{90}{\makebox[0.541\mmw][c]{\footnotesize #1}}}%
  \newcommand{\mmrow}[2]{\mmlabel{#1} & \mmimg{#2/input} & \mmimg{#2/head_front} & \mmimg{#2/head_right} & \mmimg{#2/head_low} & \mmimg{#2/head_left} \\}%
  \begin{minipage}[c]{0.135\textwidth}\centering
    {\footnotesize Input}\\[1pt]
    \includegraphics[width=\linewidth]{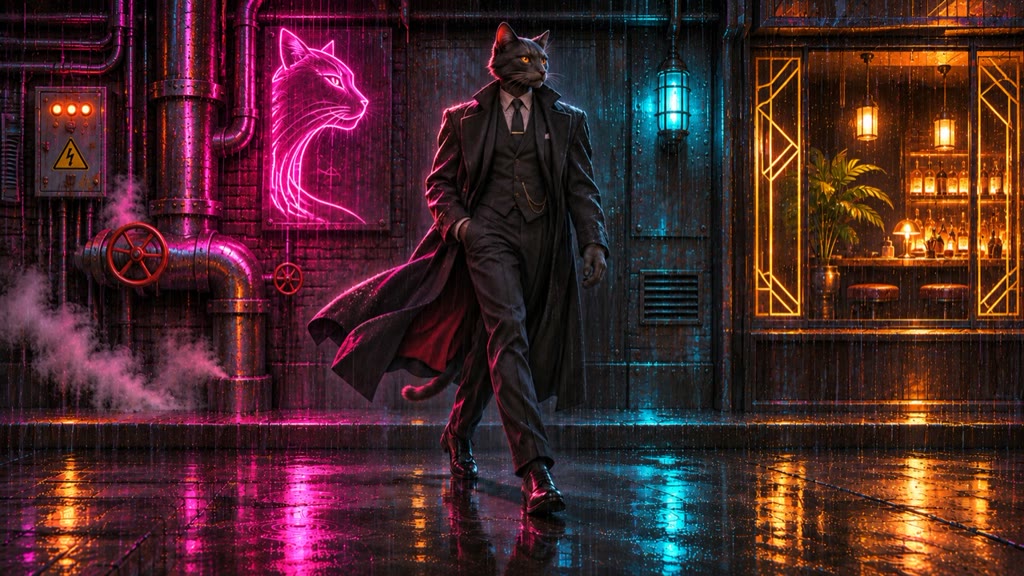}
  \end{minipage}\hspace{2pt}%
  \begin{tabular}{@{}cccccc@{}}
    & \footnotesize Mesh, input view & \multicolumn{4}{c}{\footnotesize Mesh, close-ups on the head} \\[1pt]
    \mmrow{With maps}{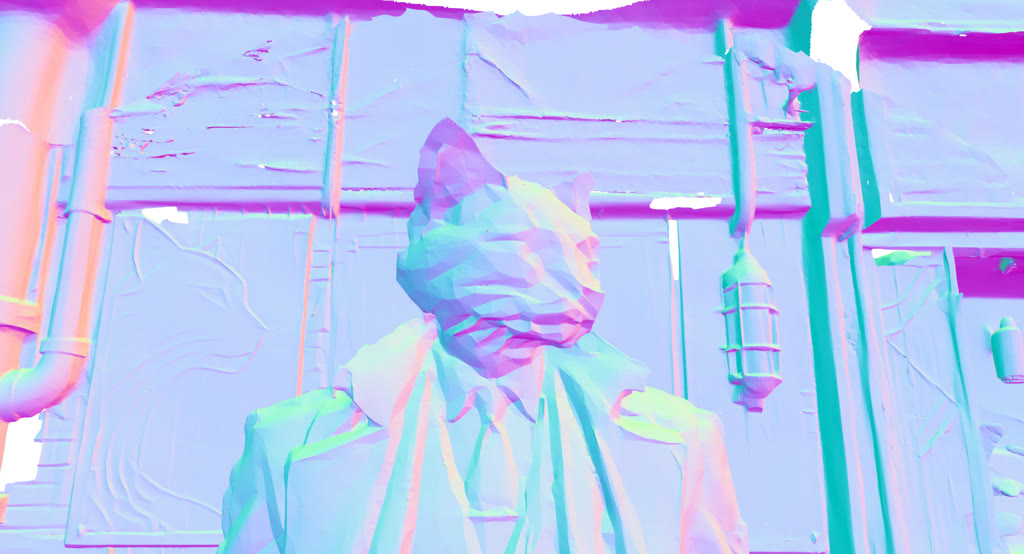}
    \mmrow{Without}{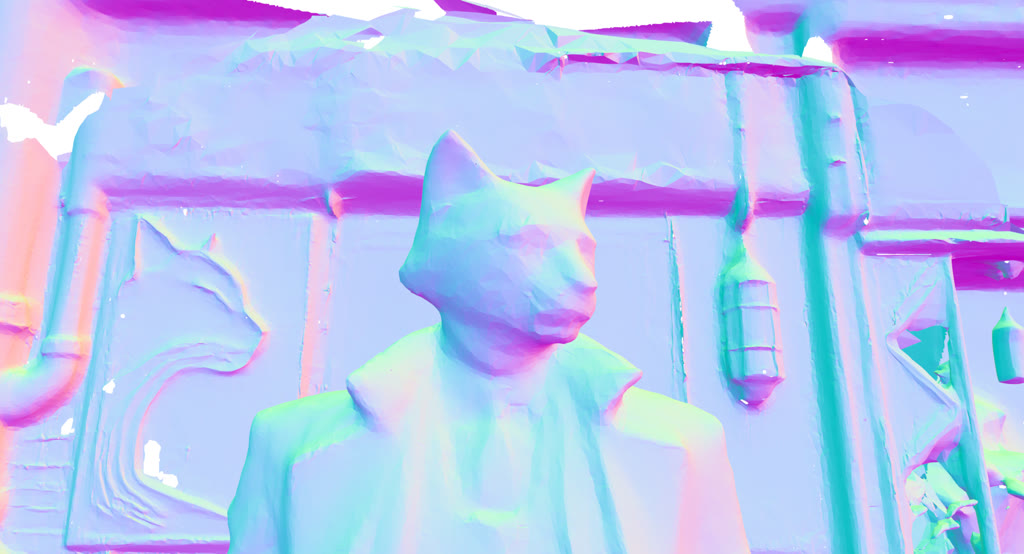}
  \end{tabular}
  \vspace{-4pt}
  \caption{\textbf{Additional maps in the generative mesher.} Meshes generated from the single image on the left, with (top) and without (bottom) the optional MoGe-3 branch of the generative mesher, seen from the input view and from four viewpoints around the head. With the maps, the mesh reproduces their fine details, but also their errors: the face is distorted where the depth of MoGe-3 is wrong (right column). Without the maps, the face is less detailed but coherent and symmetric.}
  \label{fig:supp_moge_maps}
\end{figure*}

\noindent\textbf{MoGe-3 maps.}
The optional MoGe-3 branch should make the generator reproduce the fine details of the depth and normal maps.
Trained with the MoGe-3 maps themselves, which often disagree with the ground truth, the generator would learn to ignore these details.
The branch is therefore trained with ground-truth depth and normal maps.
MoGe-3 predicts each view independently, so its maps are not consistent across views, and their scale and low frequencies are often wrong.
We thus deform the low frequencies of the ground-truth maps to match those of the MoGe-3 maps of the same views. The generator learns to ignore the scale and the low frequencies of the maps it receives, and to reproduce only their details.
At inference, the generated mesh then closely follows the given maps (any monocular model can be used), including their errors (\cref{fig:supp_moge_maps}): its details are finer, but a face can be distorted where the depth of MoGe-3 is wrong, while the generator without the maps gives a less detailed but more coherent face.
The generators with and without the maps can be blended at inference to balance detail and coherence.

\noindent\textbf{Runtime.}
On one A100 GPU, a crop takes about 1\,min at $512^3$ and 1.5\,min more at $1024^3$.

\section{Evaluation Protocol}
\label{sec:supp_eval}
\begin{table*}[t]
  \caption{\textbf{Single view: completion against the pointmaps of the visible surface (full version of \cref{tab:sv_pointmaps}).} The per-pixel pointmaps of VGGT-$\Omega$ (multi-view) and MoGe-3 (monocular) reconstruct only what the image sees. \methodname reconstructs the whole scene: Ours is conditioned on VGGT-$\Omega$ tokens only, and \oursmoge is additionally conditioned on MoGe-3 tokens. F-score (F1), precision (P), and recall (R) at $\tau$ from 0.1\% to 5\% of $d$, averaged over the two groups of benchmarks of \cref{tab:sv_completion}, with the same ground truth and protocol. F1-AUC$_{\log}$ is the area under the F-score as a function of $\log\tau$, for $\tau$ from 0.1\% to 5\% (trapezoidal rule over $\tau = 0.1$, 0.2, 0.3, 0.5, 1, 2, and 5\%), divided by $\log 50$, so that every scale weighs the same. \colorbox{tableone}{Best}, \colorbox{tabletwo}{second}, and \colorbox{tablethree}{third}.}
  \label{tab:supp_sv_pointmaps}
  \centering
  \scriptsize
  \setlength{\tabcolsep}{1.8pt}
  \begin{tabularx}{\textwidth}{@{}l YYY YYY YYY YYY YYY YYY c}
    \toprule
    & \multicolumn{3}{c}{$\tau = 0.1\%$} & \multicolumn{3}{c}{$\tau = 0.3\%$} & \multicolumn{3}{c}{$\tau = 0.5\%$} & \multicolumn{3}{c}{$\tau = 1\%$} & \multicolumn{3}{c}{$\tau = 2\%$} & \multicolumn{3}{c}{$\tau = 5\%$} & \\
    \cmidrule(lr){2-4}\cmidrule(lr){5-7}\cmidrule(lr){8-10}\cmidrule(lr){11-13}\cmidrule(lr){14-16}\cmidrule(lr){17-19}
    Method & F1$\uparrow$ & P$\uparrow$ & R$\uparrow$ & F1$\uparrow$ & P$\uparrow$ & R$\uparrow$ & F1$\uparrow$ & P$\uparrow$ & R$\uparrow$ & F1$\uparrow$ & P$\uparrow$ & R$\uparrow$ & F1$\uparrow$ & P$\uparrow$ & R$\uparrow$ & F1$\uparrow$ & P$\uparrow$ & R$\uparrow$ & F1-AUC$_{\log}$$\uparrow$ \\
    \hline
    \multicolumn{20}{@{}l}{\textit{Pseudo ground truth from dense views}} \\
    VGGT-$\Omega$~\cite{wang2026vggtomega} & 12.6 & \sbest 29.6 & 8.5 & 30.1 & \sbest 60.0 & 21.3 & 38.7 & \sbest 71.5 & 28.1 & 50.3 & \sbest 83.4 & 38.0 & 62.6 & \sbest 91.8 & 49.9 & 77.6 & \sbest 97.2 & 67.2 & 44.8 \\
    MoGe-3~\cite{kong2026moge3}            & \tbest 13.1 & \best 31.2 & \tbest 8.7 & \tbest 30.6 & \best 61.1 & \tbest 21.8 & \tbest 39.4 & \best 72.3 & \tbest 28.8 & \tbest 51.5 & \best 84.2 & \tbest 39.3 & \tbest 63.7 & \best 93.0 & \tbest 50.9 & \tbest 79.0 & \best 98.9 & \tbest 68.4 & \tbest 45.6 \\
    \textbf{Ours}                          & \sbest 15.8 & \tbest 18.2 & \sbest 15.2 & \best 37.9 & \tbest 42.4 & \best 36.3 & \best 49.0 & \tbest 54.5 & \best 47.1 & \best 63.9 & \tbest 69.6 & \best 61.7 & \best 77.6 & \tbest 82.7 & \best 75.4 & \best 90.8 & \tbest 93.3 & \best 90.0 & \best 55.4 \\
    \textbf{\oursmoge}                     & \best 16.0 & 18.0 & \best 15.4 & \sbest 37.7 & 42.1 & \sbest 35.8 & \sbest 48.1 & 53.7 & \sbest 45.6 & \sbest 62.0 & 68.1 & \sbest 59.1 & \sbest 75.0 & 80.1 & \sbest 72.4 & \sbest 89.4 & 92.0 & \sbest 88.8 & \sbest 54.3 \\
    \hline
    \multicolumn{20}{@{}l}{\textit{Measured or synthetic ground truth}} \\
    VGGT-$\Omega$~\cite{wang2026vggtomega} & \sbest 18.3 & \sbest 31.1 & 13.4 & \sbest 35.9 & \sbest 54.1 & 28.3 & \sbest 43.8 & \sbest 63.2 & \tbest 35.4 & 54.9 & \sbest 74.7 & \tbest 45.8 & 65.4 & \sbest 83.8 & \tbest 56.2 & 79.6 & \sbest 94.4 & \tbest 70.8 & 49.2 \\
    MoGe-3~\cite{kong2026moge3}            & \best 19.5 & \best 32.8 & \best 14.3 & \best 37.0 & \best 56.3 & \tbest 28.7 & \best 44.4 & \best 64.8 & 35.2 & \tbest 55.0 & \best 76.4 & 44.8 & \tbest 65.7 & \best 86.4 & 55.0 & \tbest 80.0 & \best 95.8 & 70.4 & \tbest 49.9 \\
    \textbf{Ours}                          & \tbest 13.9 & \tbest 14.7 & \tbest 14.0 & 33.1 & 33.8 & \sbest 34.2 & 42.7 & 43.0 & \sbest 44.5 & \sbest 56.6 & 55.9 & \sbest 59.9 & \sbest 70.8 & 69.2 & \sbest 75.1 & \sbest 87.5 & 85.6 & \sbest 91.1 & \sbest 50.1 \\
    \textbf{\oursmoge}                     & \tbest 13.9 & 14.6 & \sbest 14.1 & \tbest 33.8 & \tbest 34.1 & \best 35.2 & \tbest 43.6 & \tbest 43.2 & \best 46.0 & \best 57.7 & \tbest 56.2 & \best 61.8 & \best 72.2 & \tbest 69.6 & \best 77.6 & \best 88.7 & \tbest 86.5 & \best 92.4 & \best 51.0 \\
    \hline
  \end{tabularx}
\end{table*}

\begin{table*}[t]
  \caption{\textbf{Ablations of the latent flow, full results.} Every variant is trained for 100K iterations and evaluated on the 20 held-out scenes of DL3DV-10K-Meshed: F-score at $\tau = 0.1\%$ and $0.3\%$ of $d$, spread (in $10^{-3}\,d$), and median normal error (N.~err., in degrees), averaged over 2, 4, 8, and 16 input views (multi-view) or from one input image (single view). Ours uses VGGT-$\Omega$ tokens, ordered latent slots, crop-aware positional encoding, and classifier-free guidance. Without ordered slots, the latent tokens form an unordered set, with no slot code. Without the crop-aware positional encoding, the conditioning tokens carry no 3D position code, and the crop's center is given by one extra context token. \colorbox{tableone}{Best}, \colorbox{tabletwo}{second}, and \colorbox{tablethree}{third}.}
  \label{tab:supp_ablations}
  \centering
  \footnotesize
  \setlength{\tabcolsep}{3pt}
  \begin{tabularx}{\textwidth}{@{}l YYYYYYY}
    \toprule
    & \multicolumn{4}{c}{Multi-view (2 to 16 views)} & \multicolumn{3}{c}{Single view} \\
    \cmidrule(lr){2-5}\cmidrule(lr){6-8}
    Variant & F1$_{0.1}\uparrow$ & F1$_{0.3}\uparrow$ & Spread$\downarrow$ & N.~err.$\downarrow$ & F1$_{0.1}\uparrow$ & F1$_{0.3}\uparrow$ & Spread$\downarrow$ \\
    \hline
    \textbf{Ours}                        & \sbest 35.8 & \tbest 64.8 & \best 0.23 & \best 19.1 & \sbest 21.6 & \tbest 45.8 & \best 0.21 \\
    \hline
    + MoGe-3 tokens                      & \best 36.4 & \best 65.5 & \best 0.23 & 19.5 & \best 21.8 & \sbest 46.3 & \sbest 0.22 \\
    VGGT instead of VGGT-$\Omega$ tokens & 34.7 & 64.1 & \best 0.23 & \sbest 19.3 & 20.8 & 45.2 & 0.23 \\
    W/o ordered latent slots             & \tbest 35.6 & \sbest 65.1 & \best 0.23 & \tbest 19.4 & \tbest 21.1 & \best 46.5 & \sbest 0.22 \\
    W/o crop-aware positional encoding   & 21.2 & 46.6 & 0.26 & 25.4 & 13.8 & 33.6 & 0.24 \\
    W/o classifier-free guidance         & 29.1 & 58.3 & 0.30 & 23.3 & 16.0 & 38.7 & 0.30 \\
    \hline
  \end{tabularx}
\end{table*}

\noindent\textbf{Benchmarks.}
Tanks and Temples~\cite{knapitsch2017tanks} (6 scenes), Mip-NeRF~360~\cite{barron2022mip} (9 scenes), and DeepBlending~\cite{hedman2018deep} (19 scenes) come with the pseudo ground truth of \surflo~\cite{guedon2026surflo}, reconstructed by Gaussian Wrapping~\cite{gomez2026gaussian} from all the images of each capture.
BlendedMVS~\cite{yao2020blendedmvs} comes with its own meshes, also reconstructed from dense images.
For DL3DV, we use 20 held-out test scenes of DL3DV-10K-Meshed~\cite{guedon2026surflo}, never seen in training, whose meshes are reconstructed like those of our training data.
DTU~\cite{aanaes2016dtu}, ML-Hypersim~\cite{roberts2021hypersim}, and SCRREAM~\cite{jung2024scrream} come with measured or synthetic ground truth.
Tanks and Temples, Mip-NeRF~360, DTU, BlendedMVS, ML-Hypersim, and DL3DV are evaluated from 2, 4, 8, and 16 views, and all eight benchmarks from a single view.
For BlendedMVS and ML-Hypersim, we use subsets of scenes evenly spaced in their sorted lists.
A scene is excluded at a given number of views, for every method, when the alignment fails for most multi-view methods, \ie when more than half of the points they predict within the crop radius end up outside the ground-truth crop.

\noindent\textbf{Ground-truth crop.}
All distances are expressed as fractions of the diagonal $d$ of the bounding box of the ground truth.
Each scene is evaluated in a crop of its ground truth: a ball of radius $r_i$ scene units, with $r_i$ drawn uniformly in $[1, 3]$ for each scene.
The crop contains both the seen and the hidden surfaces.

\noindent\textbf{Alignment.}
As in \surflo, with three views or more, a similarity transform is estimated with the Umeyama algorithm~\cite{umeyama1991least} between the predicted and ground-truth camera centers.
With two views, the rotation of the transform is the average of the rotations between the predicted and ground-truth poses of the two cameras, and its scale and translation are fitted to the two camera centers by least squares.
From a single view, the prediction is placed with the ground-truth pose of the input view, and its scale, which one image does not determine, is fitted by minimizing the median distance from the prediction to the ground truth, for every method alike.
In all cases, the rotation and translation are then refined with a robust, scale-locked point-to-point ICP: up to 30 iterations on downsampled clouds, a truncation radius decreasing from $5 \times 10^{-2}d$ to $10^{-2}d$, the 70\% closest correspondences, and Huber weights.
The transform is estimated on the predicted points within $2 r_i$ scene units of the method's own scene center, and applied to the whole prediction.
The aligned prediction is then cut to the ground-truth crop and to the bounding box of the ground truth, enlarged by 2\% of $d$.

\noindent\textbf{Metrics.}
At a threshold $\tau$, the precision is the share of predicted points within $\tau$ of the ground truth, the recall the share of ground-truth points within $\tau$ of the prediction, and the F-score their harmonic mean.
Each metric is averaged over the benchmarks, each weighted equally, and the rank of a method is its mean rank over benchmarks, metrics, and numbers of views.
Each method is scored with $10^6$ of its points against $10^6$ points of the ground-truth surface.
Methods that output fewer points (VolFill and the single-view pointmaps) are scored with all of theirs.
This sampling is dense enough for the tightest threshold, $0.1\%$ of $d$, to remain meaningful.

\noindent\textbf{Spread.}
The F-score at a threshold $\tau$ counts a predicted point as correct as soon as it lies within $\tau$ of the ground truth: a surface much thinner than $\tau$ and a surface as thick as $\tau$ can obtain the same score.
We therefore add a sharpness metric, the spread, which measures the thickness of the predicted surface around the ground truth directly, without any threshold.
For each predicted point within $5\%$ of $d$ of the ground truth, we take its signed offset to the nearest ground-truth point, along the normal of that point.
A slight misalignment or a smooth deformation shifts the offsets of neighboring points together, without making the surface thicker.
We remove this smooth part by subtracting from each offset its median over the 64 nearest predicted points.
The spread is the robust standard deviation of the remaining offsets, $1.4826$ times their median absolute deviation, so that the few points far from the surface do not dominate it.
It is expressed in $10^{-3}\,d$, and lower is sharper.

\noindent\textbf{Normals.}
Normals are evaluated on Tanks and Temples, Mip-NeRF~360, ML-Hypersim, and DL3DV, whose ground truth has normals.
The error (Err.) is the median angle between each predicted normal and the normal of the nearest ground-truth point, over the predicted points within $1\%$ of $d$.
The completeness (Comp.) is the median angle between each ground-truth normal and the normal of its nearest predicted point.
NR$_{20}$ is the share of ground-truth points that have a predicted point within $1\%$ of $d$ whose normal is within $20^\circ$.

\noindent\textbf{Baselines.}
The per-view pointmaps of VGGT~\cite{wang2025vggt}, VGGT-$\Omega$~\cite{wang2026vggtomega}, and DA3~\cite{lin2025depth} are merged by volumetric depth fusion on nested grids, as in \surflo.
The fusion hyperparameters are tuned for each baseline to maximize its performance.
The three grids are centered on the median of the baseline's points and extend to 1, 3, and 5 times its scene scale $s$ (defined as for our model), with 100 cells per axis, each split into six tetrahedra, and a truncation margin of $0.025\,s$.
The surface is extracted with marching tetrahedra~\cite{doi1991efficient} and cut at a radius of $3\,s$.
Unobserved space is treated as empty: treating it as surface turns every boundary between the observed free space and the unobserved space into a spurious surface.
In \cref{tab:sv_pointmaps,tab:supp_sv_pointmaps}, the pointmaps of VGGT-$\Omega$ and MoGe-3~\cite{kong2026moge3} are evaluated on the single input view.
NOVA3R~\cite{chen2026nova3r} and VolFill~\cite{ngo2026volfill} are run with their released weights on the single input view.
\surflo is evaluated with its released weights, in the configuration with the best reported performance, \ie with plain flow matching and without rendering-based test-time optimization.

\section{Additional Results}
\label{sec:supp_results}

\noindent\textbf{Single-view pointmaps.}
\Cref{tab:supp_sv_pointmaps} completes \cref{tab:sv_pointmaps} with the precision and the recall at every threshold, from $0.1\%$ to $5\%$ of $d$.
\methodname has a higher F-score on average over thresholds (F1-AUC) on both groups of benchmarks, as it completes the scene: $55.4$ against $45.6$ for MoGe-3 with pseudo ground truth, and $50.1$ against $49.9$ with measured or synthetic ground truth.
Completion shows in the recall, which is higher for \methodname from $\tau = 0.3\%$ on, on both groups, \eg $90.0$ against $68.4$ for MoGe-3 at $\tau = 5\%$ with pseudo ground truth.
The pointmaps are more precise at every threshold, since the image constrains the visible surface well, but the precision of \methodname, which also covers the hidden surfaces, remains high at loose thresholds: at $\tau = 5\%$, $93.3$ against $98.9$ for MoGe-3 with pseudo ground truth, and $85.6$ against $95.8$ with measured or synthetic ground truth.

\begin{table}[t]
  \caption{\textbf{Detail grows as crops shrink.} One surface encoded with one latent per ball of radius $r$ or per cubic cell of side $c$ (scene units). Depth and normal errors of the decoded TSDF at the input views, and accuracy of the decoded points, in \% of the scene scale. The autoencoder is trained with $r \geq 1$ only.}
  \label{tab:supp_ae_capacity}
  \centering
  \scriptsize
  \setlength{\tabcolsep}{3pt}
  \begin{tabularx}{\linewidth}{@{}lYYYYY}
    \toprule
    Crops & Latents & Depth err.$\downarrow$ & Normal err.$\downarrow$ & Normals $>10^\circ$$\downarrow$ & Points acc.$\downarrow$ \\
    \hline
    $r = 3$      & 1   & 0.190 & 5.6$^\circ$ & 36\%  & 0.380 \\
    $r = 1$      & 1   & 0.048 & 3.1$^\circ$ & 19\%  & 0.090 \\
    $c = 1$      & 8   & 0.037 & 2.8$^\circ$ & 17\%  & 0.100 \\
    $c = 0.5$    & 51  & 0.016 & 2.0$^\circ$ & 11\%  & 0.040 \\
    $c = 0.25$   & 211 & 0.007 & 1.6$^\circ$ & 7.9\% & 0.013 \\
    \hline
  \end{tabularx}
\end{table}

\noindent\textbf{Detail and crop size.}
In \cref{tab:supp_ae_capacity}, the same surface is encoded with one latent per crop of decreasing size.
Each smaller crop decodes closer to the surface, down to crops four times smaller than the smallest training radius, without any fine-tuning.
This is the property our nested crops rely on, and it suggests that tiling a scene with small crops, one latent each, is a simple way to trade compute for detail.

\end{document}